\documentclass{article}

\usepackage[main,final]{neurips_2026}
\usepackage[utf8]{inputenc}
\usepackage[T1]{fontenc}
\usepackage[colorlinks=true,hyperfootnotes=false,hypertexnames=false,allcolors=blue]{hyperref}
\usepackage{microtype}
\usepackage{graphicx}
\usepackage{capt-of}
\usepackage{booktabs}
\usepackage{multirow}
\usepackage{nicefrac}
\usepackage{algorithm}
\usepackage[noend]{algorithmic}
\usepackage{amsmath}
\usepackage{amssymb}
\usepackage{mathtools}
\usepackage{amsthm}
\usepackage{thmtools}
\usepackage{bm}
\usepackage{dsfont}
\usepackage{xspace}
\usepackage{enumitem}
\usepackage[capitalize,noabbrev]{cleveref}
\usepackage{xcolor}
\usepackage{comment}

\DeclareMathOperator{\EE}{\mathbb{E}}
\DeclareMathOperator*{\argmax}{\mathop{\mathrm{argmax}}}

\crefname{appendix}{Appendix}{Appendices}

\newcommand{\datasettable}[1]{\textsc{#1}}
\newcommand{\instancespace}{\mathcal{X}}
\newcommand{\labelspace}{\mathcal{Y}}

\newcommand{\datadistribution}{\mathds{P}}
\newcommand{\confusionmatrixspace}{\mathcal{C}}
\newcommand{\vecx}{\bm{x}}
\newcommand{\vecy}{\bm{y}}

\newcommand{\optvecy}{\bm{y}^\star}
\newcommand{\pred}{\widehat{y}}
\newcommand{\vecpred}{\widehat{\bm{y}}}
\newcommand{\veceta}{\bm{\eta}}
\newcommand{\empeta}{\widehat{\eta}}
\newcommand{\empveceta}{\widehat{\bm{\eta}}}
\newcommand{\matC}{\bm{C}}
\newcommand{\tensorC}{\matC}

\newcommand{\vecv}{\bm{v}}
\newcommand{\vecp}{\bm{p}}
\newcommand{\vech}{\bm{h}}
\newcommand{\optvech}{\bm{h}^{\star}}
\newcommand{\utility}{\psi}
\newcommand{\regret}{R}
\newcommand{\tp}{\mathrm{tp}}
\newcommand{\tn}{\mathrm{tn}}
\newcommand{\fp}{\mathrm{fp}}
\newcommand{\fn}{\mathrm{fn}}
\newcommand{\algo}[1]{\text{#1}}
\newcommand{\OMMA}{\algo{OMMA}\xspace}
\newcommand{\SOLO}{\algo{SOLO}\xspace}

\newcommand{\ETU}{\mathrm{ETU}}

\newcommand{\aconst}{\mathfrak{m}}
\newcommand{\bconst}{\mathfrak{c}}

\theoremstyle{plain}
\newtheorem{theorem}{Theorem}[section]
\newtheorem{proposition}[theorem]{Proposition}
\newtheorem{lemma}[theorem]{Lemma}

\theoremstyle{definition}

\newtheorem{assumption}[theorem]{Assumption}
\theoremstyle{remark}

\title{Online Maximization of Non-Decomposable Test and Population Utilities}

\author{
    Wojciech Kotłowski \\
	Poznan University of Technology \\
	\texttt{wkotlowski@cs.put.poznan.pl}
	\And
	Marek Wydmuch \\
    Snowflake AI Research / \\ Poznan University of Technology  \\
	\texttt{marek.wydmuch@snowflake.com}
    \And
    Krzysztof Dembczyński \\
	Yahoo Research / \\ Poznan University of Technology\\
	\texttt{kdembczynski@cs.put.poznan.pl}
}

\begin{document}
\maketitle

\begin{abstract}
We study sequential learning for classification metrics that are non-decomposable across
instances and are general functions of the confusion matrix, such as the Jaccard index and the
$F$-measure.  The learner observes instances sequentially, makes irrevocable predictions,
and is evaluated by the final empirical performance metric, leading to an online-regret
objective.  After observing the sequence, the learner also returns a classifier for future
population use, leading to a population-regret objective.  This single protocol connects
two central frameworks for optimizing non-decomposable metrics: Expected Test Utility
(ETU) and Population Utility (PU).  For smooth concave utilities of the confusion matrix,
we show that the ETU benchmark is controlled, in expectation, by the population PU
comparator, and that an algorithm with small online regret also yields PU guarantees by an
online-to-batch conversion.  We then turn to non-concave linear-fractional metrics.  
We devise a general stochastic Dinkelbach-root method 
that tracks the relevant metric parameter online and gives online
and population regret of order $n^{-1/2}$, up to logarithmic factors, with explicit
dependence on conditional-probability estimation error.  Our empirical studies evaluate
these methods on benchmark datasets.
\end{abstract}

\section{Introduction}

In many classification tasks, the objective that matters operationally is not the average
loss of isolated predictions, but a utility metric obtained after all decisions on an evaluation
collection have been pooled.  Retrieval and screening systems are often tuned for
precision, recall, or the $F$-measure~\citep{lewis1995evaluating}; segmentation and
set-prediction tasks use the Jaccard index (also known as intersection over union)~\citep{jaccard1901}; 
and imbalanced classification benchmarks commonly report balanced accuracy, 
geometric mean~\citep{DrummondHolte_2005,WangYao_2012,Menon_etal2013,cao2019learning}, or Matthews
correlation coefficient~\citep{baldi2000assessing}.  These utilities are non-decomposable over instances and are general functions of
the aggregate confusion matrix. As a result, the contribution of a prediction cannot be
assigned independently at the moment it is made: it depends on the other predictions, the
realized label composition, and the normalization induced by the final utility.

The literature has developed two standard statistical viewpoints on this problem.
In the \emph{Population Utility} (PU) framework, the goal is to construct a classifier whose
\emph{population confusion matrix} has high utility~\citep{Ye_et_al_2012}. This is the natural
deployment objective when the learned classifier will be used on future examples. In the
\emph{Expected Test Utility} (ETU) framework, the utility is evaluated on an \emph{empirical confusion matrix} 
over a finite test set and then averaged over the randomness in the labels, and possibly also the test inputs~\citep{lewis1995evaluating,Jansche_2007,Ye_et_al_2012}. PU and ETU differ in
the order in which the expectation, the metric, and the optimization over classifiers are
taken. They are asymptotically close under standard conditions~\citep{Ye_et_al_2012,Dembczynski_et_al_2017},
but at a finite horizon they can lead to very different benchmarks~\citep{Schultheis_etal_NeurIPS2023,
Schultheis_etal_ICLR2024}.

This paper studies these objectives in a general online prediction protocol, which covers binary, multi-class, and multi-label classification setups. Following \citep{kotlowski24a}, the algorithm observes
a sequence of instances, drawn \emph{i.i.d.} from some underlying distribution. At a given round $t$, it observes the input vector, predicts the output (label
vector), and then observes the true label, which may or may not be used in the state update.
After $n$ rounds, the online sequence is scored
by applying the target utility to the empirical confusion matrix of all labels and
predictions. This creates a challenge that motivates the study of online maximization of non-decomposable utilities: 
the algorithm is evaluated by a nonlinear function of the entire trajectory, but each 
prediction must be made immediately and cannot be revised once later examples reveal 
that a different tradeoff would have been better.

Our protocol has two outputs. First, the online predictions themselves are evaluated by
ETU (online) regret against the expected-utility-maximizing prediction sequence. Second, the trajectory may
be converted into a classifier whose future population performance is measured by PU (population)
regret. This ``online-to-batch'' viewpoint is more than a technical convenience: it lets us
ask whether an algorithm that behaves well on the current test sequence also learns enough
about the metric-specific decision rule to return a useful classifier.

As in the original framework of \citep{kotlowski24a}, we do not restrict the predictor to a parametric class
such as linear models. Instead, the algorithm is given a conditional
probability estimator (CPE), which returns an estimate of the conditional label
distribution at the currently observed input. This modeling choice is natural in batch
optimization of non-decomposable metrics, where optimal rules are usually obtained by
turning conditional probabilities into cost-sensitive decisions. For decomposable losses,
such a reduction would nearly solve the problem pointwise. For non-decomposable utilities,
the decisions on different examples are coupled through the final confusion matrix, so the
cost vector used at the current example depends on the current state of the online
trajectory and on the metric being optimized.

We first revisit smooth concave utilities of the confusion matrix.
In this setting, the \OMMA algorithm of~\citet{kotlowski24a} predicts by linearizing the utility at the
current empirical confusion matrix and solving the induced cost-sensitive classification
problem. Its original guarantee is stated against a PU comparator. We show that
for concave utilities this comparator is also sufficient for the ETU benchmark:
the expected utility of the ETU prediction sequence is controlled by the PU value. As a
result, the same linearization idea controls online ETU regret, and a randomized
online-to-batch classifier obtained from the online trajectory has low PU regret of order $O(n^{-1/2})$.

Next we go beyond concavity. Many of the most common
confusion-matrix metrics are linear-fractional (LF), being ratios of affine functions of the
confusion matrix; this class includes precision, recall, F-measure, the Jaccard index, and the
class-wise rates used in balanced and macro-averaged criteria. Such utilities need not be
concave, and in this case the finite-test benchmark can genuinely exploit the realized
input distribution. We handle this class with the Dinkelbach transform
~\citep{dinkelbach1967nonlinear}, a classical tool from fractional programming
~\citep{schaibleibaraki1983fractional,stancu-minasian1997fractional},
also used in the previous papers on the batch LF analysis~\citep{conf/icml/NarasimhanK015,Narasimhan_et_al_2022,pmlr-v238-zhang24e,mao2025principled}.
The transform represents the optimal ratio as the root of a one-dimensional map. Each
candidate root induces a linear cost-sensitive prediction problem, and the root can be
tracked online by stochastic approximation~\citep{robbins1951stochastic,
kushner2003stochastic,zhang2018faster}.
The resulting algorithm, called Stochastic Online Linear-fractional Optimization (\SOLO),
achieves ETU regret of order $\tilde{O}(n^{-1/2})$,
and its final prediction rule can be used as a classifier that has PU regret of the same order. 
The analysis is different from that for concave utilities: it relies on the strong-sign
structure of the Dinkelbach root, stochastic approximation for tracking this root online,
and a smoothness argument that converts root error into ETU and PU regret.

\paragraph{Our contribution.} 
We first formulate a sequential learning framework for non-decomposable utilities that
contains both ETU regret for the online predictions and PU regret for a returned
classifier. We then
strengthen the analysis of \citep{kotlowski24a} for smooth concave utilities by relating the ETU
benchmark to the PU value and deriving online regret and online-to-batch PU guarantees.
Next, for LF metrics, we propose \SOLO, a metric-optimization SGD method that tracks a
Dinkelbach root online.  Like \OMMA, its predictions are cost-sensitive and based on the
current CPE, but its state and analysis are one-dimensional and ratio-specific.
We prove $\tilde{O}(n^{-1/2})$ ETU and PU regret bounds for linear-fractional
metrics; the one-dimensional strong-sign condition required for stochastic approximation
follows automatically from denominator positivity.
Finally, we show that the $O(n^{-1/2})$ PU rate for a returned classifier is
unimprovable in general, even when the algorithm knows the exact conditional label
distribution.

\paragraph{Related work.}
The batch theory of complex performance metrics is extensive, covering binary
classification~\citep{Ye_et_al_2012,Koyejo_et_al_2014,Narasimhan_et_al_2014,
Dembczynski_et_al_2017,singh2022optimal,10.1145/3637528.3672017,mao2025principled}, multi-class classification
~\citep{Narasimhan_et_al_2015,Narasimhan_et_al_2022,pmlr-v238-zhang24e}, and multi-label
classification~\citep{Waegeman_et_al_2014,Koyejo_et_al_2015,
Kotlowski_Dembczynski_2017,NEURIPS2024_04ad66d0}. Many batch methods reduce metric optimization to finding an
appropriate cost-sensitive classifier, threshold, or mixture of such classifiers, often
through Frank-Wolfe or related first-order methods. 
The recent ETU work on generalized
test utilities~\citep{Schultheis_etal_NeurIPS2023} emphasizes
that optimal predictions can depend on the entire set of test inputs. 

Online work on non-decomposable metrics is much more limited. One line of research 
focuses on optimization of convex surrogates for structured prediction 
or for rate-based criteria using online updates
~\citep{Joachims_2005,kar2014online,conf/icml/NarasimhanK015}. These methods optimize a
surrogate objective over a parametric class, so the surrogate optimum and the target metric
optimum need not coincide. Another line of research exploits the special structure of the F-measure.
\citet{Busa-Fekete_et_al_2015} jointly learn a CPE and adapt the F-measure threshold,
establishing consistency but not a finite-time regret rate. The algorithm of
\citet{zhang2018faster} is closer in spirit to our LF method: it simultaneously learns a
conditional probability model and an optimal threshold, and it obtains a finite-sample rate by casting
binary F-measure thresholding as stochastic optimization of a one-dimensional strongly
convex objective. This construction is, however, metric-specific. 
It relies on the special characterization of the F-measure optimum by a posterior-probability threshold,
and its guarantee is a threshold-convergence and population-consistency statement rather
than an ETU/PU regret bound for a general utility class. %
The closest general online result is the \OMMA algorithm of~\citet{kotlowski24a}, which
provides fast regret bounds for smooth concave utilities by repeatedly linearizing the metric at the
current confusion matrix. We use that mechanism as one component of the present paper, but
change both the benchmark and the utility class: concave utilities are connected to ETU
and PU regret, while LF utilities require a separate ratio-root analysis. 

\section{Problem setup}
\label{sec:setup}

Let $\vecx \in \instancespace$ be the input instance and
$\vecy \in \labelspace \subseteq \{0,1\}^m$ the output label vector, jointly distributed according to
$(\vecx, \vecy) \sim \datadistribution$. We let $\datadistribution_{\instancespace}$ denote the marginal distribution of $\vecx$, and
$\veceta(\vecx)$ the \emph{label conditional expectation}, $\veceta(\vecx) = \EE_{\vecy | \vecx}[\vecy]$.
In \emph{multi-class classification}, the label vector $\vecy$ is a one-hot encoding of one out of $m$ classes,
$\labelspace = \{\vecy \in \{0,1\}^m \colon \sum_j y_j = 1\}$,
and $\veceta(\vecx) = (\eta_1(\vecx),\ldots, \eta_m(\vecx))$ becomes the label conditional distribution,
with %
$\eta_j(\vecx) = \EE_{\vecy|\vecx}[y_j] = \datadistribution(y_j=1|\vecx)$.
In \emph{multi-label classification}, $\vecy \in \{0,1\}^m$
denotes a vector of relevant labels, and $\veceta(\vecx)$ is a vector
of \emph{label marginal conditional probabilities},
$\eta_j(\vecx) = \datadistribution(y_j=1|\vecx)$. Note that in the multi-label case,
$\veceta(\vecx)$ \emph{is not} the conditional distribution $\datadistribution(\vecy|\vecx)$
(which is a \emph{joint} distribution over $\{0,1\}^m$),
but the algorithms will always operate only on the marginals.
We will sometimes use $\vecy \sim \veceta(\vecx)$ to denote a multi-label vector drawn from $\datadistribution(\vecy|\vecx)$
with marginals $\veceta(\vecx)$ if no other property of the distribution matters.

\begin{figure}[b!]
\noindent\rule{\linewidth}{0.5pt}
\vspace{-14pt}
\begin{algorithmic}[0]
\FOR{$t = 1, \ldots, n$}
   \STATE Observe input instance $\vecx_t$ drawn from $\datadistribution_{\!\instancespace}$
   \STATE Receive conditional probability estimate $\empveceta_t(\vecx_t)$
   \STATE Predict label $\vecpred_t$ based on $\empveceta_t(\vecx_t)$ and the current metric state
   \STATE Receive true label $\vecy_t$ drawn from $\datadistribution(\cdot|\vecx_t)$
\ENDFOR
\STATE Evaluate by $\utility(\matC(\vecy^n, \vecpred^n))$, and return a randomized classifier $\widehat{\vech}_n \colon \instancespace \to \Delta(\labelspace)$.
\end{algorithmic}
\vspace{-8pt}
\noindent\rule{\linewidth}{0.5pt}
\vspace{-8pt}
\caption{The online prediction protocol}
\label{fig:online-protocol}
\end{figure}

We consider an online stochastic setting in which the algorithm observes a sequence of
instances\footnote{\label{foot:notation}In the paper, we use $\vecv^t$ to denote a sequence $(\vecv_1,\ldots,\vecv_t)$ and extend this convention with $f(\vecv^t)$ denoting $(f(\vecv_1),\ldots,f(\vecv_t))$ and $(\vecx,\vecy)^t$ denoting $(\vecx_1,\vecy_1),\ldots,(\vecx_t,\vecy_t)$.} 
$(\vecx,\vecy)^n = (\vecx_1,\vecy_1),(\vecx_2,\vecy_2),\ldots,(\vecx_n,\vecy_n)$, drawn
\emph{i.i.d.}\@ from $\datadistribution$. At each iteration $t=1,2,\ldots,n$, after
receiving input $\vecx_t$ drawn from $\datadistribution_{\!\instancespace}$, the algorithm
makes a prediction $\vecpred_t$, and next observes the true output $\vecy_t$ drawn from
$\datadistribution(\vecy|\vecx_t)$. We assume that the algorithm has access to a
\emph{conditional probability estimator} (CPE) $\empveceta_t$, which at trial $t$ returns an
estimate $\empveceta_t(\vecx_t)$ of the true conditional expectation 
$\veceta(\vecx_t)$, which the algorithm will use for issuing its prediction
$\vecpred_t$. We put the time subscript in $\empveceta_t$ as we allow the CPE to change
over time (e.g., it can be produced by an external online algorithm run on the same sequence
of instances); we assume, however, that $\empveceta_t$ can only depend on the observed data
$\vecx_t$, $(\vecx,\vecy)^{t-1}$ (i.e., it does not depend on
$\vecy_t$ and all the future instances). The CPE could be, for instance, a neural network
or boosted decision trees trained (possibly online) by minimizing some proper scoring loss.
In this work, we do not focus on the way the CPE is learned, and all our bounds on the
performance of the algorithm will depend on the estimation error of $\empveceta_t$ with
respect to the true conditional expectation $\veceta_t$. Thus, our focus is the metric-optimization decision layer, rather than learning or calibrating the CPE.
We outline the online protocol in
\cref{fig:online-protocol}.

For any label-prediction pair $(\vecy,\vecpred)$, let $\matC(\vecy,\vecpred)$ denote its
\emph{single-example confusion matrix}. In multi-class classification, 
it is an $m \times m$ matrix $\matC$ with entries defined as
$C_{ij} = y_i \pred_j \in \{0,1\}$, while in multi-label
classification, it is an $m \times 2 \times 2$ tensor $\tensorC$, where
$C_{juv} = \bm{1}\{y_j = u\} \bm{1}\{\pred_j = v\} \in \{0,1\}$,
with $j \in \{1,\ldots,m\}$ and $u,v \in \{0,1\}$, and $\bm{1}\{\cdot\}$ being
an indicator function. Given a label sequence
$\vecy^n = (\vecy_1,\ldots,\vecy_n)$ and a prediction sequence 
$\vecpred^n = (\vecpred_1,\ldots,\vecpred_n)$,
the \emph{empirical confusion matrix} $\matC(\vecy^n,\vecpred^n)=\frac1n\sum_{t=1}^n \matC(\vecy_t,\vecpred_t)$
is the average of these single-example contributions.
In the multi-class case, its $(i,j)$-entry contains the fraction
of times an instance from class $i$ was predicted as being in class $j$. 
In the multi-label
case, the empirical confusion matrix is a sequence
of $m$ binary confusion matrices, one such matrix for each label. 
In this work, we also evaluate the population version of the confusion matrix
for \emph{randomized classifiers} $\vech \colon \instancespace \to \Delta(\labelspace)$, 
where $\Delta(\labelspace)$ is a set of distributions over $\labelspace$; 
its
\emph{population confusion matrix} is defined as $\matC(\vech) = \mathbb{E}_{(\vecx,\vecy) \sim \datadistribution,
\vecpred \sim \vech(\vecx)}
[\matC(\vecy,\vecpred)]$.
In a given problem, we let
$\confusionmatrixspace$ denote the convex hull of all achievable confusion matrices, that is, 
the set of all confusion matrices that can be formed from all allowed label and prediction vectors,
as well as any of their convex combinations.

\paragraph{Utility metrics.} We maximize metrics that do not decompose into a sum over instances but are
functions $\utility:\confusionmatrixspace\to\mathbb R$ of the empirical confusion matrix.
We focus on two classes.
The first consists of differentiable
utilities $\utility(\matC)$ \emph{concave} in $\matC$. 
The second consists of \emph{linear-fractional} (LF) utilities,
\begin{equation}
\utility(\matC)=\frac{N(\matC)}{D(\matC)},\qquad
N(\matC)=\bm{A}\cdot \matC,\qquad
D(\matC)=\bm{B}\cdot \matC,
\label{eq:lf_def_setup}
\end{equation}
where $\bm{A}, \bm{B}$ have the same shape as $\matC$. LF utilities
are sometimes defined with additional constants in the numerator and denominator
(e.g., regularization), but due to the sum-to-one constraints on $\matC$, these constants can be incorporated into $\bm A$ and $\bm B$
by adding a constant to each of their entries. Examples of common utility metrics %
are summarized in~\cref{app:metric_examples}. 
The main difficulty in maximizing $\utility$ comes from the fact that the algorithm is
only evaluated at the end of the sequence by a function of all the labels and predictions,
while each prediction $\vecpred_t$ must be made immediately upon observing $\vecx_t$, and
cannot be changed in the future.

\paragraph{ETU and PU regret.}
The online prediction sequence is evaluated by the expected empirical utility
$\EE[\utility(\matC(\vecy^n,\vecpred^n))]$.  Since, without assumptions on the data
distribution, the utility cannot be meaningfully bounded in absolute terms, we compare
the performance of the algorithm to the best sequence of predictions that could have been
obtained if the inputs $\vecx^n$ were known in hindsight, that is, to the expected utility
maximizer (ETU):
\begin{equation}
\optvecy{}^n = \optvecy{}^n(\vecx^n)\in
\argmax_{\bm{z}^n}
\EE_{\vecy^n\mid\vecx^n}
\left[\utility(\matC(\vecy^n,\bm{z}^n))\right].
\label{eq:ETU_predictor}
\end{equation}
We note that the expectation over the labels is essential in the definition above:
otherwise, letting the optimal prediction depend on the observed labels $\vecy^n$ would
lead to the trivial and unreachable solution $\optvecy{}^n = \vecy^n$.
Let $\utility^{\star}_{\ETU}(\vecx^n) = \EE_{\vecy^n|\vecx^n}[\utility(\matC(\vecy^n,\optvecy{}^n))]$
denote the attained maximum expected utility in \eqref{eq:ETU_predictor}, where we explicitly
indicate its dependence on the input sample $\vecx^n$.
The corresponding \emph{ETU (online) regret} is then defined as
\begin{equation}
\regret_n^{\ETU}
:=
\EE[\utility^{\star}_{\ETU}(\vecx^n)]
-
\EE[\utility(\matC(\vecy^n,\vecpred^n))].
\label{eq:ETU_regret}
\end{equation}
We analyze two versions of the online algorithm. The \emph{label-adaptive} version may use past
labels through the current empirical confusion matrix, that is at any time $t$,
$\pred_t$ depends on $\vecx^t$ and $\vecy^{t-1}$. The \emph{label-oblivious} version uses
the inputs and CPE values but does not update its metric state with observed labels; that
is, $\pred_t$ only depends on $\vecx^t$. While the label-adaptive algorithm is potentially
more powerful, as it can adapt its predictions based on past labels, 
the label-oblivious version can be used even when the labels are not available until the end of the
prediction process, as in test-set prediction. Interestingly, our analysis shows that both methods achieve comparable regret bounds.

After observing $n$ examples, the online algorithm returns a (possibly randomized) classifier $\widehat{\vech}_n$, which is evaluated
by means of its population utility $\utility(\matC(\widehat{\vech}_n))$, where we recall that
$\matC(\widehat{\vech}_n) = \EE_{(\vecx,\vecy) \sim \datadistribution,\ \vecpred \sim \widehat{\vech}_n(\vecx)}[\matC(\vecy,\vecpred)]$.
This is compared with the \emph{optimal (PU) classifier}:\footnote{The existence of the optimal population classifier is shown by \citet{Schultheis_etal_ICLR2024} for a very general class of metrics; here we assume the PU classifier exists (for clarity of presentation), but it is not necessary for our results to hold.}
\begin{equation}
\optvech \in 
\argmax_{\vech}
\utility(\matC(\vech)), \qquad
\utility^{\star}_{\mathrm{PU}} := \utility(\matC(\vech^\star))
\label{eq:PU_classifier}
\end{equation}
and leads to the notion of the \emph{PU (population) regret}:
\begin{equation}
\regret_n^{\mathrm{PU}}
:=
\utility^{\star}_{\mathrm{PU}} 
-
\EE[\utility(\matC(\widehat{\vech}_n))].
\label{eq:pu_regret}
\end{equation}

The online algorithm is equipped with the CPE $\empveceta_t$ of the label conditionals $\veceta$, which need not be exact. All of our bounds will
be phrased in terms of its \emph{expected estimation error}, defined as:
\begin{equation}
\mathrm{Err}(\empveceta^n)= \frac{1}{n} \sum_{t=1}^n \mathbb{E} [ \|\empveceta_t(\vecx) - \veceta(\vecx)\|_1]
\label{eq:estimation_error}
\end{equation}
To state our results together for the multi-class and multi-label settings, we define constants $\aconst$ and $\bconst$,
the values of which depend on the setting: $\aconst=\bconst=1$ for the multi-class, and $\aconst=m, \bconst=2$ for the multi-label case.

\section{Concave Utilities}
\label{sec:concave}

\begin{algorithm}[t]
\caption{\OMMA for concave utilities (label-adaptive and label-oblivious versions)}
\label{alg:omma_concave}
\begin{algorithmic}[1]
\STATE Initialize $\matC_0\in\confusionmatrixspace$.
\FOR{$t=1,\ldots,n$}
  \STATE Observe $\vecx_t$ and predict
  $
  \vecpred_t\in\argmax_{\vecpred}
  \nabla\utility(\matC_{t-1})\cdot\EE_{\vecy\sim\empveceta_t(\vecx_t)}[\matC(\vecy,\vecpred)]$.
  \STATE Observe $\vecy_t$ and define
  $\bm{\Delta}_t^{\mathrm{ad}}=\matC(\vecy_t,\vecpred_t)$ and
  $\displaystyle
  \bm{\Delta}_t^{\mathrm{obl}}=
  \EE_{\vecy\sim\empveceta_t(\vecx_t)}[\matC(\vecy,\vecpred_t)]$.
  \STATE Update
  $\displaystyle
  \matC_t=\tfrac{t-1}{t}\matC_{t-1}+\tfrac1t \bm{\Delta}_t$
  with $\bm{\Delta}_t = \bm{\Delta}_t^{\mathrm{ad}}$ (adaptive)
  or $\bm{\Delta}_t = \bm{\Delta}_t^{\mathrm{obl}}$ (oblivious)
\ENDFOR
\end{algorithmic}
\end{algorithm}

We first consider differentiable concave utilities of the confusion matrix. Throughout
this section, we assume that $\utility$ is Lipschitz and smooth on
$\confusionmatrixspace$. We use the \OMMA algorithm of
\citet{kotlowski24a}: at round $t$, \OMMA linearizes the utility at the current
confusion-matrix state $\matC_{t-1}$ and solves the induced cost-sensitive problem using
the current CPE. The label-adaptive version updates $\matC_t$ using the observed label;
the label-oblivious version uses the CPE-conditional confusion contribution instead.
The algorithm is presented in \cref{alg:omma_concave}.
\Citet{kotlowski24a} prove a bound on the expected empirical utility of the
online sequence relative to the optimal PU classifier:
\begin{theorem}[OMMA bound against the PU comparator, adapted from \citet{kotlowski24a}]
\label{thm:kotlowski_omma_pu}
Assume that $\utility$ is $L$-Lipschitz and $M$-smooth on
$\confusionmatrixspace$. 
The label-adaptive
\OMMA algorithm satisfies
\[
\utility^{\star}_{\mathrm{PU}}
-
\EE[\utility(\matC(\vecy^n,\vecpred^n))]
\le
\frac{M\aconst(1+\ln n)}{n} + 2 \sqrt{\bconst} L \;\mathrm{Err}(\empveceta^n).
\]
\label{thm:kotlowski}
\end{theorem}
The theorem above compares \OMMA with the PU benchmark \eqref{eq:PU_classifier}
(population-optimal), rather than the ETU benchmark \eqref{eq:ETU_predictor}
(optimal predictions for the realized inputs $\vecx^n$).  Below, we show that,
surprisingly, for concave utilities
this PU comparison is in fact stronger: even though ETU predictions may adapt to
the observed inputs while the PU classifier cannot, the ETU benchmark is still
controlled by the PU value.  Thus \OMMA also enjoys the same bound on its ETU
regret.

\begin{restatable}[The ETU benchmark is controlled by the PU benchmark]{theorem}{concaveEtu}
\label{thm:concave_etu}
Let $\utility$ be concave. %
Then,
\[
\EE[\utility^{\star}_{\ETU}(\vecx^n)] \le \utility^{\star}_{\mathrm{PU}}
\]
As a consequence, label-adaptive OMMA has its ETU regret bounded as in
\cref{thm:kotlowski_omma_pu}.
\end{restatable}
The key observation is that the optimal PU value is concave as a function of the \emph{input distribution}.
In \cref{app:concave} we prove a similar bound (Theorem \ref{thm:label_oblivious_omma}) with additional term $\frac{M\aconst}{2n}$
for the label-oblivious version of OMMA; \citet{kotlowski24a}
treated this case only for the exact CPE.

The previous bounds concern the expected empirical utility of the sequence produced by
\OMMA. They are thus online guarantees, not yet PU guarantees: after the
sequence has ended, the online algorithm has produced a trajectory of
cost-sensitive rules, but it has not selected a single classifier for future predictions.
To obtain such a classifier in the PU setting, we use an online-to-batch conversion:
choose one of the cost-sensitive rules generated along the online trajectory uniformly at
random and deploy that rule on future inputs. This conversion shows that a single pass
over the data is enough to obtain PU regret bounds of the same order $O(n^{-1/2})$ and with
a much better dependence on $m$
as those delivered by
more involved batch reductions for complex metrics, including Frank-Wolfe and related
cost-sensitive optimization methods
\citep{Narasimhan_et_al_2015,Narasimhan_et_al_2022,
Schultheis_etal_ICLR2024}.

\begin{restatable}[Online-to-batch conversion for concave utilities]{theorem}{concavePu}
\label{thm:concave_pu}
Let $\widehat{\vech}_n$ draw $T$ uniformly from $\{1,\ldots,n\}$ and use the
cost-sensitive rule generated by the \OMMA state $\matC_{T-1}$, that
is for any $\vecx$, $\widehat{\vech}_n(\vecx) \in\argmax_{\vecpred}
  \nabla\utility(\matC_{T-1})\cdot\EE_{\vecy\sim\empveceta_T(\vecx)}[\matC(\vecy,\vecpred)]$.
Under the assumptions
of \cref{thm:kotlowski_omma_pu},
\[
\regret_n^{\mathrm{PU}}
\le
\frac{M\aconst(r+\ln n)}{n}
+
L\sqrt{\frac{\aconst}{n}}
+
2 \sqrt{\bconst} L \;\mathrm{Err}(\empveceta^n).
\]
where $r=1$ for the label-adaptive version, and $r=\tfrac32$ for the label oblivious version
of the algorithm.
\end{restatable}
The uniform draw in \cref{thm:concave_pu} converts control of the
\emph{average} online trajectory into a PU guarantee. It mixes decision
rules, rather than averaging their parameters, and does not guarantee the
same rate for the final \OMMA iterate. 
In contrast, \cref{thm:lf_pu} directly bounds \SOLO's final rule.

\section{Linear-Fractional Utilities}
\label{sec:lf}

We now turn to LF utilities, for which the analysis is motivated from the PU perspective. 
In this section we assume $0 \le \bm{A} \cdot \matC \le 1$, $\gamma \le \bm{B} \cdot \matC \le 1$
and $\utility(\matC) \le 1$
for all $\matC \in \confusionmatrixspace$ for some
$\gamma > 0$, and that every entry of $\bm{A},\bm{B}$ is bounded by $1$; all these upper bounds on $\bm{A}$ and $\bm{B}$
can always be achieved by rescaling both matrices by a constant factor which does not affect their ratio. 
The lower bound $\bm{B} \cdot \matC  \ge \gamma > 0$, while standard in the analysis of LF metrics \citep{Kotlowski_Dembczynski_2017,Narasimhan_et_al_2022,mao2025principled},
need not hold globally, that is, for every confusion matrix, 
for commonly used utilities (\cref{tab:binary-metrics}).
However, adding a small constant to the denominator in the utility definition stabilizes its values and guarantees the condition holds. 
This is also the approach we use in the experiments.  Importantly, the global
bound is not intrinsic to our approach: in \cref{app:lf_p_dependent} we give a
distribution-dependent version with a local constant $\gamma$, which is
satisfied by many metrics of interest, including $F$-measure and
Jaccard.  We keep the global assumption $\gamma > 0$ in the main text for clarity of presentation.

The LF utilities are generally not concave, so the
analysis from the previous section no longer applies. Instead, we handle this class
with the Dinkelbach transform~\citep{dinkelbach1967nonlinear,schaibleibaraki1983fractional},
a classical reduction from fractional programming that has also been used in
batch analyses of LF metrics~\citep{conf/icml/NarasimhanK015,Narasimhan_et_al_2022,
pmlr-v238-zhang24e,mao2025principled}. The key point is that a ratio can be
optimized by finding the root of a one-dimensional value function.
Specifically for LF metric \eqref{eq:lf_def_setup}, 
define the linear surrogate, parameterized by $\lambda \in [0,1]$:
\begin{equation}
\utility_{\lambda}(\matC)
=
N(\matC)-\lambda D(\matC)
=
(\bm{A}-\lambda\bm{B})\cdot\matC.
\label{eq:Dinkelbach_utility}
\end{equation}
For any candidate $\lambda\in[0,1]$, define the optimal
population value of the surrogate
\begin{equation}
\Phi(\lambda):=\max_{\vech}\utility_\lambda(\matC(\vech)).
\label{eq:Phi}
\end{equation}
Note that for any classifier $\vech$ and any scalar $\lambda$,
$\utility(\matC(\vech)) =  \frac{N(\matC(\vech))}{D(\matC(\vech))}
\ge \lambda$ if and only if 
$\utility_{\lambda}(\matC)\ge 0$. 
Thus the optimal value of the ratio $\lambda^{\star} = \max_{\vech} \utility(\matC(\vech))$ 
is the threshold at which the best achievable linear surrogate $\Phi(\lambda)$ changes sign:
\begin{restatable}[Dinkelbach root]{proposition}{dinkelbachRoot}
\label{prop:dinkelbach_main}
Let $\lambda^\star:=\utility(\matC(\optvech))=\max_{\vech}\utility(\matC(\vech))$. Then
$\Phi(\lambda^\star)=0$, $\Phi(\lambda)>0$ for $\lambda<\lambda^\star$, and
$\Phi(\lambda)<0$ for $\lambda>\lambda^\star$. 
 Moreover, 
\begin{equation}
(\lambda-\lambda^\star)\Phi(\lambda)
\le
-\gamma(\lambda-\lambda^\star)^2.
\label{eq:strong_sign}
\end{equation}
Finally, any maximizer $\vech^{\star} \in \argmax_{\vech} \utility_{\lambda^{\star}}(\matC(\vech))$
of $\utility_{\lambda^{\star}}$ is also a PU classifier for $\utility$.
\end{restatable}
The proposition has two consequences.  First, if we knew $\lambda^\star$, then
optimizing the linear surrogate $\utility_{\lambda^\star}$ would recover a PU
classifier for the original LF utility.  Second, $\lambda^\star$ is the unique
root of $\Phi$, and the strong-sign inequality \eqref{eq:strong_sign} says that
$\Phi(\lambda)$ points toward the root: it is positive below $\lambda^\star$ and
negative above it, with slope controlled by $\gamma$. This is the structure 
that the proposed stochastic approximation, \SOLO (Algorithm \ref{alg:solo_lf})
exploits. 

\begin{algorithm}[t]
\caption{\SOLO for LF utilities}
\label{alg:solo_lf}
\begin{algorithmic}[1]
\STATE Initialize $\lambda_0\in[0,1]$ and set $\alpha_t=1/(\gamma(t+1))$.
\FOR{$t=1,\ldots,n$}
  \STATE Set $\bm{G}_t=\bm{A}-\lambda_{t-1}\bm B$.
  \STATE Observe $\vecx_t$ and predict
  $\vecpred_t\in\argmax_{\vecpred}
  \bm{G}_t\cdot\EE_{\vecy\sim\empveceta_t(\vecx_t)}[\matC(\vecy,\vecpred)]$.
  \STATE Observe $\vecy_t$ and define
  $\bm{\Delta}_t^{\mathrm{ad}}=\matC(\vecy_t,\vecpred_t)$ and
  $\displaystyle
  \bm{\Delta}_t^{\mathrm{obl}}=
  \EE_{\vecy\sim\empveceta_t(\vecx_t)}[\matC(\vecy,\vecpred_t)]$.
  \STATE Update
  $\lambda_t=
  \mathrm{clip}_{[0,1]}\{\lambda_{t-1}+\alpha_t(\bm{G}_t \cdot \bm{\Delta}_t)\}$
  with $\bm{\Delta}_t = \bm{\Delta}_t^{\mathrm{ad}}$ (adaptive)
  or $\bm{\Delta}_t = \bm{\Delta}_t^{\mathrm{obl}}$ (oblivious).
\ENDFOR
\end{algorithmic}
\end{algorithm}

We now explain how a single online example provides an estimate of
\(\Phi(\lambda)\) needed for stochastic approximation.  For a fixed $\lambda$, let
$\vech_{\lambda}\in\argmax_{\vech}\utility_\lambda(\matC(\vech))$.  Since
$\utility_\lambda$ is linear in the confusion matrix, this classifier decomposes
into pointwise cost-sensitive decisions:
\begin{equation}
\vech_{\lambda}(\vecx)
\in
\argmax_{\vecpred}
(\bm A-\lambda\bm B)\cdot
\EE_{\vecy\sim\veceta(\vecx)}[\matC(\vecy,\vecpred)] .
\label{eq:pointwise_rule}
\end{equation}
Thus, if the CPE is exact, the prediction rule of \SOLO at trial $t$
is precisely the pointwise rule \eqref{eq:pointwise_rule} of $\vech_{\lambda_{t-1}}$ at $\vecx_t$.
Writing $\bm G_t=\bm A-\lambda_{t-1}\bm B$ and
$\widehat\Phi_t
=
\bm G_t\cdot\bm\Delta_t$,
we have, conditionally on the past,
\[
\EE[\widehat\Phi_t\mid (\vecx, \vecy)^{t-1}]
=
\bm G_t\cdot\matC(\vech_{\lambda_{t-1}})
= \utility_{\lambda_{t-1}}(\matC(\vech_{\lambda_{t-1}}))
=
\Phi(\lambda_{t-1}).
\]
Thus the update
$\lambda_t = \mathrm{clip}_{[0,1]} \{\lambda_{t-1}+\alpha_t\widehat\Phi_t\}
$
is exactly a Robbins--Monro stochastic approximation step for the equation
\(\Phi(\lambda)=0\).

\SOLO is close in form to \OMMA, but it uses a different scalar state.
If one set $\lambda_{t-1}=\utility(\matC_{t-1})$, then
$ \nabla\utility(\matC_{t-1}) = \frac{\bm A-\lambda_{t-1}\bm B}{D(\matC_{t-1})}$,
so the induced cost-sensitive rule would coincide with the \OMMA rule. 
For LF utilities, \SOLO instead estimates the global
Dinkelbach root. %

\begin{restatable}[ETU regret for LF utilities]{theorem}{lfEtu}
\label{thm:lf_etu}
Run \SOLO in \cref{alg:solo_lf}.  Then, for both label-adaptive and
label-oblivious updates,
\[
\regret_n^{\ETU}
\le
\frac{4}{\gamma^2\sqrt n}
+
\frac{4}{\gamma}
\sqrt{\frac{2\bconst}{\gamma}\mathrm{Err}(\empveceta^n)}
+
\frac{4\bconst}{\gamma}\mathrm{Err}(\empveceta^n)
+
\frac{2 \bconst^2 m^2}{\gamma^2 n}.
\]
\end{restatable}

\begin{restatable}[PU regret for LF utilities]{theorem}{lfPu}
\label{thm:lf_pu}
Return the classifier induced by the final root estimate:
\[
\widehat{\vech}_n(\vecx)\in
\argmax_{\vecpred}
(\bm A-\lambda_n\bm B)\cdot
\EE_{\vecy\sim\empveceta_{n+1}(\vecx)}[\matC(\vecy,\vecpred)] .
\]
Let
\[
\mathrm{Err}(\empveceta_{n+1})
=
\EE%
\|\veceta(\vecx)-\empveceta_{n+1}(\vecx)\|_1
\]
be the one-step analogue of \eqref{eq:estimation_error}.  Then
\[
\regret_n^{\mathrm{PU}}
\le
\frac{1}{\gamma}
\left[
\frac{1}{\gamma\sqrt{n+1}}
+
2\sqrt{\frac{2\bconst}{\gamma}\mathrm{Err}(\empveceta^n)}
\right]
+
\frac{4\bconst}{\gamma}\mathrm{Err}(\empveceta_{n+1}) .
\]
\end{restatable}
Note that, contrary to concave utilities, here it suffices to return the final
cost-sensitive rule of the online algorithm.
The square-root dependence on the CPE error comes from the fact that the same
approximate probabilities are used to track the Dinkelbach root.  With exact CPEs,
both the online ETU regret and the PU regret of the returned classifier scale as
$O(n^{-1/2})$.

\begin{restatable}[PU lower bound for returned classifier]{theorem}{puLowerBound}
\label{thm:pu_lower_bound}
For regularized precision $\utility(C)=\tfrac{\tp}{\tp+\fp+\nicefrac12}$,
there is $c > 0$, such that for every
 algorithm that
observes $n$ i.i.d. examples, knows the exact conditional probability $\eta(\vecx)$, and
returns a classifier $\widehat{\vech}_n$, there exists a distribution on which
\[
R_n^{\mathrm{PU}} = \utility(\matC(\optvech))
-\EE[\utility(\matC(\widehat{\vech}_n))]
\ge
\frac{c}{\sqrt n}.
\]
Thus the LF population rate is unimprovable in the general case.
\end{restatable}
The lower bound applies to all learning algorithms, including randomized ones, even when given access to the exact CPE. Since the regularized precision %
is a differentiable, Lipschitz, and smooth LF utility, \cref{thm:pu_lower_bound} establishes an $\Omega(n^{-1/2})$ minimax PU regret lower bound \emph{over the class of such LF problems}, matching, up to logarithmic factors, the rate achieved by \SOLO using exact CPEs. This result does not imply a corresponding lower bound for online ETU regret.

\section{Empirical Evaluation}
\label{sec:experiments}

The primary contribution of this work is theoretical,
aiming to formalize the ETU-to-PU connection and close known gaps
in online non-decomposable metric optimization,
particularly through the introduction of \SOLO for LF metrics.
We do not expect the proposed algorithms to yield substantial empirical gains
over existing state-of-the-art heuristics,
which often reach similar optimal operating points in practice but lack these theoretical foundations.
We specifically focus on common LF utilities, the F-measure and the Jaccard index,
to verify whether the theoretically grounded online rules match strong threshold baselines,
and whether their final states retain competitive performance on the PU test set.
Notably, while \OMMA{}’s formal guarantees apply strictly to concave utilities,
we include it in these evaluations to demonstrate that
its local linearization strategy remains a highly effective
and versatile heuristic for non-concave LF metrics in practice.
In this section, we include experimental results for both multi-label and multi-class settings.\footnote{Code to replicate the experiments is available at \url{https://github.com/mwydmuch/MOLI}.}

\paragraph{Multi-label experiments.}
We evaluate the online algorithms on four real-world multi-label datasets:
YouTube and Flickr~\citep{Tang_and_Liu_2009} with DeepWalk features~\citep{Perozzi_et_al_2014},
Mediamill~\citep{Snoek_et_al_2006}, and RCV1X~\citep{lewis2004rcv1}.
For each dataset, we pool the original train and test sets and split them into CPE train, online test,
and PU test sets with proportions 70\%/15\%/15\%. Detailed dataset split statistics are provided in~\cref{tab:datasets}.

First, we train a CPE on the CPE train set using a simple logistic regression model.
Next, we run each online method on the online test set,
where the online methods see the examples sequentially
and update their state after each example.
Finally, we evaluate the final state of the online method on the
held-out PU test set, for which the algorithm must make independent predictions using its final state.
We report macro- and micro-averaged $F_1$ and Jaccard.
The micro metrics are linear-fractional; for macro metrics, \SOLO maintains a separate root for each labelwise ratio.
We run the methods with metric-specific objectives and report the results averaged over 10 random dataset splits, with each algorithm evaluated on the same splits and shuffles to ensure a fair comparison.
Further details about the experimental setup and protocol are provided in~\cref{app:experiments}.

We compare \OMMA and \SOLO against a set of baselines.
The default baseline predicts labels with $\hat\eta_j(x) > 0.5$.
We also consider two threshold-tuning baselines that are not online methods: Thr.~$(y)$ tunes per-label thresholds for macro metrics and a single threshold for micro metrics on the online labels using the estimated $\hat{\veceta}$, 
and therefore serves as an optimistic PU-style reference. Thr.~$(\hat\eta)$ replaces labels with CPE probabilities and finds the optimal threshold on the online test set, serving as an ETU-style reference.
In addition, we report results for two online baselines. OFO~\citep{Busa-Fekete_et_al_2015, Jasinska_et_al_2016} is a consistent online algorithm for the (micro- and macro-averaged) F-measure that produces a threshold which can be used to predict on the PU set.
Greedy is an algorithm that, given the current confusion matrix, selects the prediction maximizing the expected utility after the next step; it is easily implemented for macro metrics.

\begin{figure}[t!]
    \centering
    \includegraphics[width=0.48\textwidth]{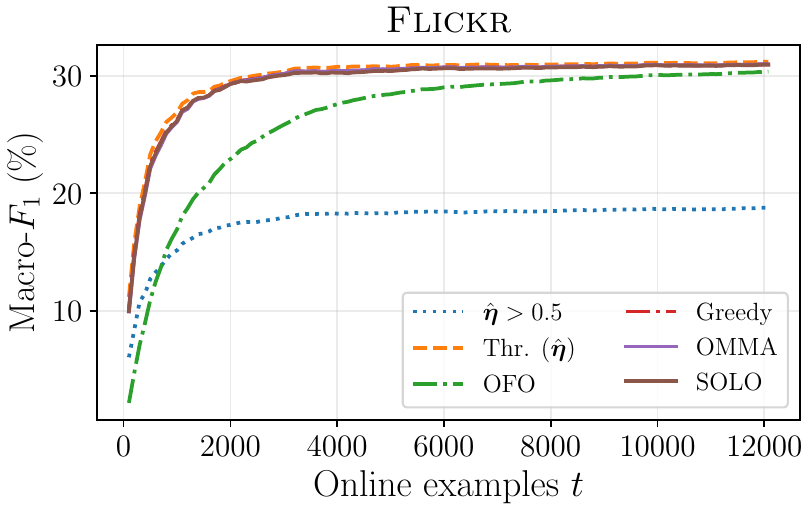}
    \hfill
    \includegraphics[width=0.48\textwidth]{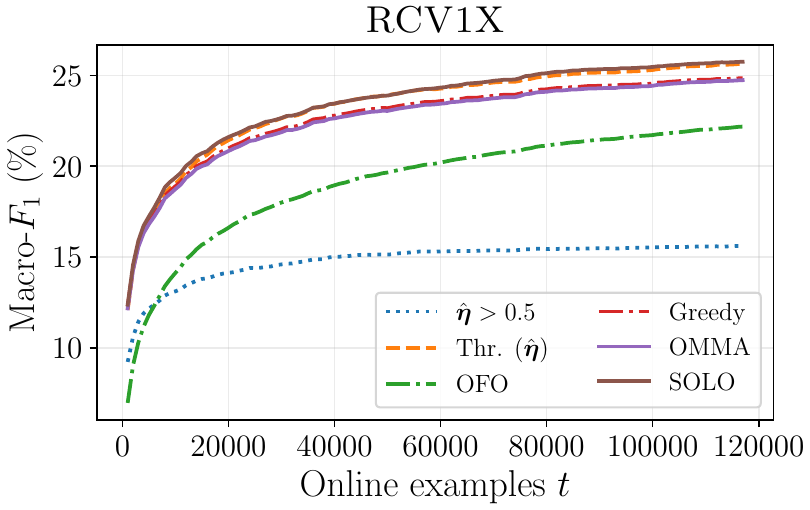}
    \caption{Incremental online macro-$F_1$ (\%) on Flickr and RCV1X, averaged over 10 runs. The first point is at $t=100$.
    Plots for all metrics and datasets are given in \cref{fig:all-plots,fig:all-plots-continued}.}
    \label{fig:main-plots}
\end{figure}

For all online algorithms that use the confusion matrix (OFO, Greedy, and \OMMA), we add a small regularization constant to each entry to bound the, away from zero.
We use $1/t$ in the normalized matrix, as in \citep{kotlowski24a}.
For \SOLO we use decaying step sizes $\alpha_t=1/(t+1)$ and initial $\lambda_0=0.5$.
\Cref{tab:multilabel-results} reports the results, and \cref{fig:main-plots} shows the incremental online performance.
We study the step-size, initial-root, and stabilization choices in \cref{app:sensitivity}.

\begin{table}[t!]
    \caption{Results for multi-label online and PU test sets (\%), averaged over 10 runs.
    The best mean in each column is in \textbf{\underline{bold underlined}}, the second best in \textbf{\textit{bold italic}}.
    Ma and Mi denote macro and micro averaging; Ja. denotes the Jaccard index.
    $\star$ marks a batch baseline; $\times$ denotes an unsupported metric for that baseline.
    Standard deviations are reported in \cref{tab:multilabel-results-std}.}
    \label{tab:multilabel-results}
    \centering
\resizebox{\linewidth}{!}{
\setlength\tabcolsep{4 pt}
\begin{tabular}{l|cccc|cccc|cccc|cccc}
\toprule
& \multicolumn{4}{c|}{Online} & \multicolumn{4}{c|}{PU} & \multicolumn{4}{c|}{Online} & \multicolumn{4}{c}{PU} \\
Method & Ma-$F_1$ & Mi-$F_1$ & Ma-Ja. & Mi-Ja. & Ma-$F_1$ & Mi-$F_1$ & Ma-Ja. & Mi-Ja. & Ma-$F_1$ & Mi-$F_1$ & Ma-Ja. & Mi-Ja. & Ma-$F_1$ & Mi-$F_1$ & Ma-Ja. & Mi-Ja. \\
\midrule
& \multicolumn{8}{c|}{\datasettable{YouTube}} & \multicolumn{8}{c}{\datasettable{Mediamill}} \\
\midrule
    $\hat \veceta \!>\!0.5$ & 22.79 & 30.97 & 15.27 & 18.32 & 22.90 & 30.86 & 15.42 & 18.25 & 4.32 & 53.64 & 3.18 & 36.65 & 4.35 & 53.65 & 3.20 & 36.66 \\
    OFO & 36.10 & 43.28 & \multicolumn{1}{c}{$\times$} & \multicolumn{1}{c|}{$\times$} & 36.35 & \textbf{\textit{43.29}} & \multicolumn{1}{c}{$\times$} & \multicolumn{1}{c|}{$\times$} & 13.29 & 58.01 & \multicolumn{1}{c}{$\times$} & \multicolumn{1}{c|}{$\times$} & 13.77 & 57.83 & \multicolumn{1}{c}{$\times$} & \multicolumn{1}{c}{$\times$} \\
    Greedy & 36.38 & \multicolumn{1}{c}{$\times$} & 24.14 & \multicolumn{1}{c|}{$\times$} & 36.37 & \multicolumn{1}{c}{$\times$} & 24.20 & \multicolumn{1}{c|}{$\times$} & 13.48 & \multicolumn{1}{c}{$\times$} & 8.63 & \multicolumn{1}{c|}{$\times$} & 13.90 & \multicolumn{1}{c}{$\times$} & 8.88 & \multicolumn{1}{c}{$\times$} \\
    \OMMA & 36.34 & \textbf{\underline{43.44}} & 24.12 & \textbf{\underline{27.75}} & \textbf{\textit{36.38}} & 43.28 & \textbf{\textit{24.21}} & \textbf{\textit{27.62}} & 13.48 & \textbf{\underline{58.11}} & 8.64 & \textbf{\underline{40.95}} & 13.87 & 57.84 & 8.86 & 40.69 \\
    \SOLO & \textbf{\underline{36.56}} & \textbf{\textit{43.42}} & \textbf{\underline{24.27}} & \textbf{\textit{27.73}} & \textbf{\underline{36.54}} & \textbf{\underline{43.29}} & \textbf{\underline{24.31}} & \textbf{\underline{27.63}} & \textbf{\textit{14.02}} & 58.07 & \textbf{\textit{8.92}} & 40.92 & \textbf{\textit{14.54}} & \textbf{\textit{57.84}} & \textbf{\textit{9.22}} & \textbf{\textit{40.69}} \\
    \midrule
    Thr. $(\vecy)^\star$ & \multicolumn{1}{c}{$\times$} & \multicolumn{1}{c}{$\times$} & \multicolumn{1}{c}{$\times$} & \multicolumn{1}{c|}{$\times$} & 36.01 & 43.26 & 23.94 & 27.60 & \multicolumn{1}{c}{$\times$} & \multicolumn{1}{c}{$\times$} & \multicolumn{1}{c}{$\times$} & \multicolumn{1}{c|}{$\times$} & \textbf{\underline{16.16}} & \textbf{\underline{57.85}} & \textbf{\underline{10.14}} & \textbf{\underline{40.70}} \\
    Thr. $(\hat \veceta)^\star$ & \textbf{\textit{36.45}} & 43.42 & \textbf{\textit{24.19}} & 27.73 & \multicolumn{1}{c}{$\times$} & \multicolumn{1}{c}{$\times$} & \multicolumn{1}{c}{$\times$} & \multicolumn{1}{c|}{$\times$} & \textbf{\underline{16.31}} & \textbf{\textit{58.10}} & \textbf{\underline{10.24}} & \textbf{\textit{40.95}} & \multicolumn{1}{c}{$\times$} & \multicolumn{1}{c}{$\times$} & \multicolumn{1}{c}{$\times$} & \multicolumn{1}{c}{$\times$} \\
    \midrule
& \multicolumn{8}{c|}{\datasettable{Flickr}} & \multicolumn{8}{c}{\datasettable{RCV1X}} \\
\midrule
    $\hat \veceta \!>\!0.5$ & 18.86 & 29.54 & 12.13 & 17.33 & 18.66 & 29.75 & 12.03 & 17.48 & 15.67 & 69.79 & 10.70 & 53.60 & 15.43 & 69.75 & 10.53 & 53.55 \\
    OFO & 30.31 & 40.65 & \multicolumn{1}{c}{$\times$} & \multicolumn{1}{c|}{$\times$} & \textbf{\textit{30.68}} & \textbf{\textit{41.22}} & \multicolumn{1}{c}{$\times$} & \multicolumn{1}{c|}{$\times$} & 22.21 & 70.75 & \multicolumn{1}{c}{$\times$} & \multicolumn{1}{c|}{$\times$} & 23.87 & \textbf{\textit{70.72}} & \multicolumn{1}{c}{$\times$} & \multicolumn{1}{c}{$\times$} \\
    Greedy & 30.93 & \multicolumn{1}{c}{$\times$} & 19.96 & \multicolumn{1}{c|}{$\times$} & 30.67 & \multicolumn{1}{c}{$\times$} & \textbf{\textit{19.83}} & \multicolumn{1}{c|}{$\times$} & 24.86 & \multicolumn{1}{c}{$\times$} & 16.69 & \multicolumn{1}{c|}{$\times$} & 25.03 & \multicolumn{1}{c}{$\times$} & \textbf{\textit{16.88}} & \multicolumn{1}{c}{$\times$} \\
    \OMMA & \textbf{\textit{30.94}} & 40.91 & \textbf{\textit{19.97}} & 25.71 & 30.66 & 41.15 & 19.83 & 25.91 & 24.74 & 70.73 & 16.61 & 54.72 & 24.99 & 70.67 & 16.85 & 54.64 \\
    \SOLO & 30.90 & \textbf{\textit{40.94}} & 19.96 & \textbf{\textit{25.74}} & \textbf{\underline{30.73}} & \textbf{\underline{41.23}} & \textbf{\underline{19.86}} & \textbf{\underline{25.97}} & \textbf{\underline{25.77}} & \textbf{\underline{70.79}} & \textbf{\textit{17.21}} & \textbf{\underline{54.79}} & \textbf{\underline{25.41}} & \textbf{\underline{70.72}} & \textbf{\underline{17.07}} & \textbf{\underline{54.70}} \\
    \midrule
    Thr. $(\vecy)^\star$ & \multicolumn{1}{c}{$\times$} & \multicolumn{1}{c}{$\times$} & \multicolumn{1}{c}{$\times$} & \multicolumn{1}{c|}{$\times$} & 29.95 & 41.20 & 19.31 & \textbf{\textit{25.94}} & \multicolumn{1}{c}{$\times$} & \multicolumn{1}{c}{$\times$} & \multicolumn{1}{c}{$\times$} & \multicolumn{1}{c|}{$\times$} & \textbf{\textit{25.10}} & 70.72 & 16.77 & \textbf{\textit{54.70}} \\
    Thr. $(\hat \veceta)^\star$ & \textbf{\underline{31.14}} & \textbf{\underline{40.95}} & \textbf{\underline{20.15}} & \textbf{\underline{25.75}} & \multicolumn{1}{c}{$\times$} & \multicolumn{1}{c}{$\times$} & \multicolumn{1}{c}{$\times$} & \multicolumn{1}{c|}{$\times$} & \textbf{\textit{25.66}} & \textbf{\textit{70.76}} & \textbf{\underline{17.27}} & \textbf{\textit{54.75}} & \multicolumn{1}{c}{$\times$} & \multicolumn{1}{c}{$\times$} & \multicolumn{1}{c}{$\times$} & \multicolumn{1}{c}{$\times$} \\
    \bottomrule
\end{tabular}

    }
\end{table}

\paragraph{Multi-class experiments.}
We also evaluate on Caltech-256~\citep{Caltech256} with VGG16 features~\citep{Simonyan2014DCNN} and LEDGAR
from LexGLUE~\citep{chalkidis-etal-2022-lexglue} with TF-IDF features, both with logistic-regression CPEs.
In single-label multi-class classification, micro-$F_1$ equals accuracy and micro-Jaccard is a strictly increasing function of accuracy. Both are therefore optimized by posterior Top-1 prediction and do not provide an informative test of LF root tracking.
We therefore optimize the following class-weighted $F_\beta$ objective, which is a single nontrivial LF ratio:
\begin{equation}
\text{CW-}F_{\beta} =
\frac{(1+\beta^2)\sum_j w_j\mathrm{tp}_j}
{(1+\beta^2)\sum_j w_j\mathrm{tp}_j +\beta^2\sum_j w_j\mathrm{fn}_j +\sum_j w_j\mathrm{fp}_j},
\label{eq:multiclass-cwf}
\end{equation}
where $\beta=0.25$ and $w_j\propto(n_j+1)^{-2}$, normalized to a mean of one, with $n_j$ being the number of training examples from class $j$ in CPE train set. 
These class marginals are supplied as task information before streaming, and the weights remain fixed within each split. 
The resulting objective generally requires cost-sensitive predictions beyond posterior Top-1.

\begin{figure}[!t]
    \centering
    \begin{minipage}[t]{0.48\linewidth}
        \vspace{0pt}
        \captionof{table}{Results for multi-class online and PU test sets, measured by $\text{CW-}F_{0.25}$ (\%) and averaged over 10 runs. The best mean in each column is in \textbf{\underline{bold underlined}}, the second best in \textbf{\textit{bold italic}}. $\star$ marks a batch baseline. Standard deviations are reported in \cref{tab:multiclass-results-std}.}
        \label{tab:multiclass-results}
        \centering
        \vspace{10pt}
        \resizebox{\linewidth}{!}{\begin{tabular}{l|rr|rr}
\toprule
 & \multicolumn{2}{|c}{\datasettable{Caltech-256}} & \multicolumn{2}{|c}{\datasettable{LEDGAR}} \\
\midrule
Method & \multicolumn{1}{|c}{Online} & \multicolumn{1}{c}{PU} & \multicolumn{1}{|c}{Online} & \multicolumn{1}{c}{PU} \\
\midrule
Top-1 & 78.34 & 80.47 & 77.72 & 79.59 \\
Greedy & 89.49 & 91.26 & \textbf{\textit{86.53}} & \textbf{\textit{87.79}} \\
\OMMA & 89.49 & 91.26 & \textbf{\textit{86.53}} & \textbf{\underline{87.80}} \\
\SOLO & \textbf{\textit{91.47}} & \textbf{\textit{92.00}} & 86.32 & 87.11 \\
\midrule
Batch plug-in$^\star$ & \textbf{\underline{92.27}} & \textbf{\underline{92.34}} & \textbf{\underline{87.48}} & 87.63 \\
\bottomrule
\end{tabular}
}
    \end{minipage}\hfill
    \begin{minipage}[t]{0.48\linewidth}
        \vspace{0pt}
        \centering
        \includegraphics[width=0.98\linewidth]{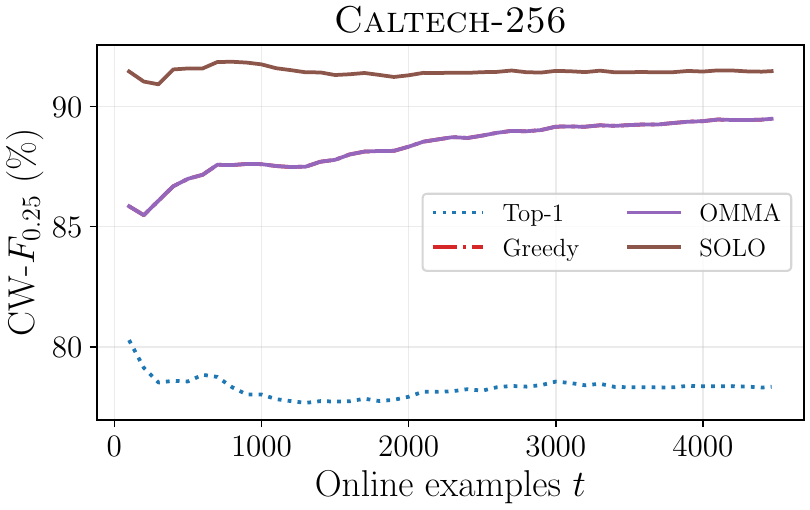}
        \caption{Incremental online $\text{CW-}F_{0.25}$ (\%) on Caltech-256, averaged over 10 runs. The first point is at $t=100$.}
        \label{fig:caltech-main-online}
    \end{minipage}
\end{figure}

We use the same pooled 70\%/15\%/15\% CPE-training/online/PU split protocol as for multi-label experiments, with 10 repetitions. 
We compare Top-1, Greedy, \OMMA, and \SOLO with a batch plug-in baseline that tunes a scalar cost parameter in the ratio-of-linear classifier family~\citep{Narasimhan_et_al_2015}. 
It selects the parameter maximizing empirical utility on the complete online partition and freezes it for PU prediction, analogously to multi-label threshold tuning. 
Its online score is an in-sample calibration reference.
\Cref{tab:multiclass-results,fig:caltech-main-online} report the final and incremental results.

\paragraph{Results summary.}
The results show that the online \OMMA and \SOLO algorithms consistently recover competitive metric-specific performance for a single pass over the online
set in comparison to baselines.
At the same time, they present little degradation after transferring to the held-out PU set.
This supports the main theoretical message of our work:
the same state that yields good finite-test performance can be used as a
population classifier, while the LF-specific Dinkelbach update is at least as
competitive as the generic \OMMA linearization on the fractional metrics tested
here. \OMMA and \SOLO remain close to the CPE-threshold ETU, PU, and batch plug-in baselines. 
Additional sensitivity experiments show that \SOLO is substantially less sensitive to confusion matrix regularization than the methods using the confusion matrix directly.
Tuning the step-size schedule may improve final performance on the online set. However, the results show that the default schedule used in all main experiments is a robust choice.

\section{Conclusion}

This work establishes a unified sequential learning framework
that seamlessly bridges the ETU and PU objectives for non-decomposable classification metrics.
We show that for smooth concave utilities, the ETU benchmark is fundamentally controlled by the PU value, 
allowing local linearization methods like \OMMA to achieve strong online and online-to-batch PU guarantees. 
To address the broader, non-concave class of linear-fractional metrics, we introduce \SOLO, 
a stochastic approximation algorithm that tracks the Dinkelbach root online. 
This approach yields near-optimal ETU and PU regret bounds of $O(n^{-1/2})$ 
while explicitly accounting for CPE errors.

Despite these strong theoretical guarantees, several limitations remain. 
A primary bottleneck of both \OMMA and \SOLO is their explicit reliance on the accuracy of the CPE; 
in scenarios with highly imbalanced data, obtaining well-calibrated probabilities is notoriously difficult 
and directly bounds the achievable regret. Second, while \SOLO theoretically justifies using the final classifier iterate for LF metrics, 
OMMA's theoretical PU guarantees for concave metrics still rely on a randomized online-to-batch conversion, 
which is often sub-optimal for practical deployment. 
Furthermore, the LF theoretical guarantees currently rely on a global denominator bound ($\gamma > 0$), 
necessitating slight regularization in practice. Finally, the theoretical picture is not yet fully closed: 
while our lower bound confirms the $O(n^{-1/2})$ rate is unimprovable for returned classifiers, 
deriving a matching unrestricted lower bound for adaptive online ETU regret 
remains a compelling open challenge for future research.

\clearpage

\begin{ack}
W. Kot{\l}owski was supported from the HORIZON-MSCA-2021-DN-01 project LEMUR no. 101073307, funded by the European Union.

\end{ack}

\bibliographystyle{plainnat}
\bibliography{new_lit}

\newpage
\clearpage
\crefalias{section}{appendix}
\appendix
\section{Examples of Utility Metrics}
\label{app:metric_examples}

This section collects common non-decomposable performance criteria and indicates which
of them fall into the LF class used in \cref{sec:lf}.  \Cref{tab:binary-metrics} gives
binary definitions in terms of true positives ($\tp=C_{11}$), false negatives
($\fn=C_{10}$), false positives ($\fp=C_{01}$), and true negatives ($\tn=C_{00}$).

\begin{table*}[t]
\caption{Examples of binary performance metrics.  The LF column indicates whether the
displayed binary metric is a linear-fractional function of the confusion matrix.}
\label{tab:binary-metrics}
\begin{center}
\resizebox{\linewidth}{!}{
\begin{tabular}{llc|llc}
\toprule
Metric & $\utility(\matC^{2\times2})$ & LF? &
Metric & $\utility(\matC^{2\times2})$ & LF? \\[2pt]
\midrule
Accuracy
& $\tp+\tn$
& yes
&
Balanced accuracy
& $\frac12\frac{\tp}{\tp+\fn}+\frac12\frac{\tn}{\tn+\fp}$
& no \\[7pt]
Recall/TPR
& $\frac{\tp}{\tp+\fn}$
& yes
&
TNR
& $\frac{\tn}{\tn+\fp}$
& yes \\[7pt]
Precision
& $\frac{\tp}{\tp+\fp}$
& yes
&
Jaccard/IoU
& $\frac{\tp}{\tp+\fp+\fn}$
& yes \\[7pt]
F$_\beta$-measure
& $\frac{(1+\beta^2)\tp}{(1+\beta^2)\tp+\beta^2\fn+\fp}$
& yes
&
G-mean
& $\sqrt{\frac{\tp\tn}{(\tp+\fn)(\tn+\fp)}}$
& no \\[7pt]
H-mean
& $2\left(\frac{\tp+\fn}{\tp}+\frac{\tn+\fp}{\tn}\right)^{-1}$
& no
&
Q-mean
& $1-\sqrt{\frac12\left(\left(\frac{\fn}{\tp+\fn}\right)^2+
\left(\frac{\fp}{\tn+\fp}\right)^2\right)}$
& no \\[7pt]
Matthews coeff.
& $\frac{\tp\tn-\fp\fn}{\sqrt{(\tp+\fp)(\tp+\fn)(\tn+\fp)(\tn+\fn)}}$
& no
&
Min
& $\min\left\{\frac{\tp}{\tp + \fn}, \frac{\tn}{\tn+\fp}\right\}$
& no \\
\bottomrule
\end{tabular}
}
\end{center}
\end{table*}

Most confusion-matrix utilities have multi-class and multi-label extensions through
micro- and macro-averaging.  By rewriting the multi-class $\matC^{m \times m}$ confusion
matrix into a multi-label confusion tensor $\tensorC^{m \times 2 \times 2}$,
\begin{equation*}
    \tensorC^{m \times 2 \times 2}(\matC^{m \times m})\!:=\!\left[ \begin{pmatrix}
    \sum\limits_{i \neq j, \ell \neq j} C_{i\ell} & \!\sum\limits_{i \neq j} C_{i j} \\
    \sum\limits_{i \neq j} C_{ji} & C_{jj}
    \end{pmatrix} \right]_{\mathrlap{j=1}}^{\mathrlap{m}} \quad\,\,,
\end{equation*}
one can define the micro- and macro-averaged versions for both multi-class and
multi-label classification as
\begin{equation*}
\begin{aligned}
    \text{Micro-}\utility(\tensorC^{m \times 2 \times 2}) &:= \utility\bigg(\frac{1}{m} \sum_{j=1}^{m} \matC_j\bigg) \,, \\
    \text{Macro-}\utility(\tensorC^{m \times 2 \times 2}) &:= \frac{1}{m} \sum_{j=1}^{m} \utility\left(\matC_j\right) \,.
\end{aligned}
\end{equation*}

Micro-averaged variants of LF metrics remain LF.  Macro-averaged variants are generally averages of LF ratios and hence need not be LF. Concave macro objectives are covered by our concave analysis, while more general composite LF objectives require separate treatment \citep{Schultheis_etal_NeurIPS2023}.
In unconstrained multi-label classification, however, both the prediction space and the macro objective decompose across labels. Thus, running \SOLO independently for each label, with a separate root estimate, is theoretically justified: the ETU and PU optima factorize label-wise, and averaging the single-label regret bounds yields corresponding guarantees for the macro-averaged metric. This is the approach used in our multi-label experiments.

\section{Notation}

We denote the Euclidean (Frobenius), $\ell_1$, and entrywise maximum norms of matrices/tensors by
\begin{align*}
\|\bm{A}\|_2 &= \Big(\sum_{ij} A_{ij}^2\Big)^{1/2}, \quad \|\bm{A}\|_1 = \sum_{ij} |A_{ij}|,
\quad \|\bm{A}\|_{\max} = \max_{ij} |A_{ij}| \quad (\text{multi-class}) \\
\|\bm{A}\|_2 &= \Big(\sum_{iuv} A_{iuv}^2\Big)^{1/2}, \quad \|\bm{A}\|_1 = \sum_{iuv} |A_{iuv}|,
\quad \|\bm{A}\|_{\max} = \max_{iuv} |A_{iuv}| \quad (\text{multi-label}) 
\end{align*}
For any prediction $\vecpred$ and any $\vecx$, we use:
\[
\matC(\veceta(\vecx), \vecpred) = \EE_{\vecy \sim \veceta(\vecx)}[\matC(\vecy, \vecpred)], \qquad
\text{and similarly}\quad
\matC(\empveceta_t(\vecx), \vecpred) = \EE_{\vecy \sim \empveceta_t(\vecx)}[\matC(\vecy, \vecpred)].
\]
Likewise, for any randomized classifier $\vech$ and any $\vecx$, 
\[
\matC(\veceta(\vecx), \vech(\vecx))
 = \EE_{\vecy\sim\veceta(\vecx), \vecpred \sim \vech(\vecx)}
[\matC(\vecy,\vecpred)], 
\]
and similarly for $\empveceta_t$.

\section{Auxiliary Facts}
\label{app:smoothness}

\begin{lemma}[Empirical utility versus population utility]
\label{lem:empirical_vs_population}
Let $\vech$ be any fixed classifier independent of the data sequence $(\vecx,\vecy)^n$, and let
$\vecpred_t=\vech(\vecx_t)$.  If $\utility$ is $M$-smooth, then
\[
\left|
\EE[\utility(\matC(\vecy^n,\vecpred^n))]
-
\utility(\EE[\matC(\vecy^n,\vecpred^n)])
\right|
\le
\frac{M\aconst}{2n}.
\]
\end{lemma}

\begin{proof}
Write
\[
\matC_n=\frac1n\sum_{t=1}^n \bm Z_t
\quad\text{with~~~}
\bm Z_t:=\matC(\vecy_t,\vech(\vecx_t)),
\qquad \text{and~~~}
\bar{\matC}:=\EE[\matC_n].
\]
By $M$-smoothness, for
any two confusion matrices $\matC,\matC'$,
\[
- \frac{M}{2}\|\matC-\matC'\|^2 \le \utility(\matC)-\utility(\matC')
-
\nabla\utility(\matC')\cdot(\matC-\matC')
\le
\frac{M}{2}\|\matC-\matC'\|^2 .
\]
Setting $\matC=\matC_n$ and
$\matC'=\bar{\matC}$ in the above and then taking expectations, gives
\[
\left|
\EE[\utility(\matC_n)]-\utility(\EE[\matC_n])
\right|
\le
\frac{M}{2}\EE\|\matC_n-\EE[\matC_n]\|_2^2,
\]
as the first-order term disappears:
\[
\EE[\nabla\utility(\bar{\matC})\cdot(\matC_n-\bar{\matC})]
=\nabla\utility(\bar{\matC})\cdot(\EE[\matC_n] - \bar{\matC})
=0.
\]
It remains to bound the variance term.  Since the examples are i.i.d. and the
classifier is fixed independently of the data%
, the random matrices
$\bm Z_1,\ldots,\bm Z_n$ are i.i.d.  Therefore
\[
\begin{aligned}
\EE\|\matC_n-\EE[\matC_n]\|_2^2
&=
\EE\left\|
\frac1n\sum_{t=1}^n(\bm Z_t-\EE[\bm Z_t])
\right\|_2^2  \\
&=
\frac1n\EE\|\bm Z_1-\EE[\bm Z_1]\|_2^2
\le
\frac1n\EE\|\bm Z_1\|_2^2 .
\end{aligned}
\]
A single-example multi-class
confusion matrix has squared norm $1$ (as there is only one non-zero entry equal to $1$); a single-example multi-label confusion
tensor has at most $m$ nonzero entries (one per label), each equal to one, and hence squared norm
at most $m$.  Thus $\EE\|\bm Z_1\|_2^2\le \aconst$, which proves the claim.
\end{proof}

\begin{lemma}[Smoothness transfer for label-oblivious strategies]
\label{lem:conditional_smoothness_oblivious}
Consider a label-oblivious prediction strategy $\vecpred_1,\ldots,\vecpred_n$, where
$\vecpred_t$ is a function of the inputs $\vecx^n$ and auxiliary randomness 
$\xi^n$ (independent of the data), %
but not of the labels $\vecy^n$.  Let
\[
\matC_n = \frac1n\sum_{t=1}^n \matC(\vecy_t,\vecpred_t)
\]
denote the empirical confusion matrix and let
\[
\widetilde{\matC}_n
:=
\frac1n\sum_{t=1}^n
\EE[\matC(\vecy_t,\vecpred_t)\mid\vecx^n,\xi^n]
\]
denote the average of conditional means.
If $\utility$ is $M$-smooth, then
\[
\left|
\EE[\utility(\matC_n)]
-
\EE[\utility(\widetilde{\matC}_n)]
\right|
\le
\frac{M\aconst}{2n}.
\]
\end{lemma}

\begin{proof}
Define the realized and conditional single-round contributions
\[
\bm Z_t:=\matC(\vecy_t,\vecpred_t),
\qquad
\bm U_t:=
\EE[\bm Z_t\mid\vecx^n,\xi^n],
\qquad
\bm D_t:=\bm Z_t-\bm U_t .
\]
Then
\[
\matC_n-\widetilde{\matC}_n
=
\frac1n\sum_{t=1}^n \bm D_t,
\qquad
\EE[\bm D_t\mid\vecx^n,\xi^n]=0 .
\]
Similarly as in the proof of \cref{lem:empirical_vs_population},
the $M$-smoothness of $\utility$ gives
\[
- \frac{M}{2}\|\matC_n-\widetilde{\matC}_n\|^2_2 \le \utility(\matC_n)-\utility(\widetilde{\matC}_n)
-
\nabla\utility(\widetilde{\matC}_n)\cdot(\matC_n-\widetilde{\matC}_n)
\le
\frac{M}{2}\|\matC_n-\widetilde{\matC}_n\|^2_2 .
\]
Taking
expectations, the first-order term vanishes:
\begin{align*}
\EE[\nabla\utility(\widetilde{\matC}_n)\cdot(\matC_n-\widetilde{\matC}_n)]
&=
\frac1n\sum_{t=1}^n
\EE[\nabla\utility(\widetilde{\matC}_n)\cdot\bm D_t] \\
&=
\frac1n\sum_{t=1}^n
\EE\!\left[
\nabla\utility(\widetilde{\matC}_n)\cdot
\EE[\bm D_t\mid\vecx^n,\xi^n]
\right]
=0.
\end{align*}
Therefore
\[
\left|
\EE[\utility(\matC_n)]
-
\EE[\utility(\widetilde{\matC}_n)]
\right|
\le
\frac{M}{2}\EE\|\matC_n-\widetilde{\matC}_n\|^2_2.
\]
It remains to compute the second moment.  Expanding the square,
\[
\EE\|\matC_n-\widetilde{\matC}_n\|_2^2
=
\frac1{n^2}\sum_{t=1}^n\EE\|\bm D_t\|^2_2
+
\frac2{n^2}\sum_{1\le s<t\le n}\EE[\bm D_s\cdot\bm D_t].
\]
We now use the assumption that the classifier is label-oblivious, which implies
that for $s \neq t$, $\bm D_s$ and $\bm D_t$ are independent given $(\vecx^n,\xi^n)$,
and each has conditional mean zero by construction. 
The cross terms thus vanish:
\[
\EE[\bm D_s\cdot\bm D_t]
=
\EE\!\left[
\EE[\bm D_s\cdot\bm D_t\mid\vecx^n,\xi^n]
\right]
=0,
\]
For the diagonal terms,
\[
\EE\|\bm D_t\|^2_2
=
\EE\|\bm Z_t-\EE[\bm Z_t\mid\vecx^n,\xi^n]\|^2_2
\le
\EE\|\bm Z_t\|^2_2
\le \aconst,
\]
where we used the same bound on a single-example confusion
contribution as in \cref{lem:empirical_vs_population}.  Therefore
$\EE\|\matC_n-\widetilde{\matC}_n\|^2_2\le \aconst/n$, which proves the result.
\end{proof}

\begin{lemma}[Lipschitz transfer for adaptive strategies]
\label{lem:conditional_smoothness_adaptive}
Consider a predictable sequence of classifiers
$\vech_t:\instancespace\to\Delta(\labelspace)$, where $\vech_t$ is a function of
$(\vecx,\vecy)^{t-1}$ and auxiliary randomness $\xi^t$ (independent of the data), 
but not of the fresh pair
$(\vecx_t,\vecy_t)$. %
Let $\vecpred_t\sim\vech_t(\vecx_t)$ and let
\[
\matC_n = \frac1n\sum_{t=1}^n \matC(\vecy_t,\vecpred_t)
\]
denote the empirical confusion matrix and let
\[
\widetilde{\matC}_n
:=
\frac1n\sum_{t=1}^n
\matC(\vech_t)
\]
denote the average population confusion matrix of these classifiers.
If $\utility$ is $L$-Lipschitz, then
\[
\left|
\EE[\utility(\matC_n)]
-
\EE[\utility(\widetilde{\matC}_n)]
\right|
\le
L \sqrt{\frac{\aconst}{n}}.
\]
\end{lemma}

\begin{proof}
Define the realized and conditional single-round contributions
\[
\bm Z_t:=\matC(\vecy_t,\vecpred_t),
\qquad
\bm U_t:=
\matC(\vech_t),
\qquad
\bm D_t:=\bm Z_t-\bm U_t .
\]
Then
\[
\matC_n-\widetilde{\matC}_n
=
\frac1n\sum_{t=1}^n \bm D_t,
\qquad
\EE[\bm D_t\mid(\vecx,\vecy)^{t-1},\xi^t]=0 .
\]
Moreover,
\[
\EE\|\matC_n-\widetilde{\matC}_n\|^2_2
=
\EE\left\| \frac1n\sum_{t=1}^n \bm D_t \right\|^2_2
=
\frac1{n^2}\sum_{t=1}^n\EE\|\bm D_t\|^2_2
+
\frac2{n^2}\sum_{1\le s<t\le n}\EE[\bm D_s\cdot\bm D_t].
\]
For $s<t$, $\bm D_s$ is measurable with respect to
$((\vecx,\vecy)^{t-1},\xi^t)$, while
\[
\EE[\bm D_t\mid(\vecx,\vecy)^{t-1},\xi^t]=0.
\]
Hence
\[
\EE[\bm D_s\cdot\bm D_t]
=
\EE\!\left[
\bm D_s\cdot
\EE[\bm D_t\mid(\vecx,\vecy)^{t-1},\xi^t]
\right]
=0 .
\]
For the diagonal terms,
\[
\EE\|\bm D_t\|^2_2
=
\EE\|\bm Z_t-\matC(\vech_t)\|^2_2
\le
\EE\|\bm Z_t\|^2_2
\le \aconst,
\]
where the last inequality uses the same bound on a single-example confusion
contribution as in \cref{lem:empirical_vs_population}, so that
\[
\EE\|\matC_n-\widetilde{\matC}_n\|^2_2 \le \frac{\aconst}{n}.
\]
Finally,
using Lipschitzness of $\utility$ and Jensen's inequality,
\[
\left(
\EE[\utility(\matC_n)]
-
\EE[\utility(\widetilde{\matC}_n)]
\right)^2
\le \EE\left[ ( \utility(\matC_n)
-
\utility(\widetilde{\matC}_n))^2\right]
\le L^2 \EE\left[ \|\matC_n-\widetilde{\matC}_n\|^2_2 \right]
\le \frac{L^2 \aconst}{n},
\]
and the statement follows by taking square root on both sides.
\end{proof}

\begin{lemma}[Perturbation bound]
\label{lem:CPE_perturbation}
For any input $\vecx$ and prediction $\vecpred$:
\begin{align*}
\|\matC(\veceta(\vecx),\vecpred)
- \matC(\empveceta(\vecx),\vecpred)
\|_2
&\le \sqrt{\bconst} \|\veceta(\vecx) - \empveceta(\vecx)\|_2, \\
\|\matC(\veceta(\vecx),\vecpred)
- \matC(\empveceta(\vecx),\vecpred)
\|_1
&\le \bconst \|\veceta(\vecx) - \empveceta(\vecx)\|_1, 
\end{align*}
\end{lemma}
\begin{proof}
Denote:
\[
\bm\Delta = \matC(\veceta(\vecx),\vecpred)
- \matC(\empveceta(\vecx),\vecpred)
\]
For multi-class classification, $\bm\Delta$ is a matrix with entries equal to $\bm\Delta_{ij} = (\eta_i(\vecx) - \empeta_{i}(\vecx))\pred_{j}$. Due to one-hot constraint $\sum_{j} \pred_{j}=1$, we get that for any $\vecpred$,
$\|\bm \Delta\|_2^2 = \sum_{i=1}^m |\eta_i(\vecx) - \empeta_{i}(\vecx)|^2 = \|\veceta(\vecx) - \empveceta(\vecx)\|_2^2$, or equivalently,
$\|\bm \Delta\|_2 = \|\veceta(\vecx) - \empveceta(\vecx)\|_2$.
Similarly, $\|\bm{\Delta}\|_1 = \|\veceta(\vecx)-\empveceta(\vecx)\|_1$.
For multi-label classification $\bm\Delta$ is a sequence of $m$ matrices of size $2 \times 2$, with $i$-th matrix having entries
\[
\begin{pmatrix}
(\empeta_{i}(\vecx) - \eta_i(\vecx))(1-\pred_i) & (\empeta_{i}(\vecx) - \eta_i(\vecx))\pred_i \\
(\eta_i(\vecx) - \empeta_{i}(\vecx))(1-\pred_i) & (\eta_i(\vecx) - \empeta_{i}(\vecx))\pred_i
\end{pmatrix},
\]
so that $\|\bm \Delta\|_2^2 = 2 \sum_{i=1}^m |\eta_i(\vecx) - \empeta_{i}(\vecx)|^2 =
2 \|\veceta(\vecx) - \empveceta(\vecx)\|_2^2$, or equivalently,
$\|\bm \Delta\|_2 = \sqrt{2} \|\veceta(\vecx) - \empveceta(\vecx)\|_2$;
and likewise
$\|\bm \Delta\|_1 = 2 \|\veceta(\vecx) - \empveceta(\vecx)\|_1$
\end{proof}

\section{Concave Utilities: Proofs}
\label{app:concave}

We first compare the ETU and PU benchmarks (\cref{thm:concave_etu}), then prove the online guarantee for
label-oblivious \OMMA (\cref{thm:label_oblivious_omma}), and finally give the online-to-batch conversion (\cref{thm:concave_pu}).

\subsection{Comparing the ETU and PU benchmarks}
The key observation is that the optimal PU value is \emph{concave as a function of
the input distribution}, with the conditional label distribution held fixed.

For any input distribution $\nu$ over $\instancespace$ and any randomized classifier $\vech$, let
\begin{equation}
\matC_\nu(\vech)
:=
\EE_{\vecx\sim\nu}
[\matC(\veceta(\vecx),\vech(\vecx))]
\label{eq:C_nu_vech}
\end{equation}
be the population confusion matrix of a possibly randomized classifier $\vech$, and define
\begin{equation}
F_\utility(\nu):=\sup_{\vech}\utility(\matC_\nu(\vech)).
\label{eq:F_nu}
\end{equation}
In particular, when $\nu = \datadistribution_{\mathcal{X}}$, $\matC_{\nu}(\vech)$ is
the usual population confusion matrix $\matC(\vech)$, while 
$F_{\utility}(\nu)$ is the utility achieved by the PU classifier.
\begin{proposition}[Concavity of the value functional]
\label{prop:F_concave}
If $\utility$ is concave, then the map $\nu\mapsto F_\utility(\nu)$ defined in
\eqref{eq:F_nu} is concave in the input distribution $\nu$.
\end{proposition}

\begin{proof}
Fix two input distributions $\nu_1,\nu_2$, a mixing coefficient $\alpha\in(0,1)$, and write
their convex combination as $\nu:=\alpha \nu_1+(1-\alpha)\nu_2$.
Let $\vech_1,\vech_2$ be two possibly randomized classifiers, and let
\[
\matC_{\nu_i}(\vech_i)
=
\EE_{\vecx\sim \nu_i}  [\matC(\veceta(\vecx),\vech_i(\vecx))]
\qquad (i=1,2),
\]
be the confusion matrix of classifier $\vech_i$ over distribution $\nu_i$.

Under the mixture law $\nu$, define a randomized classifier $\bar{\vech}$ as
follows: at input $\vecx$, choose the prediction of $\vech_1$ with probability
$p_1(\vecx) = \alpha\,\frac{\mathrm{d}\nu_1}{\mathrm{d}\nu}(\vecx)$ and that of $\vech_2$ with probability
$p_2(\vecx) = (1-\alpha)\,\frac{\mathrm{d}\nu_2}{\mathrm{d}\nu}(\vecx)$ (since $\alpha \nu_1\ll \nu$ and $(1-\alpha)\nu_2\ll \nu$, the Radon-Nikodym derivatives exist, and these probabilities are well-defined and satisfy $p_1(\vecx) + p_2(\vecx) = 1$ $\nu$-almost surely).

The resulting confusion matrix of $\bar{\vech}$ under $\nu$ is
\begin{align*}
\matC_{\nu}(\bar{\vech}) &= \EE_{\vecx\sim \nu} [\matC(\veceta(\vecx),\bar{\vech}(\vecx))] 
=
\EE_{\vecx\sim \nu} \left[ p_1(\vecx)
\matC(\veceta(\vecx),\vech_1(\vecx))
+ p_2(\vecx) \matC(\veceta(\vecx),\vech_2(\vecx)) \right] \\
&= \int \alpha\,\frac{\mathrm{d}\nu_1}{\mathrm{d}\nu}(\vecx)
\matC(\veceta(\vecx),\vech_1(\vecx)) \mathrm{d} \nu (\vecx)
+ \int (1-\alpha)\,\frac{\mathrm{d}\nu_2}{\mathrm{d}\nu}(\vecx)
\matC(\veceta(\vecx),\vech_2(\vecx)) \mathrm{d} \nu (\vecx) \\
&= 
\alpha \EE_{\vecx\sim \nu_1}
[\matC(\veceta(\vecx),\vech_1(\vecx))]
+(1-\alpha) \EE_{\vecx\sim \nu_2}
[\matC(\veceta(\vecx),\vech_2(\vecx))] \\
&= \alpha \matC_{\nu_1}(\vech_1)
 + (1-\alpha) \matC_{\nu_2}(\vech_2).
\end{align*}
Therefore
\begin{align*}
F_\utility(\nu) = \sup_{\vech} \utility(\matC_{\nu}(\vech))
&\ge
\utility(\matC_{\nu}(\bar{\vech}))
= \utility\left(\alpha \matC_{\nu_1}(\vech_1) 
 + (1-\alpha) \matC_{\nu_2}(\vech_2)\right) \\
&\ge
\alpha \utility(\matC_{\nu_1}(\vech_1))+(1-\alpha)\utility(\matC_{\nu_2}(\vech_2)),
\end{align*}
where the last inequality follows from the concavity of $\utility$. Since $\vech_1,\vech_2$ were
chosen arbitrarily, the inequality holds for any $\vech_1,\vech_2$, and thus
\begin{align*}
F_\utility(\nu)
&\ge 
\sup_{\vech_1,\vech_2} \left\{\alpha \utility(\matC_{\nu_1}(\vech_1))+(1-\alpha)\utility(\matC_{\nu_2}(\vech_2)) \right\} \\
&=  \alpha \sup_{\vech_1}
\left\{\utility(\matC_{\nu_1}(\vech_1)) \right\}
+ (1-\alpha) \sup_{\vech_2}
\left\{\utility(\matC_{\nu_2}(\vech_2)) \right\} \\
&= \alpha F_\utility(\nu_1) + (1-\alpha) F_\utility(\nu_2),
\end{align*}
which was to be shown.
\end{proof}

\concaveEtu*
\begin{proof}
Given inputs $\vecx^n$, define the
ETU optimal predictions \eqref{eq:ETU_predictor}:
\[
\optvecy{}^n = 
\argmax_{\vecpred^n}
\EE_{\vecy^n\mid\vecx^n}
\left[\utility(\matC(\vecy^n,\vecpred^n))\right],
\]
where we keep the dependence of $\optvecy{}^n = \optvecy{}^n(\vecx^n)$ implicit for the
clarity of presentation.
By Jensen's inequality,
\begin{equation}
\utility^{\star}_{\ETU}(\vecx^n) = \EE_{\vecy^n\mid\vecx^n}
\left[\utility(\matC(\vecy^n,\optvecy{}^n))\right]
\le 
\utility\left(\EE_{\vecy^n\mid\vecx^n}[\matC(\vecy^n,\optvecy{}^n)] \right)  
\label{eq:Jensen_PU_ETU_reduction}
\end{equation}
Note that the predictions $\optvecy{}^n$ might not correspond to any classifier $\vech \colon \instancespace \to \labelspace$, as if the same input appears more than once, e.g. $\vecx_i = \vecx_j$ for some $i \neq j$, we could still have $\optvecy_i \neq \optvecy_j$, while we would need to have $\vech(\vecx_i)=\vech(\vecx_j)$ for any classifier $\vech$.
However, we can show that the
confusion matrix 
$\EE_{\vecy^n\mid\vecx^n}[\matC(\vecy^n,\optvecy{}^n)] $
in \eqref{eq:Jensen_PU_ETU_reduction}
can be realized by some \emph{randomized} classifier. To this end, for
any input $\vecx$, let $\mathcal{I}_{\vecx} = \{t : \vecx_t = \vecx\}$ (if $\vecx$ does not appear in the sequence $\vecx^n$, then $\mathcal{I}_{\vecx} = \emptyset$).
Define a randomized classifier $\vech_{\vecx^n}$ by choosing at any input $\vecx$ one
of the predictions $\{\optvecy_t :t\in \mathcal{I}_{\vecx}\}$
uniformly at random; if $\mathcal{I}_{\vecx} = \emptyset$, set $\vech_{\vecx^n}(\vecx)$ arbitrarily. 
Then
\begin{align*}
\EE_{\vecy^n\mid\vecx^n}[\matC(\vecy^n,\optvecy{}^n)]
&= 
\frac{1}{n} \sum_{t=1}^n \EE_{\vecy \sim \veceta(\vecx_t)} [\matC(\vecy,\optvecy_t)] \\
&= \frac{1}{n} \sum_{t=1}^n \EE_{\vecy \sim \veceta(\vecx_t)} \EE_{\vecpred_t \sim \vech_{\vecx^n}(\vecx_t)} [\matC(\vecy,\vecpred_t)] \\
&= \matC_{\nu_n}(\vech_{\vecx^n}),
\end{align*}
where $\nu_n = \frac{1}{n} \sum_{t=1}^n \delta_{\vecx_t}$ is the empirical
input distribution over sequence $\vecx^n$ and we used definition
\eqref{eq:C_nu_vech}.
By \eqref{eq:Jensen_PU_ETU_reduction},
\[
\EE_{\vecy^n\mid\vecx^n}
\left[\utility(\matC(\vecy^n,\optvecy{}^n(\vecx^n)))\right]
\le 
\utility\left(\matC_{\nu_n}(\vech_{\vecx^n}) \right)  
\le
\sup_{\vech}
\utility\left(\matC_{\nu_n}(\vech) \right)  
= F_{\utility}(\nu_n).
\]
Taking expectation over $\vecx^n$ on both sides and using concavity of $F_{\utility}$
(Proposition \ref{prop:F_concave}),
\[
\EE \Big[\underbrace{\utility(\matC(\vecy^n,\optvecy{}^n(\vecx^n)))}_{\utility^{\star}_{\ETU}(\vecx^n)}\Big]
\le F_{\utility}(\EE[\nu_n])
= F_{\utility}(\datadistribution_{\instancespace})
= \underbrace{\sup_{\vech} \utility(\matC(\vech))}_{\utility^{\star}_{\mathrm{PU}}}.
\]
\end{proof}

\subsection{Online regret for label-oblivious OMMA}
In what follows, we assume that the
label-obliviousness applies to the entire prediction
strategy, including the CPE, that is $\empveceta_t$ does not depend on $\vecy^{t-1}$.

\begin{theorem}[Label-oblivious \OMMA with approximate CPE]
\label{thm:label_oblivious_omma}
Assume that $\utility$ is concave, $L$-Lipschitz, and $M$-smooth on
$\confusionmatrixspace$.  The
label-oblivious version of \OMMA satisfies
\[
\utility^{\star}_{\mathrm{PU}}
-
\EE[\utility(\matC(\vecy^n,\vecpred^n))]
\le
\frac{M\aconst(1+\ln n)}{n}
+
\frac{M\aconst}{2n}
+
2\sqrt{\bconst} L\,\mathrm{Err}(\empveceta^n).
\]
Consequently, its ETU regret is bounded by the same right-hand side.
\end{theorem}

\begin{proof}
Let $\optvech$ be the optimal PU classifier, that is $\utility^{\star}_{\mathrm{PU}} = \utility(\matC(\optvech))$.
Let $\widehat{\matC}_t$ be the internal state of label-oblivious \OMMA, which
can be written as:
\[
\widehat{\matC}_t
=
\frac1t\sum_{s=1}^t\matC(\empveceta_s(\vecx_s), \vecpred_s).
\]
Also denote
\[
\bm G_{t-1}=\nabla\utility(\widehat{\matC}_{t-1}),
\qquad \text{and} \quad
\matC^\star=\matC(\optvech).
\]
We first control the internal trajectory of the algorithm.  By concavity,
\begin{equation}
\utility(\matC^\star)-\utility(\widehat{\matC}_{t-1})
\le
\bm G_{t-1}\cdot(\matC^\star-\widehat{\matC}_{t-1}).
\label{eq:concavity_label_oblivious}
\end{equation}
By $M$-smoothness and the update:
$$\widehat{\matC}_t=\frac{t-1}{t} \widehat{\matC}_{t-1} + \frac{1}{t} \matC(\empveceta_t(\vecx_t), \vecpred_t) = \widehat{\matC}_{t-1}
+\frac{1}{t}(\matC(\empveceta_t(\vecx_t), \vecpred_t)-\widehat{\matC}_{t-1}),$$ we get
\[
\utility(\widehat{\matC}_t)
\ge
\utility(\widehat{\matC}_{t-1})
+
\frac1t\bm G_{t-1}\cdot
(\matC(\empveceta_t(\vecx_t), \vecpred_t)-\widehat{\matC}_{t-1})
-
\frac{M}{2t^2}
\|\matC(\empveceta_t(\vecx_t), \vecpred_t)-\widehat{\matC}_{t-1}\|_2^2 .
\]
Both $\matC(\empveceta_t(\vecx_t), \vecpred_t)$ and $\widehat{\matC}_{t-1}$ belong to the convex hull
of single-example confusion contributions; hence
$\|\matC(\empveceta_t(\vecx_t), \vecpred_t)-\widehat{\matC}_{t-1}\|_2^2\le 2\aconst$, by the same arguments
as in, e.g., the proof of \cref{lem:empirical_vs_population}.  Multiplying the last
inequality by $t$ and using \eqref{eq:concavity_label_oblivious} gives
the recursion
\begin{equation}
t\bigl(\utility(\matC^\star)-\utility(\widehat{\matC}_t)\bigr)
\le
(t-1)\bigl(\utility(\matC^\star)
-\utility(\widehat{\matC}_{t-1})\bigr)
+
\bm G_{t-1}\cdot(\matC^\star-\matC(\empveceta_t(\vecx_t), \vecpred_t))
+
\frac{M\aconst}{t}.
\label{eq:intermediate}
\end{equation}
We now bound the linear term. First, condition on all past observations $(\vecx,\vecy)^{t-1}$
that determine $\widehat{\matC}_{t-1}$, $\bm G_{t-1}$, and the CPE
$\empveceta_t$. The classification rule of the algorithm at trial $t$ selects
$$\vecpred_t\in\argmax_{\vecpred}\bm G_{t-1}\cdot
\matC(\empveceta_t(\vecx_t),\vecpred).$$
Using \cref{lem:CPE_perturbation}
\[
\|\matC(\empveceta_t(\vecx_t),\vecpred) - \matC(\veceta(\vecx_t),\vecpred)\|_2
\le
\sqrt{\bconst}\|\empveceta_t(\vecx_t)-\veceta(\vecx_t)\|_2,
\]
and $\|\bm G_{t-1}\|_2\le L$, which follows from the Lipschitzness of $\utility$, we have for any $\vecpred$,
\begin{align*}
\bm G_{t-1}\cdot \bm \matC(\veceta(\vecx_t),\vecpred)
&\le
\bm G_{t-1}\cdot \matC(\empveceta_t(\vecx_t),\vecpred)
+
\|\bm{G}_{t-1}\|_2\|\matC(\empveceta_t(\vecx_t),\vecpred) - 
\matC(\veceta(\vecx_t),\vecpred)\|_2 \\
&\le
\bm G_{t-1}\cdot \matC(\empveceta_t(\vecx_t),\vecpred)
+ \sqrt{\bconst} L\|\empveceta_t(\vecx_t)-\veceta(\vecx_t)\|_2 \\
&\le
\max_{\vecpred}
\bm G_{t-1}\cdot \matC(\empveceta_t(\vecx_t),\vecpred)
+ \sqrt{\bconst} L\|\empveceta_t(\vecx_t)-\veceta(\vecx_t)\|_2 \\
&= 
\bm G_{t-1}\cdot \matC(\empveceta_t(\vecx_t),\vecpred_t)
+ \sqrt{\bconst} L\|\empveceta_t(\vecx_t)-\veceta(\vecx_t)\|_2,
\end{align*}
where the last equality follows from the definition of $\vecpred_t$.
In particular, the above applies to the prediction of the PU classifier at $\vecx_t$,
$\vecpred = \vech^{\star}(\vecx_t)$, which after taking expectation over the fresh
input $\vecx_t$ gives
\[
\bm G_{t-1}\cdot \bm \matC^{\star}
\le
\EE_{\vecx_t}[
\bm G_{t-1}\cdot \matC(\empveceta_t(\vecx_t),\vecpred_t)]
+ \sqrt{\bconst} L\EE_{\vecx_t}\|\empveceta_t(\vecx_t)-\veceta(\vecx_t)\|_2.
\]
Thus, taking expectation of \eqref{eq:intermediate} and plugging the above yields
\[
t\bigl(\utility(\matC^\star)-\EE[\utility(\widehat{\matC}_t)]\bigr)
\le
(t-1)\bigl(\utility(\matC^\star)
-\EE[\utility(\widehat{\matC}_{t-1})]\bigr)
+
\sqrt{\bconst} L\EE_{\vecx_t}\|\empveceta_t(\vecx_t)-\veceta(\vecx_t)\|_2
+
\frac{M\aconst}{t}.
\]
Summing over $t=1,\ldots,n$, using
$\sum_{t=1}^n t^{-1}\le 1+\ln n$, and the fact that $\|\cdot\|_2 \le \|\cdot\|_1$ gives
\begin{equation}
\utility(\matC^\star)
-
\EE[\utility(\widehat{\matC}_n)]
\le
\frac{M\aconst(1+\ln n)}{n}
+
\sqrt{\bconst} L\,\mathrm{Err}(\empveceta^n).
\label{eq:recursion_bound}
\end{equation}
Define
\[
\widetilde{\matC}_n = \frac{1}{n} \sum_{t=1}^n \matC(\veceta(\vecx_t), \vecpred_t).
\]
By Lipschitzness,
\begin{align*}
|\utility(\widehat{\matC}_n)
- \utility(\widetilde{\matC}_n)| &\le L \|\widehat{\matC}_n
- \widetilde{\matC}_n \|_2 \\
&= L \left\|\frac{1}{n} \sum_{t=1}^n (\matC(\empveceta_t(\vecx_t), \vecpred_t) - \matC(\veceta(\vecx_t), \vecpred_t))\right\|_2 \\
&\le \frac{L}{n} \sum_{t=1}^n \left\| \matC(\empveceta_t(\vecx_t), \vecpred_t) - \matC(\veceta(\vecx_t), \vecpred_t)\right\|_2 \\
&\le \frac{\sqrt{\bconst} L}{n} \sum_{t=1}^n \|\empveceta_t(\vecx_t)-\veceta(\vecx_t)\|_2 \\
&\le \frac{\sqrt{\bconst} L}{n} \sum_{t=1}^n \|\empveceta_t(\vecx_t)-\veceta(\vecx_t)\|_1,
\end{align*}
so that
\[
\EE\left[|\utility(\widehat{\matC}_n)
- \utility(\widetilde{\matC}_n) |\right]
\le \sqrt{\bconst} L \mathrm{Err}(\empveceta^n)
\]
Plugging it to \eqref{eq:recursion_bound} gives:
\[
\utility(\matC^\star)
-
\EE[\utility(\widetilde{\matC}_n)]
\le
\frac{M\aconst(1+\ln n)}{n}
+
2 \sqrt{\bconst} L\,\mathrm{Err}(\empveceta^n).
\]
The final step is to relate 
$\EE[\utility(\widetilde{\matC}_n)]$ to 
$\EE[\utility(\matC_n)]$, the expected utility of the 
empirical confusion matrix of the algorithm $\matC_n = \matC(\vecy^n, \vecpred^n)$,
but this follows directly from \cref{lem:conditional_smoothness_oblivious}:
$\EE[\utility(\widetilde{\matC}_n)] - \EE[\utility(\matC_n)] \le \frac{M\aconst}{2n}$,
thus finishing the proof.
The ETU-regret claim follows from the benchmark comparison in
\cref{thm:concave_etu}.
\end{proof}

\subsection{Online-to-batch conversion}

\concavePu*
\begin{proof}
We prove the theorem assuming the prediction algorithm depends on the past labels,
to cover both label-adaptive and label-oblivious cases (the label-oblivious
algorithm simply does not use the available labels).
For each trial $t=1,\ldots,n$, let $\vech_t$ denote the cost-sensitive rule
generated by the corresponding \OMMA state before seeing the fresh pair
$(\vecx_t,\vecy_t)$, that is
\[
\vech_t(\vecx) \in \argmax_{\vecpred}
  \nabla\utility(\matC_{t-1})\cdot \matC(\empveceta_t(\vecx),\vecpred).
\]
The online-to-batch classifier $\widehat{\vech}_n$ first draws
$T\sim\mathrm{Unif}\{1,\ldots,n\}$, independently of all data and auxiliary
randomness, and then uses $\vech_T$.  
Conditional on the online trajectory, its
population confusion matrix is therefore
\[
\matC(\widehat{\vech}_n)
=
\frac1n\sum_{t=1}^n \matC(\vech_t).
\]
Since $\vech_t$ is determined before the fresh pair $(\vecx_t,\vecy_t)$ is
drawn,
\cref{lem:conditional_smoothness_adaptive} applies and gives
\[
\left|
\EE[\utility(\matC(\vecy^n,\vecpred^n))]
-
\EE[\utility(\matC(\widehat{\vech}_n))]
\right|
\le
L\sqrt{\frac{\aconst}{n}}.
\]
Combining this with the online guarantee in
\cref{thm:kotlowski_omma_pu} (label-adaptive) or
\cref{thm:label_oblivious_omma} (label-oblivious) yields
\[
\utility(\matC(\optvech))
-
\EE[\utility(\matC(\widehat{\vech}_n))]
\le
\frac{M\aconst(r+\ln n)}{n}
+2\sqrt{\bconst} L\,\mathrm{Err}(\empveceta^n)
+L\sqrt{\frac{\aconst}{n}},
\]
where $r=1$ in the label-adaptive case and $r=3/2$ in the label-oblivious
case.  This is the claimed PU regret bound.
\end{proof}

\section{Linear-Fractional Utilities: Proofs}
\label{app:lf}

Throughout this section we use the normalization and global denominator bound
from \cref{sec:lf}. We first establish Lipschitzness and smoothness
(\cref{lem:lf_LM_global}), characterize the population optimum
$\lambda^\star$ as a Dinkelbach root (\cref{prop:dinkelbach_main}), and
bound the effect of CPE error (\cref{lem:lf_pointwise_cpe}). We then control
the online estimates $\lambda_t$ (\cref{lem:sgd}) and compare the ETU and
PU benchmarks (\cref{lem:lf_benchmark_gap}).
We then establish the ETU and PU guarantees (\cref{thm:lf_etu,thm:lf_pu}),
and finally prove the population lower bound (\cref{thm:pu_lower_bound}).

\subsection{Regularity of the utility under global denominator bound assumption}

\begin{lemma}[Lipschitzness and smoothness of linear-fractional $\utility$]
\label{lem:lf_LM_global}
The LF utility \eqref{eq:lf_def_setup} is $L$-Lipschitz and $M$-smooth on
$\confusionmatrixspace$ with
\[
L \le \frac{2m}{\gamma},\,\,
M \le \frac{4m^2}{\gamma^2} \text{~~~(multi-class)}, \qquad
L \le \frac{4\sqrt{m}}{\gamma},\,\,
M \le \frac{16m}{\gamma^2} \text{~~~(multi-label)}. \qquad
\]
\end{lemma}

\begin{proof}
We identify matrices/tensors with their vectorizations when writing gradients,
Hessians, and Euclidean norms.  First,
\[
\nabla \utility(\matC) = \frac{\bm{A}D(\matC) - \bm{B}N(\matC)}{D(\matC)^2} 
= \frac{\bm{A} - \bm{B}\frac{N(\matC)}{D(\matC)}}{D(\matC)} = \frac{\bm{A} - \utility(\matC)\bm{B}}{D(\matC)}.
\]
Since $\utility(\matC)\in[0,1]$ and $D(\matC)\ge\gamma$,
\[
\|\nabla\utility(\matC)\|_2
\le
\frac{\|\bm A\|_2 + \|\bm B\|_2}{\gamma}.
\]
We now compute the Hessian exactly. 
Differentiating the gradient gives
\[
\nabla^2\utility(\matC)
=
-
\frac{
(\bm{A}-\utility(\matC)\bm B) \bm B^\top+\bm B (\bm{A}-\utility(\matC)\bm B)^\top
}
{D(\matC)^2}.
\]
For two vectors $\bm u,\bm v$, the nonzero eigenvalues of
$\bm u\bm v^\top+\bm v\bm u^\top$ are
$\bm u\cdot\bm v\pm\|\bm u\|_2\|\bm v\|_2$; hence
\[
\|\bm u\bm v^\top+\bm v\bm u^\top\|_{\mathrm{op}}
=
\|\bm u\|_2\|\bm v\|_2+|\bm u\cdot\bm v| \le 2 \|\bm u\|_2\|\bm v\|_2.
\]
Applying this identity with $u=\bm{A} - \utility(\matC) \bm{B}$ and $\bm v=\bm B$ yields
\[
\|\nabla^2\utility(\matC)\|_{\mathrm{op}}
\le
\frac{
2 \|\bm B\|_2\|\bm A-\utility(\matC)\bm B\|_2
}
{D(\matC)^2}
\le
\frac{
2 \|\bm B\|_2 (\|\bm A\|_2 + \|\bm B\|_2)
}
{D(\matC)^2}
\]
Using the entrywise normalization
$\|\bm A\|_{\max},\|\bm B\|_{\max}\le1$, we have $\|\bm A\|_2, \|\bm B\|_2 \le m$ for multi-class classification,
and $\|\bm A\|_2, \|\bm B\|_2 \le 2\sqrt{m}$ for multi-label classification. 
This gives the claimed bounds. 
\end{proof}

\subsection{Characterization of the population optimum (Dinkelbach root)}

Recall the definition of the linear surrogate \eqref{eq:Dinkelbach_utility},
$$\utility_{\lambda}(\matC) = N(\matC)-\lambda D(\matC),$$and its optimal population value
\eqref{eq:Phi}, $$\Phi(\lambda)=\max_{\vech}\utility_\lambda(\matC(\vech)).$$

\dinkelbachRoot*
\begin{proof}
For every classifier $\vech$, and every $\lambda\in[0,1]$,
\begin{align*}
\utility_\lambda(\matC(\vech))
&=
N(\matC(\vech))-\lambda D(\matC(\vech))
=
\frac{N(\matC(\vech))}{D(\matC(\vech))} D(\matC(\vech))
-\lambda D(\matC(\vech))\\
&=
D(\matC(\vech))(\utility(\matC(\vech))-\lambda).
\end{align*}
Let $\optvech \in \argmax_{\vech} \utility(\matC(\vech))$ be the PU classifier,
so that
$\utility(\matC(\optvech))=\lambda^\star$. Evaluating the last expression at
$\lambda=\lambda^\star$ gives
\[
\utility_{\lambda^\star}(\matC(\optvech))
=
D(\matC(\optvech))(\lambda^\star-\lambda^\star)
=0.
\]
On the other hand, by the definition of $\lambda^\star$,
$\utility(\matC(\vech))\le\lambda^\star$ for every $\vech$, and hence
\[
\utility_{\lambda^\star}(\matC(\vech))
= N(\matC(\vech))-\lambda^\star D(\matC(\vech))\le0
\]
for every $\vech$. Taking the maximum over $\vech$ proves
$\Phi(\lambda^\star)=0$.

If $\lambda<\lambda^\star$, evaluating the surrogate at $\optvech$ gives
\[
\Phi(\lambda)
\ge
\utility_\lambda(\matC(\optvech))
=
D(\matC(\optvech))(\lambda^\star-\lambda)>0.
\]
If $\lambda>\lambda^\star$, then for every $\vech$,
\[
N(\matC(\vech))-\lambda D(\matC(\vech))
=
D(\matC(\vech))(\utility(\matC(\vech))-\lambda)
\le
D(\matC(\vech))(\lambda^\star-\lambda)<0,
\]
so $\Phi(\lambda)<0$.

We next prove the strong-sign inequality.  
Consider first
$\lambda\ge\lambda^\star$.  Since
$\utility(\matC(\vech))-\lambda\le\lambda^\star-\lambda\le0$ and
$D(\matC(\vech))\ge \gamma$, we have 
\[
\utility_\lambda(\matC(\vech))
=
D(\matC(\vech))(\utility(\matC(\vech))-\lambda)
\le
D(\matC(\vech))(\lambda^\star-\lambda)
\le
\gamma(\lambda^\star-\lambda)
\]
(the last inequality is due to $\lambda^{\star} - \lambda \le 0$).
Taking the maximum over $\vech$,
\[
\Phi(\lambda)\le \gamma(\lambda^\star-\lambda).
\]
Multiplying by $\lambda-\lambda^\star\ge0$ yields
\[
(\lambda-\lambda^\star)\Phi(\lambda)
\le
-\gamma(\lambda-\lambda^\star)^2.
\]

Now consider $\lambda\le\lambda^\star$.  Evaluating at $\optvech$ gives
\[
\Phi(\lambda)
\ge
\utility_\lambda(\matC(\optvech))
=
D(\matC(\optvech))(\lambda^\star-\lambda)
\ge
\gamma(\lambda^\star-\lambda).
\]
Since $\lambda-\lambda^\star\le0$, multiplying this inequality by
$\lambda-\lambda^\star$ reverses the sign and gives the same strong-sign
bound.  This proves \eqref{eq:strong_sign}.

Finally, let $\vech^\star$ be any maximizer of
$\utility_{\lambda^\star}(\matC(\vech))$.  Because
$\Phi(\lambda^\star)=0$, this maximizer satisfies
\[
N(\matC(\vech^\star))-\lambda^\star D(\matC(\vech^\star))=0.
\]
Dividing by $D(\matC(\vech^\star))>0$ gives
$\utility(\matC(\vech^\star))=\lambda^\star$.  Hence $\vech^\star$ is an
optimal PU classifier for the original LF utility.
\end{proof}

\subsection{CPE perturbation bound}

\begin{lemma}[Pointwise surrogate and CPE perturbation]
\label{lem:lf_pointwise_cpe}
For any $\lambda\in[0,1]$, let $\bm G_\lambda:=\bm A-\lambda\bm B$. Then
\begin{equation}
\Phi(\lambda)
=
\EE_{\vecx}
\Big[
\max_{\vecpred}
\left\{
\bm G_\lambda \cdot \matC(\veceta(\vecx),\vecpred) \right\}
\Big].
\label{eq:display_on_Phi}
\end{equation}
Moreover, if
$\vecpred_{\empeta}(\vecx)
\in
\argmax_{\vecpred} \bm G_\lambda \cdot \matC(\empveceta(\vecx),\vecpred)$
then, pointwise in $\vecx$,
\begin{equation}
\max_{\vecpred}
\left\{
\bm G_\lambda\cdot\bm \matC(\veceta(\vecx),\vecpred)
\right\}
-
\left\{
\bm G_\lambda\cdot
\bm \matC(\veceta(\vecx),\vecpred_{{\empeta}})
\right\}  
\le
4\bconst\|\empveceta(\vecx)-\veceta(\vecx)\|_1,
\label{eq:pointwise_CPE_first}
\end{equation}
and
\begin{equation}
\Big|\max_{\vecpred}
\left\{
\bm G_\lambda\cdot\bm \matC(\veceta(\vecx),\vecpred)
\right\}
-
\max_{\vecpred}\left\{
\bm G_\lambda\cdot
\bm \matC(\empveceta(\vecx),\vecpred)
\right\}\Big| 
\le
2\bconst \|\empveceta(\vecx)-\veceta(\vecx)\|_1,
\label{eq:pointwise_CPE_second}
\end{equation}
\end{lemma}

\begin{proof}
The surrogate $\utility_\lambda$ is linear in the confusion matrix.  Therefore,
for any classifier $\vech$,
\[
\begin{aligned}
\utility_\lambda(\matC(\vech))
&=
\bm G_\lambda\cdot
\EE_{\vecx}
\EE_{\vecy\sim\veceta(\vecx)}
[\matC(\vecy,\vech(\vecx))]  \\
&=
\EE_{\vecx}
\left[
\bm G_\lambda\cdot
\bm \matC(\veceta(\vecx),\vech(\vecx))
\right].
\end{aligned}
\]
The maximization over $\vech$ therefore decomposes pointwise in $\vecx$
into maximization over every $\vech(\vecx)$, which
proves \eqref{eq:display_on_Phi}.

For the perturbation bound, note that from \cref{lem:CPE_perturbation}, for every 
$\vecx$ and $\vecpred$,
\[
\|\bm \matC(\empveceta(\vecx),\vecpred)
-
\bm \matC(\veceta(\vecx),\vecpred)\|_1
\le
\bconst\|\empveceta(\vecx)-\veceta(\vecx)\|_1.
\]
Since $\lambda\in[0,1]$, we have
$\|\bm G_\lambda\|_{\max} \le \|\bm A\|_{\max} + \|\bm B\|_{\max} \le 2$, and hence
by H{\"o}lder's inequality $|\bm{X} \cdot \bm{Y}| \le \|\bm{X}\|_{\max} \|\bm{Y}\|_1$,
\begin{equation}
\left|
\bm G_\lambda\cdot
\left(
\bm \matC(\empveceta(\vecx),\vecpred)
-
\bm \matC(\veceta(\vecx),\vecpred)
\right)
\right|
\le
2 \bconst \|\empveceta(\vecx)-\veceta(\vecx)\|_1.
\label{eq:K_bound_CPE}
\end{equation}
Let $\vecpred_{\eta}\in
\argmax_{\vecpred} \bm G_\lambda \cdot \matC(\veceta(\vecx),\vecpred)$
 maximize the objective with respect to the true label conditionals $\veceta$,
 and let
$\vecpred_{\empeta}\in
\argmax_{\vecpred} \bm G_\lambda \cdot \matC(\empveceta(\vecx),\vecpred)$ maximize the objective with respect to the CPE. Using \eqref{eq:K_bound_CPE}
twice for $\vecpred_{\eta}$ and $\vecpred_{\empeta}$,
\[
\begin{aligned}
&
\bm{G}_\lambda\cdot
\matC(\veceta(\vecx),\vecpred_{\eta})
- 
\bm{G}_\lambda\cdot
\matC(\veceta(\vecx),\vecpred_{\empeta})
\\
&\le
\bm{G}_\lambda\cdot
\matC(\empveceta(\vecx),\vecpred_{\eta})
- 
\bm{G}_\lambda\cdot
\matC(\empveceta(\vecx),\vecpred_{\empeta})
+4\bconst\|\empveceta(\vecx)-\veceta(\vecx)\|_1  \\
&\le
4\bconst\|\empveceta(\vecx)-\veceta(\vecx)\|_1,
\end{aligned}
\]
where the last step uses the optimality of $\vecpred_{\empeta}$ under
$\empveceta(\vecx)$, thus proving \eqref{eq:pointwise_CPE_first}.

Finally, for \eqref{eq:pointwise_CPE_second},
\[
\begin{aligned}
&
\bm{G}_\lambda\cdot
\matC(\veceta(\vecx),\vecpred_{\eta})
- 
\bm{G}_\lambda\cdot
\matC(\empveceta(\vecx),\vecpred_{\empeta})
\\
&\le
\bm{G}_\lambda\cdot
\matC(\empveceta(\vecx),\vecpred_{\eta})
- 
\bm{G}_\lambda\cdot
\matC(\empveceta(\vecx),\vecpred_{\empeta})
+2\bconst\|\empveceta(\vecx)-\veceta(\vecx)\|_1  \\
&\le
2\bconst\|\empveceta(\vecx)-\veceta(\vecx)\|_1,
\end{aligned}
\]
where we also used the optimality of $\vecpred_{\empeta}$ in the last step.
Similar argument by replacing $\veceta$ and $\empveceta$ leads to
\[
\bm{G}_\lambda\cdot
\matC(\empveceta(\vecx),\vecpred_{\empeta})
-
\bm{G}_\lambda\cdot
\matC(\veceta(\vecx),\vecpred_{\eta})
\le
2\bconst \|\empveceta(\vecx)-\veceta(\vecx)\|_1,
\] 
which together prove \eqref{eq:pointwise_CPE_second}.

\end{proof}

\subsection{Online root tracking}

\begin{lemma}[One-dimensional root tracking with approximate CPE]
\label{lem:sgd}
For both the
label-adaptive and label-oblivious versions of \SOLO,
\[
\EE[(\lambda_t-\lambda^\star)^2]
\le
\frac{1}{\gamma^2(t+1)}
+
\frac{8 \bconst}{\gamma}\frac1t\sum_{s=1}^t \EE[\|\empveceta_s(\vecx_s)-\veceta(\vecx_s)\|_1].
\]
Consequently,
\[
\frac{1}{n} \sum_{t=1}^n \EE\left[|\lambda_{t-1}-\lambda^\star|\right]
\le \frac{2}{\gamma \sqrt{n}}
+ 4 \sqrt{\frac{2\bconst}{\gamma}\mathrm{Err}(\empveceta^n) }.
\]
\end{lemma}

\begin{proof}
Write the scalar update in Algorithm~\ref{alg:solo_lf} as
\[
\lambda_t
=
\mathrm{clip}_{[0,1]}
\left\{
\lambda_{t-1}
+
\frac{1}{\gamma(t+1)}\widehat\Phi_t
\right\},
\]
where
\[
\widehat\Phi_t
:=
(\bm A-\lambda_{t-1}\bm B)\cdot\bm\Delta_t.
\]
Here $\bm\Delta_t$ is either the realized contribution
$\bm\Delta_t^{\mathrm{ad}} = \matC(\vecy_t,\vecpred_t)$ in the label-adaptive update, or the
estimated conditional contribution
$\bm\Delta_t^{\mathrm{obl}} = \matC(\empveceta_t(\vecx_t),\vecpred_t)$
in the label-oblivious update.  Since
$\lambda_{t-1}\in[0,1]$ and $|N(\matC)-\lambda D(\matC)|\le 1$, 
we have $|\widehat\Phi_t|\le 1$.

Let us now condition 
on the past examples $(\vecx,\vecy)^{t-1}$ that determine $\lambda_{t-1}$ and
$\empveceta_t$, and denote by $\EE_{(\vecx_t,\vecy_t)}[\cdot]$,
$\EE_{\vecx_t}[\cdot]$ and $\EE_{\vecy_t|\vecx_t}[\cdot]$ expectations conditional
on $(\vecx,\vecy)^{t-1}$.
Denoting $\bm{G}_{\lambda_{t-1}} = \bm A - \lambda_{t-1} \bm B$, define
\[
\widetilde{\Phi}_t = 
\max_{\vecpred}
\left\{
\bm G_{\lambda_{t-1}} \cdot \matC(\veceta(\vecx_t),\vecpred) \right\},
\]
which would be the objective achieved by the algorithm if the CPE were exact ($\empveceta_t(\vecx_t) = \veceta(\vecx_t)$). By \cref{lem:lf_pointwise_cpe},
$\EE_{\vecx_t}[\widetilde{\Phi}_t] = \Phi(\lambda_{t-1})$. The approximate
CPE introduces bias, which, however, can be controlled.
For the label-oblivious version, we have
\[
\widehat{\Phi}_t = 
\max_{\vecpred}
\left\{
\bm G_{\lambda_{t-1}} \cdot \matC(\empveceta_t(\vecx_t),\vecpred) \right\},
\]
and by \cref{lem:lf_pointwise_cpe},
\[
|\widehat{\Phi}_t - \widetilde{\Phi}_t|
\le 2\bconst \|\empveceta_t(\vecx_t)-\veceta(\vecx_t)\|_1.
\]
For the label-adaptive version, we have
\[
\EE_{\vecy_t|\vecx_t} \left[\widehat{\Phi}_t\right] = 
\bm G_{\lambda_{t-1}} \cdot \matC(\veceta(\vecx_t),\vecpred_{\empveceta_t}),
\]
where $\vecpred_{\empveceta_t} = \argmax_{\vecpred} \bm{G}_{\lambda_{t-1}}
\cdot \matC(\empveceta_t(\vecx_t),\vecpred)$, and similarly by \cref{lem:lf_pointwise_cpe},
\[
|\EE_{\vecy_t|\vecx_t} \widehat{\Phi}_t - \widetilde{\Phi}_t| \le 4 \bconst \|\empveceta_t(\vecx_t)-\veceta(\vecx_t)\|_1
\]
Thus, in both cases we bound the bias introduced by the CPE:
\begin{align*}
|\EE_{(\vecx_t,\vecy_t)}[\widehat{\Phi}_t] - \Phi(\lambda_{t-1})|
&=|\EE_{(\vecx_t,\vecy_t)}[\widehat{\Phi}_t - \widetilde{\Phi}_t]| \\
&\le \EE_{\vecx_t}
\left[|\EE_{\vecy_t|\vecx_t}[\widehat{\Phi}_t] - \widetilde{\Phi}_t|\right] \\
&\le 4 \bconst \EE_{\vecx_t}[\|\empveceta_t(\vecx_t)-\veceta(\vecx_t)\|_1].
\end{align*}
We now proceed with bounding the mean squared error of $\lambda_t$.
Projection onto $[0,1]$ is non-expansive and $\lambda^\star\in[0,1]$, hence
\[
\begin{aligned}
(\lambda_t-\lambda^\star)^2
&\le
\left(
\lambda_{t-1}-\lambda^\star
+
\frac{\widehat\Phi_t}{\gamma(t+1)}
\right)^2  \\
&=
(\lambda_{t-1}-\lambda^\star)^2
+
\frac{2(\lambda_{t-1}-\lambda^\star)\widehat\Phi_t}{\gamma(t+1)}
+
\frac{\widehat\Phi_t^2}{\gamma^2(t+1)^2}.
\end{aligned}
\]
Taking expectation conditional on the past, using the strong-sign inequality
\eqref{eq:strong_sign}, the bias bound above, $|\lambda_{t-1}-\lambda^\star|\le1$,
and $|\widehat\Phi_t|\le 1$, we get
\[
\begin{aligned}
\EE_{(\vecx_t,\vecy_t)}[(\lambda_t-\lambda^\star)^2]
&\le
\left(1-\frac{2}{t+1}\right)(\lambda_{t-1}-\lambda^\star)^2 \\
&\quad+
\frac{8\bconst}{\gamma(t+1)}
\EE_{\vecx_t}\left[
\|\empveceta_t(\vecx_t)-\veceta(\vecx_t)\|_1
\right]  \\
&\quad+
\frac{1}{\gamma^2(t+1)^2}.
\end{aligned}
\]
Let $q_t:=\EE[(\lambda_t-\lambda^\star)^2]$ and
$e_t=\EE\|\empveceta_t(\vecx_t)-\veceta(\vecx_t)\|_1$.
Taking now full expectations gives
\[
q_t
\le
\left(1-\frac{2}{t+1}\right)q_{t-1}
+
\frac{8\bconst}{\gamma(t+1)}e_t
+
\frac{1}{\gamma^2(t+1)^2}.
\]
A direct induction yields
\[
q_t
\le
\frac{1}{\gamma^2(t+1)}
+
\frac{8\bconst}{\gamma}\frac1t\sum_{s=1}^t e_s.
\]
Indeed, the bound is immediate for $t=1$, as:
\[
q_1 \le
\frac{8\bconst}{2 \gamma}e_1
+
\frac{1}{4 \gamma^2}
\le \frac{1}{2 \gamma^2}
+ \frac{8\bconst}{\gamma}e_1.
\]
If it holds at
$t-1$, substitution into the recursion gives
\[
\begin{aligned}
q_t
&\le
\frac{t-1}{t+1}
\left\{
\frac{1}{\gamma^2 t}
+
\frac{8\bconst}{\gamma}\frac1{t-1}\sum_{s=1}^{t-1}e_s
\right\}
+
\frac{8\bconst}{\gamma(t+1)}e_t
+
\frac{1}{\gamma^2(t+1)^2}  \\
&= \frac{1}{\gamma^2(t+1)}
\left(\frac{t-1}{t} + \frac{1}{t+1}\right)
+ \frac{8\bconst}{\gamma} \frac{1}{t+1} \sum_{s=1}^t e_s \\
&\le
\frac{1}{\gamma^2(t+1)}
+
\frac{8\bconst}{\gamma}\frac1t\sum_{s=1}^t e_s.
\end{aligned}
\]
We now finally average the absolute errors of $\lambda_t$. 
Jensen's inequality gives for any $t > 1$,
\[
\EE\left[|\lambda_{t-1}-\lambda^\star|\right]
\le \sqrt{\EE\left[(\lambda_{t-1} - \lambda^{\star})^2\right]}
\le
\frac{1}{\gamma \sqrt{t}}
+
2\sqrt{\frac{2\bconst}{\gamma}\frac{1}{t-1}\sum_{s=1}^{t-1} e_s}.
\]
For $t=1$, we use the bound $\EE\left[|\lambda_{0}-\lambda^\star|\right] \le 1$, as both $\lambda_0,\lambda^\star \in [0,1]$.
We now average over $t=1,\ldots,n$. Using
$n^{-1} \sum_{t=1}^n t^{-1/2} \le 2 n^{-1/2}$, the first term on the right-hand side is
bounded by:
\[
\frac{1}{n}\sum_{t=2}^n \frac{1}{\gamma \sqrt{t}}
= \frac{1}{\gamma} \left(\frac{1}{n}\sum_{t=1}^n \frac{1}{\sqrt{t}} - \frac1n\right)
\le \frac{2}{\gamma \sqrt{n}} - \frac{1}{\gamma n}
\]
For the second term, we use 
\[
\sum_{t=2}^{n} \sqrt{\frac{1}{t-1} \sum_{s=1}^{t-1} e_s} \le 
\sqrt{\sum_{s=1}^{n-1} e_s} \sum_{t=2}^n \frac{1}{\sqrt{t-1}}
\le 2\sqrt{(n-1) \sum_{s=1}^{n-1} e_s}
\]
Consequently,
\begin{align*}
\frac{1}{n} \sum_{t=1}^n \EE\left[|\lambda_{t-1}-\lambda^\star|\right]
&\le \frac{1}{n}\left(1-\frac{1}{\gamma}\right) + \frac{2}{\gamma \sqrt{n}}
+ 4 \sqrt{\frac{2\bconst}{\gamma}\frac{1}{n}\sum_{t=1}^{n-1} e_t} \\
&\le \frac{2}{\gamma \sqrt{n}}
+ 4 \sqrt{\frac{2\bconst}{\gamma}\mathrm{Err}(\empveceta^n) } ,
\end{align*}
where we used $\gamma \le 1$.

\end{proof}

\subsection{Comparing the ETU and PU benchmarks}

Unlike for concave utilities, the expected ETU benchmark for LF utilities need not be bounded above by the optimal PU value: adapting predictions to the realized input sample can yield a higher expected utility. The following lemma shows, however, that this possible advantage vanishes at rate $O(n^{-1/2})$. The comparison proceeds through the \emph{empirical Dinkelbach root} $\widehat{\lambda}_n$, which represents the optimal LF utility evaluated at the conditional mean confusion matrix for the observed inputs. Smoothness controls the difference between the ETU benchmark and this empirical root, while concentration controls the difference between the empirical root and the population optimum $\lambda^\star$.
\begin{lemma}[LF ETU--PU benchmark gap]
\label{lem:lf_benchmark_gap}
Let $\lambda^\star=\utility(\matC(\optvech)) = \utility^{\star}_{\mathrm{PU}}$ be the optimal PU value and let
$\optvecy{}^n=\optvecy{}^n(\vecx^n)$ be the optimal ETU prediction sequence.  Then
\[
\underbrace{\EE[\utility(\matC(\vecy^n,\optvecy{}^n))]}_{\EE[\utility^{\star}_{\ETU}(\vecx^n)]}
-
\underbrace{\utility(\matC(\optvech))}_{\utility^{\star}_{\mathrm{PU}}}
\le
\frac{1}{\gamma\sqrt n}
+
\frac{2 \bconst^2 m^2}{\gamma^2 n}.
\]
\end{lemma}

\begin{proof}
For a realized input sequence $\vecx^n$, define the empirical
Dinkelbach map
\[
\widehat\Phi_n(\lambda)
:=
\frac1n\sum_{t=1}^n
\max_{\vecpred}
\left\{
(\bm A-\lambda\bm B)\cdot
\matC(\veceta(\vecx_t),\vecpred)
\right\},
\]
and let $\widehat\lambda_n$ be its root.
We first compare the ETU benchmark with this root. Fix $\vecx^n$. For
any deterministic prediction sequence $\bm z^n$, define its
true-CPE conditional mean confusion matrix
\[
\bar{\matC}(\bm z^n;\vecx^n)
:=
\frac1n\sum_{t=1}^n
\EE_{\vecy \sim \veceta(\vecx_t)}
[\matC(\vecy,\bm z_t)].
\]
The finite-sample Dinkelbach argument applied to the empirical input
distribution gives
\[
\utility(\bar{\matC}(\bm z^n;\vecx^n))\le\widehat\lambda_n
\qquad\text{for all }\bm z^n.
\]
Indeed, if the ratio of some $\bar{\matC}(\bm z^n;\vecx^n)$ were strictly
larger than $\widehat\lambda_n$, then the empirical surrogate at
$\widehat\lambda_n$ evaluated on that prediction sequence would be positive,
contradicting $\widehat\Phi_n(\widehat\lambda_n)=0$.

For fixed $\vecx^n$ and $\bm z^n$, the predictions are label-oblivious.  Hence
\cref{lem:conditional_smoothness_oblivious}, applied conditionally on
$\vecx^n$, gives
\[
\EE_{\vecy^n\mid\vecx^n}
[\utility(\matC(\vecy^n,\bm z^n))]
\le
\utility(\bar{\matC}(\bm z^n;\vecx^n))
+
\frac{M\aconst}{2n}
\le
\widehat\lambda_n+\frac{M\aconst}{2n},
\]
where $M$ is the smoothness constant of $\utility$; by
\cref{lem:lf_LM_global}, 
$M \le 4m^2/\gamma^2$ for multi-class case, which gives
$\frac{M\aconst}{2n} \le \frac{2m^2}{\gamma^2 n}$,
and $M \le 16 m/\gamma^2$ for multi-label case, which
gives $\frac{M\aconst}{2n} \le \frac{8 m^2}{\gamma^2 n}$,
which can be jointly rewritten as
\[
\frac{M\aconst}{2n} \le \frac{2 \bconst^2 m^2}{\gamma^2 n}.
\]
Maximizing over $\bm z^n$ and then averaging over $\vecx^n$ yields
\begin{equation}
\EE[\utility(\matC(\vecy^n,\optvecy{}^n))]
\le
\EE[\widehat\lambda_n]+\frac{2 \bconst^2 m^2}{\gamma^2 n},
\label{eq:lf_first_display}
\end{equation}

It remains to compare the empirical and population roots. For any input distribution $\mathds{Q}$, define the corresponding Dinkelbach map by
\[
\Phi_{\mathds{Q}}(\lambda)
:=
\EE_{\vecx\sim \mathds{Q}}
\left[
\max_{\vecpred}
\left\{
(\bm A-\lambda\bm B)\cdot
\matC(\veceta(\vecx),\vecpred)
\right\}
\right].
\]
Thus, if $\mathds{Q}$ is the empirical distribution on $\vecx^n$, then
$\Phi_{\mathds{Q}}=\widehat\Phi_n$, while for the population input distribution, $\mathds{Q}= \datadistribution_{\instancespace}$,
we have $\Phi_{\mathds{Q}}=\Phi$.  For a point mass at a single input $\vecx$,
we write
\[
\Phi_{\vecx}(\lambda)
:=
\Phi_{\delta_{\vecx}}(\lambda)
=
\max_{\vecpred}
\left\{
(\bm A-\lambda\bm B)\cdot
\matC(\veceta(\vecx),\vecpred)
\right\}.
\]
Fix $\lambda_1<\lambda_2$ and a prediction $\vecpred$.  For the
single-example mean confusion matrix
$\bm C(\veceta(\vecx),\vecpred)$,
the corresponding surrogate satisfies
\[
\begin{aligned}
&(\bm A-\lambda_2\bm B)\cdot\bm C(\veceta(\vecx),\vecpred)
\\
&\quad =
(\bm A-\lambda_1\bm B)\cdot\bm C(\veceta(\vecx),\vecpred)
-(\lambda_2-\lambda_1)D(\bm C(\veceta(\vecx),\vecpred)) \\
&\quad \le
(\bm A-\lambda_1\bm B)\cdot\bm C(\veceta(\vecx),\vecpred)
-\gamma(\lambda_2-\lambda_1).
\end{aligned}
\]
The last inequality uses $D(\bm C(\veceta(\vecx),\vecpred))\ge \gamma$.  Taking the
maximum over $\vecpred$ gives the pointwise inequality
\[
\Phi_{\vecx}(\lambda_2)
\le
\Phi_{\vecx}(\lambda_1)-\gamma(\lambda_2-\lambda_1).
\]
Averaging over any input law $\mathds{Q}$ yields
\begin{equation}
\Phi_{\mathds{Q}}(\lambda_2)
\le
\Phi_{\mathds{Q}}(\lambda_1)-\gamma(\lambda_2-\lambda_1).
\label{eq:lf_empirical_root_monotonicity}
\end{equation}

We apply \eqref{eq:lf_empirical_root_monotonicity} with $\mathds{Q}$ equal to the
empirical input distribution over $\vecx^n$. 
If $\widehat\lambda_n\ge\lambda^\star$, then
\[
0=\widehat\Phi_n(\widehat\lambda_n)
\le
\widehat\Phi_n(\lambda^\star)
-\gamma(\widehat\lambda_n-\lambda^\star),
\]
and hence
\[
\gamma|\widehat\lambda_n-\lambda^\star|
\le
\widehat\Phi_n(\lambda^\star)
=
\widehat\Phi_n(\lambda^\star)-\Phi(\lambda^\star),
\]
where the last equality uses $\Phi(\lambda^\star)=0$.  If instead
$\widehat\lambda_n<\lambda^\star$, then
\[
\widehat\Phi_n(\lambda^\star)
\le
\widehat\Phi_n(\widehat\lambda_n)
-\gamma(\lambda^\star-\widehat\lambda_n)
=
-\gamma(\lambda^\star-\widehat\lambda_n),
\]
and therefore
\[
\gamma|\widehat\lambda_n-\lambda^\star|
\le
-\widehat\Phi_n(\lambda^\star)
=
\Phi(\lambda^\star)-\widehat\Phi_n(\lambda^\star).
\]
Combining the two cases gives:
\[
|\widehat\lambda_n-\lambda^\star|
\le
\frac{|\widehat\Phi_n(\lambda^\star)-\Phi(\lambda^\star)|}{\gamma}
=\frac{1}{\gamma}
\left|
\frac1n\sum_{t=1}^n \Phi_{\vecx_t}(\lambda^\star)
-\EE[\Phi_{\vecx}(\lambda^\star)]
\right|.
\]
It remains only to bound the expectation of the empirical-process term.  For
$\lambda^\star\in[0,1]$, each candidate surrogate has the form
$N(\bm C)-\lambda^\star D(\bm C)$ for some feasible $\bm C$.  Since
$0\le N(\bm C)\le 1$ and $0<\gamma\le D(\bm C)\le 1$, every
candidate belongs to $[-1,1]$.  Its maximum
$\Phi_{\vecx}(\lambda^\star)$ also belongs to this interval, and hence
$|\Phi_{\vecx}(\lambda^\star)|\le 1$.
Consequently, with
$Z_t:=\Phi_{\vecx_t}(\lambda^\star)
-\EE[\Phi_{\vecx}(\lambda^\star)]$, the random variables
$Z_1,\ldots,Z_n$ are independent, mean-zero, scalar random variables and
$\EE[Z_t^2]\le 1$.  Therefore
\begin{align*}
&\EE\left|
\frac1n\sum_{t=1}^n \Phi_{\vecx_t}(\lambda^\star)
-\EE[\Phi_{\vecx}(\lambda^\star)]
\right| \\
&\quad \le
\sqrt{
\EE\left[
\left(
\frac1n\sum_{t=1}^n
(\Phi_{\vecx_t}(\lambda^\star)-\EE \Phi_{\vecx}(\lambda^\star))
\right)^2
\right]}
=
\frac1n
\sqrt{\sum_{t=1}^n \EE[Z_t^2]}
\le
\frac{1}{\sqrt n}.
\end{align*}
Consequently,
\begin{equation}
\EE|\widehat\lambda_n-\lambda^\star|
\le\frac1{\gamma\sqrt n}.
\label{eq:lf_second_display}
\end{equation} 
Combining \eqref{eq:lf_first_display} and \eqref{eq:lf_second_display}, and using
$\lambda^\star=\utility(\matC(\optvech))$, proves the stated ETU-PU benchmark
gap.
\end{proof}

\subsection{ETU regret: comparison through the population root}

\lfEtu*
\begin{proof}
We first bound the algorithm's performance relative to the \emph{population optimum}
$\lambda^\star$, then apply \cref{lem:lf_benchmark_gap}.  Write
$\mathcal F_{t-1}$ for the history before round $t$, including any independent
algorithmic randomness needed to determine the current prediction rule.
Set
\[
\epsilon_t:=\|\empveceta_t(\vecx_t)-\veceta(\vecx_t)\|_1,
\qquad
\matC_t:=\matC(\veceta(\vecx_t),\vecpred_t).
\]
Let $\vecpred_t^\star$ maximize the true-CPE surrogate at $\lambda^\star$,
and put
\[
\matC_t^\star:=\matC(\veceta(\vecx_t),\vecpred_t^\star),
\qquad
Z_t^\star:=\utility_{\lambda^\star}(\matC_t^\star).
\]
By \cref{lem:lf_pointwise_cpe} and the Dinkelbach root identity,
\begin{equation}
\EE[Z_t^\star\mid\mathcal F_{t-1}]=\Phi(\lambda^\star)=0.
\label{eq:zero_conditional_mean}
\end{equation}
There are two differences between the algorithm's prediction and
$\vecpred_t^\star$: it uses the estimated conditionals $\empveceta_t$ and
the current parameter $\lambda_{t-1}$ in place of $\lambda^\star$.
We bound these effects separately.

First keep the parameter fixed at $\lambda_{t-1}$. Since
$\vecpred_t$ maximizes the surrogate under $\empveceta_t$,
\eqref{eq:pointwise_CPE_first} gives
\[
\max_{\vecpred}
\utility_{\lambda_{t-1}}(\matC(\veceta(\vecx_t),\vecpred))
-\utility_{\lambda_{t-1}}(\matC_t)
\le4\bconst\epsilon_t,
\]
and since 
\[
\utility_{\lambda_{t-1}}(\matC_t^\star)
= \utility_{\lambda_{t-1}}(\matC(\veceta(\vecx_t),\vecpred_t^\star))
\le \max_{\vecpred}
\utility_{\lambda_{t-1}}(\matC(\veceta(\vecx_t),\vecpred)),
\]
we have
\begin{equation}
\utility_{\lambda_{t-1}}(\matC_t^\star)
-\utility_{\lambda_{t-1}}(\matC_t)
\le4\bconst\epsilon_t.
\label{eq:lf_fixed_parameter_prediction_gap}
\end{equation}
Next change the parameter to $\lambda^\star$. From
$\utility_\lambda(\matC)=N(\matC)-\lambda D(\matC)$, for every $\matC$,
\[
\utility_{\lambda^\star}(\matC)
=\utility_{\lambda_{t-1}}(\matC)
 +(\lambda_{t-1}-\lambda^\star)D(\matC).
\]
Apply this identity to $\matC_t^\star$ and $\matC_t$, and subtract:
\[
\begin{aligned}
Z_t^\star-\utility_{\lambda^\star}(\matC_t)
&=\utility_{\lambda_{t-1}}(\matC_t^\star)
 -\utility_{\lambda_{t-1}}(\matC_t)\\
&\quad +(\lambda_{t-1}-\lambda^\star)
 \bigl(D(\matC_t^\star)-D(\matC_t)\bigr).
\end{aligned}
\]
The first difference is bounded by
\eqref{eq:lf_fixed_parameter_prediction_gap}; the remaining term is at most
$|\lambda_{t-1}-\lambda^\star|$, because $0\le D(\matC)\le1$ for every feasible confusion matrix. Hence
\begin{equation}
Z_t^\star-\utility_{\lambda^\star}(\matC_t)
\le4\bconst\epsilon_t+|\lambda_{t-1}-\lambda^\star|.
\label{eq:lf_population_prediction_gap}
\end{equation}
This pointwise comparison will now be averaged over the fresh example and
then over the online trajectory.

Define
\[
r_t:=\utility_{\lambda^\star}(\matC(\vecy_t,\vecpred_t)),
\qquad
\bar r_t:=\EE[r_t\mid\mathcal F_{t-1}],
\qquad
M_n:=\frac1n\sum_{t=1}^n(r_t-\bar r_t).
\]
Taking conditional expectations in
\eqref{eq:lf_population_prediction_gap} and using \eqref{eq:zero_conditional_mean} yields
\begin{equation}
\bar r_t\ge
-|\lambda_{t-1}-\lambda^\star|
-4\bconst\EE[\epsilon_t\mid\mathcal F_{t-1}].
\label{eq:bar_r_bound}
\end{equation}
Because $|r_t|\le1$, the martingale differences $r_t-\bar r_t$ have
conditional variance at most one.  Orthogonality and Cauchy--Schwarz give
\[
\EE|M_n|\le\sqrt{\EE[M_n^2]}\le\frac1{\sqrt n}.
\]
Writing $\matC_n:=\matC(\vecy^n,\vecpred^n)$ and
$S_n:=n^{-1}\sum_t r_t=N(\matC_n)-\lambda^\star D(\matC_n)$, from
\eqref{eq:bar_r_bound} we have
\[
S_n = \frac{1}{n} \sum_{t=1}^n \bar{r}_t + M_n
\ge 
-|\lambda_{t-1}-\lambda^\star|
-4\bconst\EE[\epsilon_t\mid\mathcal F_{t-1}]
+ M_n,
\]
so that
\[
(-S_n)_+
\le\frac1n\sum_{t=1}^n|\lambda_{t-1}-\lambda^\star|
+\frac{4\bconst}{n}\sum_{t=1}^n
  \EE[\epsilon_t\mid\mathcal F_{t-1}]
+|M_n|,
\]
where $(a)_+:=\max\{a,0\}$ (the positive part is needed here, because the
realized utility can exceed the population optimum).  Since
$D(\matC_n)\ge\gamma$,
\[
\lambda^\star-\utility(\matC_n)
=\frac{-S_n}{D(\matC_n)}\le\frac{(-S_n)_+}{\gamma}.
\]
Taking expectations and using \cref{lem:sgd} now gives
\begin{equation}
\begin{aligned}
\lambda^\star-\EE[\utility(\matC_n)]
&\le\frac1{\gamma n}\sum_{t=1}^n
  \EE|\lambda_{t-1}-\lambda^\star|
 +\frac{4\bconst}{\gamma}\mathrm{Err}(\empveceta^n)
 +\frac1{\gamma\sqrt n}\\
&\le\frac{2}{\gamma^2\sqrt n}
 +\frac4\gamma\sqrt{\frac{2\bconst}{\gamma}\mathrm{Err}(\empveceta^n)}
 +\frac{4\bconst}{\gamma}\mathrm{Err}(\empveceta^n)
 +\frac1{\gamma\sqrt n}.
\end{aligned}
\label{eq:lf_online_population_comparison}
\end{equation}
This argument applies to both update versions (label-adaptive and label-oblivious): only the root-tracking bound
uses the particular update, while \cref{lem:sgd} covers both.

By \cref{lem:lf_benchmark_gap},
\[
\EE[\utility^{\star}_{\ETU}(\vecx^n)]-\lambda^\star
\le\frac1{\gamma\sqrt n}
 +\frac{2\bconst^2m^2}{\gamma^2n}.
\]
Adding this to \eqref{eq:lf_online_population_comparison} proves the
claimed bound, since
$2/(\gamma^2\sqrt n)+2/(\gamma\sqrt n)\le4/(\gamma^2\sqrt n)$
for $\gamma\le1$.  
\end{proof}

\subsection{PU regret of the final classifier}

\lfPu*
\begin{proof}
Let $\matC^\star:=\matC(\optvech)$ and
$\widehat{\matC}_n:=\matC(\widehat{\vech}_n)$.  Condition on the online
trajectory, so that $\lambda_n$ and $\empveceta_{n+1}$ are fixed. 
Let 
$e_{n+1}:=\EE_{\vecx}\|\veceta(\vecx)-\empveceta_{n+1}(\vecx)\|_1$ be the
CPE estimation error given the training trajectory; note that
$\mathrm{Err}(\empveceta_{n+1}):=\EE[e_{n+1}]$ is its full expectation.

The returned
classifier maximizes the $\lambda_n$-surrogate $\utility_{\lambda_n}$ under the CPE $\empveceta_{n+1}$. By
\cref{lem:lf_pointwise_cpe}, its $\lambda_n$-surrogate under true conditional probability $\veceta$ is within
$4\bconst\,e_{n+1}$ of the best $\lambda_n$-surrogate:
\[
\utility_{\lambda_n}(\matC^\star)
-
\utility_{\lambda_n}(\widehat{\matC}_n)
\le
4\bconst\,e_{n+1}.
\]
Since $\utility_{\lambda^\star}(\matC^\star)=0$, we can write
\[
\begin{aligned}
-\utility_{\lambda^\star}(\widehat{\matC}_n)
&=
\utility_{\lambda^\star}(\matC^\star)
-
\utility_{\lambda^\star}(\widehat{\matC}_n) \\
&=
\utility_{\lambda_n}(\matC^\star)
-
\utility_{\lambda_n}(\widehat{\matC}_n)
+
(\lambda_n-\lambda^\star)
\bigl(D(\matC^\star)-D(\widehat{\matC}_n)\bigr)  \\
&\le
4\bconst\,e_{n+1}
+
|\lambda_n-\lambda^\star|.
\end{aligned}
\]
Now
\[
\utility(\matC^\star)-\utility(\widehat{\matC}_n)
=
\lambda^\star-\frac{N(\widehat{\matC}_n)}{D(\widehat{\matC}_n)}
=
\frac{-(N(\widehat{\matC}_n) - \lambda^{\star}D(\widehat{\matC}_n))}
{D(\widehat{\matC}_n)}
=
\frac{-\utility_{\lambda^\star}(\widehat{\matC}_n)}
{D(\widehat{\matC}_n)}.
\]
Using $D(\widehat{\matC}_n)\ge \gamma$ gives
\[
\utility(\matC^\star)-\utility(\widehat{\matC}_n)
\le
\frac{1}{\gamma}|\lambda_n-\lambda^\star|
+
\frac{4\bconst}{\gamma}e_{n+1}.
\]
Taking expectations, using $\EE[e_{n+1}]=\mathrm{Err}(\empveceta_{n+1})$, it remains only to bound the root error. From
\cref{lem:sgd},
\[
\EE|\lambda_n-\lambda^\star|
\le
\sqrt{\EE[(\lambda_n-\lambda^\star)^2]}
\le
\frac{1}{\gamma\sqrt{n+1}}
+
2\sqrt{\frac{2\bconst}{\gamma}\mathrm{Err}(\empveceta^n)}.
\]
Substituting this into the preceding inequality proves the theorem.
\end{proof}

\subsection{Population lower bound}

\puLowerBound*
\begin{proof}
We use the standard two-point version of Le Cam's method \citep{LeCamYang2000,Tsybakov2009}. 
The hard part of the
problem is not estimating the conditional label probabilities, as they are identical under the two
hypotheses and revealed to the learner.  The learner only has to infer the
input marginal probability accurately enough to choose the correct population classifier.
We allow randomized learning algorithms throughout, conditioning also on their
independent random seed when describing the returned classifier.

Consider binary classification ($y \in \{0,1\}$) on the two-point instance space
$\instancespace=\{x_1,x_2\}$
with the regularized precision utility:
\[
\utility(\matC)=\frac{\tp}{\tp+\fp+\tfrac12}.
\]
For $\pi\in(0,1)$, define the distribution $\datadistribution_\pi(x,y)$ by
\[
\datadistribution_\pi(x_1)=\pi,
\qquad
\datadistribution_\pi(x_2)=1-\pi,
\qquad
\datadistribution_\pi(y=1|x_i) = \eta(x_i),
\]
and let
\[
u:=\eta(x_1)=\tfrac34,
\qquad
v:=\eta(x_2)=\tfrac14.
\]
The conditional probability function $\eta(\cdot)$ is the same for every
$\pi$, so knowing the exact probabilities does not reveal which input marginal is in
play.

Take an arbitrary randomized algorithm that observes $n$ i.i.d. examples $(x,y)^n$ and
returns a randomized classifier $\widehat{\vech}_n$. 
Conditional on the sample $(x,y)^n$ and the algorithm's random seed, the returned classifier is described by two probabilities
$q_1,q_2\in[0,1]$, where $q_i$ is the probability of predicting the positive
label on $x_i$.  Its population utility under $\datadistribution_\pi$, $\utility(\matC(\widehat{\vech}_n))$, is
\[
\utility_\pi(q_1,q_2)
:=
\frac{\pi u q_1+(1-\pi)v q_2}
{\pi q_1+(1-\pi)q_2+\frac12}.
\]
For fixed $\pi$ and $q_2$,
\[
\frac{\partial}{\partial q_1}\utility_\pi(q_1,q_2)
=
\frac{\pi\big((u-v)(1-\pi)q_2+\frac12u\big)}
{\big(\pi q_1+(1-\pi)q_2+\frac12\big)^2}
>0.
\]
Thus predicting positive on $x_1$ more often can only improve utility.  For a
lower bound we may therefore assume without loss of generality
that the returned classifier predicts with $q_1=1$,
as this can only decrease its regret. Denoting the remaining parameter $q_2$ simply by $q$,
the utility becomes:
\[
\utility_\pi(q):=\utility_\pi(1,q)
=
\frac{\pi u+(1-\pi)vq}{\pi+(1-\pi)q+\frac12}.
\]
Differentiating with respect to $q$ gives
\[
\frac{\partial}{\partial q}\utility_\pi(q)
=
\frac{(1-\pi)\big(\frac12v-(u-v)\pi\big)}
{\big(\pi+(1-\pi)q+\frac12\big)^2}.
\]
The sign changes at
\[
\pi_0:=\frac{\frac12 v}{u-v}=\frac14.
\]
Therefore, if $\pi>\pi_0$, the optimal classifier ``rejects'' $x_2$ and has
$q=0$; if $\pi<\pi_0$, the optimal classifier ``accepts'' $x_2$ and has $q=1$.

Set
\[
\varepsilon:=\frac{1}{32\sqrt n},
\qquad
\pi_+:=\pi_0+\varepsilon,
\qquad
\pi_-:=\pi_0-\varepsilon.
\]
For all $n\ge1$, $\pi_\pm\in[1/8,3/8]$.  Under $\pi_+$, direct algebraic manipulations
give for every $q\in[0,1]$,
\[
\begin{aligned}
\utility_{\pi_+}(0)-\utility_{\pi_+}(q)
&=
\frac{q(1-\pi_+)(u-v)(\pi_+-\pi_0)}
{(\pi_++\frac12)(\pi_+ +(1-\pi_+)q+\frac12)} \\
&\ge
\frac{5}{21}\,\varepsilon q,
\end{aligned}
\]
where in the above
we used $1-\pi_+\ge5/8$, $u-v=1/2$,
$\pi_++\frac12\le7/8$, and
$\pi_+ +(1-\pi_+)q+\frac12\le3/2$.  Hence
\[
\EE_{\pi_+}
[\utility(\matC(\optvech))-\utility(\matC(\widehat{\vech}_n))]
\ge
\frac{5}{21}\varepsilon\,\EE_{\pi_+}[Q],
\]
where $Q$ is a (sample-dependent) random variable, realization of which is $q$. 
Under $\pi_-$, similarly,
\[
\begin{aligned}
\utility_{\pi_-}(1)-\utility_{\pi_-}(q)
&=
\frac{(1-q)(1-\pi_-)(u-v)(\pi_0-\pi_-)}
{(1+\frac12)(\pi_- +(1-\pi_-)q+\frac12)} \\
&\ge
\frac{5}{36}\,\varepsilon(1-q),
\end{aligned}
\]
because $1-\pi_-\ge5/8$ and both denominator factors are at most
$1+\frac12=3/2$.  Thus
\[
\EE_{\pi_-}
[\utility(\matC(\optvech))-\utility(\matC(\widehat{\vech}_n))]
\ge
\frac{5}{36}\varepsilon\,\EE_{\pi_-}[1-Q].
\]
From now on, we use standard lower bounding arguments.
Let $\datadistribution_{\pi_+}^n$
and $\datadistribution_{\pi_-}^n$
be the product distributions of the sample $(x,y)^n$ for two environments. Since the conditional
label distribution is identical for both 
environments, the chain rule for KL divergence and independence of examples gives 
\[
\mathrm{KL}(\datadistribution_{\pi_+}^n\|\datadistribution_{\pi_-}^n)
=
n\,\mathrm{kl}(\pi_+\|\pi_-),
\]
where $\mathrm{kl}$ is the Bernoulli (binary) KL divergence:
\[
\mathrm{kl}(p\|q) = p \ln \frac{p}{q} + (1-p) \ln \frac{1-p}{1-q}.
\]
Using the second-order Taylor expansion around $p=q$, and upper-bounding the quadratic term,
$\mathrm{kl}(p\|q) \le \frac{(p-q)^2}{\min\{p(1-p),q(1-q)\}}$, which in our case gives: 
\[
\mathrm{kl}(\pi_+\|\pi_-)
\le
\frac{(\pi_+-\pi_-)^2}{\min\{\pi_-(1-\pi_-),\pi_+(1-\pi_+)\}}
\le
64\varepsilon^2.
\]
as $\pi_-,\pi_+ \in [1/8,3/8]$.
Consequently,
\[
\mathrm{KL}(\datadistribution_{\pi_+}^n\|\datadistribution_{\pi_-}^n)
\le
64n\varepsilon^2
=
\frac1{16}.
\]
Using Pinsker's inequality 
\[
\mathrm{TV}(\datadistribution_{\pi_+}^n,\datadistribution_{\pi_-}^n)
\le
\sqrt{\frac12\mathrm{KL}(\datadistribution_{\pi_+}^n\|\datadistribution_{\pi_-}^n)}
\le
\sqrt{\frac1{32}}.
\]
Appending the algorithm's independent random seed to the sample does not change
the total variation distance. Since $Q\in[0,1]$,
$|\EE_{\pi_+}[Q]-\EE_{\pi_-}[Q]|\le\mathrm{TV}(\datadistribution_{\pi_+}^n,\datadistribution_{\pi_-}^n)$. Therefore 
\[
\EE_{\pi_+}[Q]+\EE_{\pi_-}[1-Q]
=
1+\EE_{\pi_+}[Q]-\EE_{\pi_-}[Q]
\ge
1-\sqrt{\frac1{32}}
=:c_0.
\]
Combining the two regret lower bounds,
\[
\begin{aligned}
&\EE_{\pi_+}
[\utility(\matC(\optvech))-\utility(\matC(\widehat{\vech}_n))]
+
\EE_{\pi_-}
[\utility(\matC(\optvech))-\utility(\matC(\widehat{\vech}_n))]  \\
&\qquad\ge
\frac{5}{36}\varepsilon
\left(\EE_{\pi_+}[Q]+\EE_{\pi_-}[1-Q]\right)
\ge
\frac{5c_0}{36}\cdot\frac{1}{32\sqrt n}.
\end{aligned}
\]
At least one of $\datadistribution_{\pi_+}$ and
$\datadistribution_{\pi_-}$ therefore has expected PU regret at least
$c/\sqrt n$.%
\end{proof}

\section{LF Utilities with Label-Frequency Dependent Denominator Bounds}
\label{app:lf_p_dependent}

The global assumption $D(\matC)\ge\gamma$ for all
$\matC\in\confusionmatrixspace$ is stronger than what is needed for many
unregularized LF metrics.  For instance, the denominator of recall, F-measure,
and Jaccard contains the positive-label mass, and is therefore bounded away from
zero only on distributions whose positive-label frequency is bounded away from
zero.  This section covers the corresponding extension of the LF analysis. For simplicity, we
state it only for the label-adaptive version of \SOLO. This 
is essentially the LF
specialization of the $\vecp$-Lipschitzness and $\vecp$-smoothness framework \citep{Dembczynski_et_al_2017,kotlowski24a}.

We retain the normalization $0\le N(\matC)\le D(\matC)\le1$ and
$\|\bm A\|_{\max},\|\bm B\|_{\max}\le1$, but replace global denominator
positivity by \cref{as:lf_p_dependent}. If $D(\matC)=0$, assign the utility
any fixed value in $[0,1]$; the bounds below hold for every such convention.

The population and finite-sample arguments use this assumption differently.
At the population level, positive label frequencies give a denominator bound
for every classifier, so the root-tracking and PU proofs carry over directly.
For ETU, empirical frequencies can be small; we isolate those rare samples
and pay an exponentially small error. We establish the population result
first, then the frequency and benchmark bounds, and finally the ETU guarantee.

\subsection{Denominator bounds from label frequencies}
For a confusion matrix or tensor $\matC$, define the label-frequency vector
$\vecp(\matC)\in[0,1]^m$ by
\[
p_k(\matC)=
\begin{cases}
\sum_{j=1}^m C_{kj}, & \text{multi-class},\\[3pt]
C_{k,11}+C_{k,10}, & \text{multi-label}.
\end{cases}
\]
Thus, if $\matC(\vech)$ is calculated over data distribution $\datadistribution$,
$p_k(\matC) = \datadistribution(y_k=1)$ is the prior probability
of class $k$ in the multi-class case, or the prior marginal probability of label $k$ in the multi-label case. 
Likewise, if $\matC=\matC(\vecy^n,\vecpred^n)$ is empirical, then
$p_k(\matC)=n^{-1}\sum_{t=1}^n y_{tk}$
 and is independent of the
predictions.  

For $\rho>0$, write
\[
\confusionmatrixspace_\rho
:=
\{\matC\in\confusionmatrixspace:\min_k p_k(\matC)\ge\rho\}.
\]
For an input distribution $\mathds Q$, let
\[
\vecp_{\mathds Q}:=\EE_{\vecx\sim\mathds Q}[\veceta(\vecx)],
\]
The population vector is denoted by
\[
\vecp^\star=\EE_{\datadistribution}[\vecy] \qquad \text{(so that $p^{\star}_k = \datadistribution(y_k = 1)$)},
\]
and we write
$p_{\min}^\star:=\min_k p_k^\star$.

\begin{assumption}
\label{as:lf_p_dependent}
Assume $p_{\min}^\star>0$. For every $\rho\in(0,p_{\min}^\star)$ there is a constant
$\gamma_\rho>0$ such that
\[
D(\matC)\ge \gamma_\rho
\qquad\text{for all }\matC\in\confusionmatrixspace_\rho .
\]
\end{assumption}

For binary or micro-averaged recall, F-measure, and Jaccard, one may take
$\gamma_\rho$ simply proportional to $\rho$.
Precision is different: its denominator is the predicted-positive mass, not the
positive-label mass, so it still requires explicit regularization or a restriction on the
predicted-positive mass.

\begin{lemma}[Local Lipschitzness and smoothness]
\label{lem:lf_local_smoothness_p}
Under \cref{as:lf_p_dependent}, the LF utility is $L_\rho$-Lipschitz and
$M_\rho$-smooth on $\confusionmatrixspace_\rho$, with
\[
L_\rho \le \frac{2m}{\gamma_\rho},\qquad
M_\rho \le \frac{4m^2}{\gamma_\rho^2}
\quad\text{(multi-class)},
\]
and
\[
L_\rho \le \frac{4\sqrt m}{\gamma_\rho},\qquad
M_\rho \le \frac{16m}{\gamma_\rho^2}
\quad\text{(multi-label)}.
\]
\end{lemma}

\begin{proof}
The proof is identical to that of \cref{lem:lf_LM_global}, except that the
lower bound $D(\matC)\ge\gamma$ is used only for
$\matC\in\confusionmatrixspace_\rho$ and is replaced by
$D(\matC)\ge\gamma_\rho$.  Since
$\confusionmatrixspace_\rho$ is convex, the Hessian bound holds along every
line segment contained in this region, giving smoothness on
$\confusionmatrixspace_\rho$.
\end{proof}

\subsection{Population root tracking and PU regret}
Population confusion matrices always have the fixed label-frequency vector
$\vecp^\star$, irrespective of the classifier. Therefore their denominators
are at least $\gamma_\rho$ for every $\rho<p_{\min}^\star$.
This is enough for root tracking and the PU guarantee: neither requires
concentration of empirical label frequencies.

\begin{lemma}[Dinkelbach root under a fixed input distribution]
\label{lem:p_dependent_dinkelbach}
Fix an input distribution $\mathds Q$ such that $\min_k p_{\mathds Q,k}\ge\rho$ and
define
\[
\Phi_{\mathds Q}(\lambda)
:=
\sup_{\vech}
\left\{
N(\matC_{\mathds Q}(\vech))-\lambda D(\matC_{\mathds Q}(\vech))
\right\},
\]
where
$\matC_{\mathds Q}(\vech)=
\EE_{\vecx\sim\mathds Q}[\matC(\veceta(\vecx),\vech(\vecx))]$.
Let
$\lambda_{\mathds Q}^\star:=\sup_{\vech}
\utility(\matC_{\mathds Q}(\vech))$.  Then
$\Phi_{\mathds Q}(\lambda_{\mathds Q}^\star)=0$ and, for all
$\lambda\in[0,1]$,
\[
(\lambda-\lambda_{\mathds Q}^\star)\Phi_{\mathds Q}(\lambda)
\le
-\gamma_\rho(\lambda-\lambda_{\mathds Q}^\star)^2 .
\]
\end{lemma}

\begin{proof}
For every classifier $\vech$, the confusion matrix
$\matC_{\mathds Q}(\vech)$ has label-frequency vector $\vecp_{\mathds Q}$,
because label frequencies do not depend on the prediction rule.  Hence
$D(\matC_{\mathds Q}(\vech))\ge\gamma_\rho$.
The identity
$\utility_\lambda(\matC_{\mathds Q}(\vech))
=D(\matC_{\mathds Q}(\vech))(\utility(\matC_{\mathds Q}(\vech))-\lambda)$
therefore gives the root and strong-sign claims by the argument of
\cref{prop:dinkelbach_main}, with $\gamma_\rho$ in place of $\gamma$.
\end{proof}

\begin{lemma}[Label-adaptive root tracking under
$\vecp$-dependent denominator bounds]
\label{lem:p_dependent_sgd}
Fix $\rho\in(0,p_{\min}^\star)$ and run the label-adaptive version of
\SOLO with stepsize $\alpha_t=1/(\gamma_\rho(t+1))$.  Then
\[
\EE[(\lambda_t-\lambda^\star)^2]
\le
\frac{1}{\gamma_\rho^2(t+1)}
+
\frac{8\bconst}{\gamma_\rho}
\frac1t\sum_{s=1}^t
\EE\|\empveceta_s(\vecx_s)-\veceta(\vecx_s)\|_1,
\]
and consequently
\[
\frac1n\sum_{t=1}^n\EE|\lambda_{t-1}-\lambda^\star|
\le
\frac{2}{\gamma_\rho\sqrt n}
+
4\sqrt{\frac{2\bconst}{\gamma_\rho}\mathrm{Err}(\empveceta^n)}.
\]
\end{lemma}

\begin{proof}
The proof of \cref{lem:sgd} uses the denominator lower bound only through the
population strong-sign inequality for $\Phi$.  Since every population confusion
matrix $\matC(\vech)$ has label-frequency vector $\vecp^\star$ and
$\vecp^\star\ge p_{\min}^\star\bm 1\ge\rho\bm 1$,
\cref{lem:p_dependent_dinkelbach} gives this strong-sign inequality with
$\gamma_\rho$.  The CPE perturbation part is unchanged because
\cref{lem:lf_pointwise_cpe} uses only $\|\bm A-\lambda\bm B\|_{\max}\le2$.
Replacing $\gamma$ by $\gamma_\rho$ in the recursion of \cref{lem:sgd}
therefore proves the result for the label-adaptive update.
\end{proof}

\begin{theorem}[PU regret for label-adaptive \SOLO with
$\vecp$-dependent denominator bounds]
\label{thm:p_dependent_lf_pu}
Fix $\rho\in(0,p_{\min}^\star)$ and run the label-adaptive version of
\SOLO with stepsize $\alpha_t=1/(\gamma_\rho(t+1))$.  Return the final
root-induced classifier
\[
\widehat{\vech}_n(\vecx)\in
\argmax_{\vecpred}
(\bm A-\lambda_n\bm B)\cdot
\matC(\empveceta_{n+1}(\vecx),\vecpred).
\]
Then
\[
\regret_n^{\mathrm{PU}}
\le
\frac{1}{\gamma_\rho}
\left[
\frac{1}{\gamma_\rho\sqrt{n+1}}
+
2\sqrt{
\frac{2\bconst}{\gamma_\rho}\mathrm{Err}(\empveceta^n)}
\right]
+
\frac{4\bconst}{\gamma_\rho}
\mathrm{Err}(\empveceta_{n+1}).
\]
\end{theorem}

\begin{proof}
The proof of \cref{thm:lf_pu} applies without change.  The population
confusion matrices of both $\optvech$ and $\widehat{\vech}_n$ have
label-frequency vector $\vecp^\star$, hence their denominators are at least
$\gamma_\rho$.  The root-tracking term is controlled by
\cref{lem:p_dependent_sgd}, and the CPE perturbation term is controlled by
\cref{lem:lf_pointwise_cpe}.
\end{proof}

\subsection{Label-frequency concentration and the ETU benchmark}
For ETU regret we also need to control confusion matrices formed from a
finite sample. There are two relevant frequency vectors:
$n^{-1}\sum_t\veceta(\vecx_t)$ for conditional mean matrices, and
$n^{-1}\sum_t\vecy_t$ for realized matrices. The event $E$ below controls
the first and ensures that the empirical Dinkelbach root exists with the
required denominator bound. The event $F$ controls the second and allows
us to convert the algorithm's realized surrogate into utility.
Both events depend only on the data, not on the predictions.

We use an intermediate threshold $\bar\rho$ between $\rho$ and
$p_{\min}^\star$. This leaves room for labels to fluctuate around their
conditional means while still remaining above $\rho$. The midpoint choice
makes the two Hoeffding bounds identical.

\begin{lemma}[Label-frequency concentration]
\label{lem:p_dependent_frequency}
Fix $\rho\in(0,p_{\min}^\star)$ and set
\[
\bar\rho:=\frac{p_{\min}^\star+\rho}{2},
\qquad
\delta_n(\rho):=
m\exp\left(-\frac{n(p_{\min}^\star-\rho)^2}{2}\right).
\]
Let
\[
\begin{aligned}
E&:=\left\{\min_k\frac1n\sum_{t=1}^n\eta_k(\vecx_t)\ge\bar\rho\right\},\\
F&:=\left\{\min_k\frac1n\sum_{t=1}^n y_{tk}\ge\rho\right\}.
\end{aligned}
\]
Then
\[
\datadistribution(E^c)\le\delta_n(\rho),\qquad
\datadistribution(F^c\mid\vecx^n)\le\delta_n(\rho)
\quad\text{for all }\vecx^n\in E.
\]
In particular, $\datadistribution(F^c)\le2\delta_n(\rho)$.
\end{lemma}

\begin{proof}
For the first claim, the random variables $\eta_k(\vecx_t)\in[0,1]$ are
i.i.d. with mean $p_k^\star\ge p_{\min}^\star$.  Hoeffding's inequality and a
union bound over $k=1,\ldots,m$ give
\[
\datadistribution(E^c)
\le
m\exp\{-2n(p_{\min}^\star-\bar\rho)^2\}
=
\delta_n(\rho).
\]
For the second claim, condition on an input sequence in $E$.  For every
$k$, the conditionally independent variables $y_{1k},\ldots,y_{nk}$ have
average conditional mean at least $\bar\rho$.  Hoeffding's inequality for
independent bounded variables with nonidentical means gives
\[
\datadistribution\left(
\left.
\frac1n\sum_{t=1}^n y_{tk}<\rho
\right|\vecx^n
\right)
\le
\exp\{-2n(\bar\rho-\rho)^2\}
=
\exp\left(-\frac{n(p_{\min}^\star-\rho)^2}{2}\right).
\]
A union bound over $k=1,\ldots,m$ gives the conditional claim. Finally,
\[
\datadistribution(F^c)
\le\datadistribution(E^c)
 +\EE[\bm 1_E\datadistribution(F^c\mid\vecx^n)]
\le2\delta_n(\rho).
\]
\end{proof}

\begin{lemma}[ETU--PU benchmark gap under local denominator bounds]
\label{lem:p_dependent_benchmark_gap}
Fix $\rho\in(0,p_{\min}^\star)$ and let $L_\rho,M_\rho$ and
$\delta_n(\rho)$ be as above. Then
\[
\EE[\utility^{\star}_{\ETU}(\vecx^n)]-\lambda^\star
\le\frac1{\gamma_\rho\sqrt n}
 +\frac{M_\rho\aconst}{2n}
 +\bigl(2+L_\rho\sqrt{2\aconst}\bigr)\delta_n(\rho).
\]
\end{lemma}

\begin{proof}
As in \cref{lem:lf_benchmark_gap}, we compare the ETU benchmark with an
empirical Dinkelbach root and then compare that root with $\lambda^\star$.
Here the denominator bound and smoothness are available only when label
frequencies are sufficiently large. We therefore carry out the comparison
for input sequences in $E$, where the conditional label frequencies are
large enough, and bound the contribution of $E^c$ separately.

Fix $\vecx^n\in E$, where $E$ is defined in
\cref{lem:p_dependent_frequency}. For a deterministic prediction sequence
$\bm z^n$, write
\[
\bar{\matC}(\bm z^n;\vecx^n)
:=\frac1n\sum_{t=1}^n\matC(\veceta(\vecx_t),\bm z_t),
\qquad
\widehat\Phi_n(\lambda)
:=\max_{\bm z^n}\utility_\lambda(\bar{\matC}(\bm z^n;\vecx^n)).
\]
Because the surrogate is linear, the maximum over $\bm z^n$ can be taken
separately for each example. Thus $\widehat\Phi_n$ is the same empirical
Dinkelbach map as in the proof of \cref{lem:lf_benchmark_gap}. Every matrix
$\bar{\matC}(\bm z^n;\vecx^n)$ has label frequencies at least $\bar\rho$
on $E$, so its denominator is at least $\gamma_\rho$.
Thus \cref{lem:p_dependent_dinkelbach} gives a unique root
$\widehat\lambda_n\in[0,1]$, and
\[
\utility(\bar{\matC}(\bm z^n;\vecx^n))\le\widehat\lambda_n
\qquad\text{for every }\bm z^n.
\]
For completeness, define $\widehat\lambda_n$ arbitrarily in $[0,1]$ on
$E^c$; we will use its root property only on $E$.

To control this root, observe that, for $\lambda_1<\lambda_2$, %
\[
\utility_{\lambda_2}(\bar{\matC})
=\utility_{\lambda_1}(\bar{\matC})
 -(\lambda_2-\lambda_1)D(\bar{\matC})
\le\utility_{\lambda_1}(\bar{\matC})
 -\gamma_\rho(\lambda_2-\lambda_1).
\]
Maximizing over prediction sequences gives, on $E$,
\begin{equation}
\widehat\Phi_n(\lambda_2)
\le\widehat\Phi_n(\lambda_1)-\gamma_\rho(\lambda_2-\lambda_1).
\label{eq:p_dep_empirical_monotonicity}
\end{equation}
The root comparison in the proof of \cref{lem:lf_benchmark_gap} therefore
applies on $E$:
\[
|\widehat\lambda_n-\lambda^\star|
\le\frac{|\widehat\Phi_n(\lambda^\star)-\Phi(\lambda^\star)|}{\gamma_\rho}.
\]
Recall that
$\widehat\Phi_n(\lambda^\star)=n^{-1}\sum_t\Phi_{\vecx_t}(\lambda^\star)$
and $\Phi(\lambda^\star)=0$. The terms in this average are independent,
have mean zero, and belong to $[-1,1]$. Hence
\[
\EE|\widehat\Phi_n(\lambda^\star)-\Phi(\lambda^\star)|
\le\sqrt{\EE[\widehat\Phi_n(\lambda^\star)^2]}
\le\frac1{\sqrt n}.
\]
This expectation is over all input samples. To use it with the root bound,
which holds only on $E$, we multiply that bound by $\bm 1_E$ and then
use $\bm 1_E\le1$. This gives
\begin{equation}
\EE\bigl[|\widehat\lambda_n-\lambda^\star|\bm 1_E\bigr]
\le\frac1{\gamma_\rho\sqrt n}.
\label{eq:p_dep_root_gap_on_E}
\end{equation}

We next compare the expected utility over labels with the utility of the
conditional mean confusion matrix. This is where local smoothness is needed. Still fixing
$\vecx^n\in E$ and $\bm z^n$, abbreviate
\[
\matC_n:=\matC(\vecy^n,\bm z^n),
\qquad
\bar{\matC}:=\bar{\matC}(\bm z^n;\vecx^n),
\qquad
\bm V:=\matC_n-\bar{\matC}.
\]
Conditional on $\vecx^n$, $\EE[\bm V\mid\vecx^n]=0$ and
$\EE[\|\bm V\|_2^2\mid\vecx^n]\le\aconst/n$, by the same variance
calculation as in \cref{lem:conditional_smoothness_oblivious}.
The conditional mean $\bar{\matC}$ belongs to
$\confusionmatrixspace_\rho$ because $\vecx^n\in E$. The realized matrix
$\matC_n$ also belongs to this region whenever $F$ holds. Local smoothness
therefore gives, on $F$,
\[
\utility(\matC_n)\le\utility(\bar{\matC})
 +\nabla\utility(\bar{\matC})\cdot\bm V
 +\frac{M_\rho}{2}\|\bm V\|_2^2.
\]
If this inequality held for all label realizations, the linear term would
vanish after taking conditional expectations, since
$\EE[\bm V\mid\vecx^n]=0$. Here we can apply it only on $F$, so we must
retain the indicator $\bm 1_F$. Using the zero expectation over all labels,
we can express the remaining linear term through $F^c$:
\[
\EE[\nabla\utility(\bar{\matC})\cdot\bm V\bm 1_F\mid\vecx^n]
=-\EE[\nabla\utility(\bar{\matC})\cdot\bm V\bm 1_{F^c}\mid\vecx^n].
\]
By \cref{lem:lf_local_smoothness_p},
$\|\nabla\utility(\bar{\matC})\|_2\le L_\rho$, and the diameter of the
confusion-matrix space gives $\|\bm V\|_2\le\sqrt{2\aconst}$.
Thus the absolute value of this conditional expectation is at most
$L_\rho\sqrt{2\aconst}\datadistribution(F^c\mid\vecx^n)$.
The quadratic term, multiplied by $\bm 1_F$, is nonnegative and has
conditional expectation at most $M_\rho\aconst/(2n)$ by the variance bound
above. Finally, label realizations in $F^c$ contribute at most
$\datadistribution(F^c\mid\vecx^n)$ to the expected utility, since
$0\le\utility(\matC_n)\le1$. Splitting the expectation over $F$ and $F^c$
and using $\utility(\bar{\matC})\ge0$, we obtain
\[
\begin{aligned}
\EE[\utility(\matC_n)\mid\vecx^n]
&\le\utility(\bar{\matC})+\frac{M_\rho\aconst}{2n}
 +(1+L_\rho\sqrt{2\aconst})\datadistribution(F^c\mid\vecx^n)\\
&\le\widehat\lambda_n+\frac{M_\rho\aconst}{2n}
 +(1+L_\rho\sqrt{2\aconst})\delta_n(\rho).
\end{aligned}
\]
The right-hand side is independent of the chosen prediction sequence, so
maximizing over $\bm z^n$ gives the same bound for
$\utility^{\star}_{\ETU}(\vecx^n)$ whenever $\vecx^n\in E$.
We can now average over the input sample. On $E$ we use this bound; on
$E^c$ we use
$\utility^{\star}_{\ETU}(\vecx^n)-\lambda^\star\le1$, which follows
from $\utility^{\star}_{\ETU}(\vecx^n)\le1$ and $\lambda^\star\ge0$.
Splitting the expectation over these two events gives
\[
\begin{aligned}
\EE[\utility^{\star}_{\ETU}(\vecx^n)]-\lambda^\star
&\le\EE[(\widehat\lambda_n-\lambda^\star)\bm 1_E]
 +\frac{M_\rho\aconst}{2n}\\
&\quad +(1+L_\rho\sqrt{2\aconst})\delta_n(\rho)
 +\datadistribution(E^c),
\end{aligned}
\]
To finish, bound the first term by
$\EE[|\widehat\lambda_n-\lambda^\star|\bm 1_E]$ and apply
\eqref{eq:p_dep_root_gap_on_E}. The remaining exceptional-event
probability is at most $\delta_n(\rho)$ by
\cref{lem:p_dependent_frequency}, giving the stated inequality.
\end{proof}

\subsection{ETU regret under local denominator bounds}

The final argument now has the same form as the global-denominator proof:
compare the online utility with $\lambda^\star$, then add the benchmark gap.
Only the conversion from the realized surrogate to utility must be restricted
to $F$. The following bound has the same leading terms as
\cref{thm:lf_etu}, with an additional exponentially small term.

\begin{theorem}[ETU regret for label-adaptive \SOLO with
$\vecp$-dependent denominator bounds]
\label{thm:p_dependent_lf_etu}
Fix $\rho\in(0,p_{\min}^\star)$ and run the label-adaptive version of
\SOLO with stepsize $\alpha_t=1/(\gamma_\rho(t+1))$.  Let
$L_\rho,M_\rho$ be the local constants from
\cref{lem:lf_local_smoothness_p} and let $\delta_n(\rho)$ be defined in
\cref{lem:p_dependent_frequency}.  Then
\[
\begin{aligned}
\regret_n^{\ETU}
&\le
\frac{4}{\gamma_\rho^2\sqrt n}
+
\frac{4}{\gamma_\rho}
\sqrt{\frac{2\bconst}{\gamma_\rho}\mathrm{Err}(\empveceta^n)}
+
\frac{4\bconst}{\gamma_\rho}\mathrm{Err}(\empveceta^n)
+
\frac{M_\rho\aconst}{2n}  \\
&\quad
+
\left(
4+L_\rho\sqrt{2\aconst}
\right)\delta_n(\rho).
\end{aligned}
\]
In particular, if $p_{\min}^\star$ is fixed and
$\rho<p_{\min}^\star$ is fixed, the extra term is exponentially small in
$n$.
\end{theorem}

\begin{proof}
We first compare the expected utility of the online predictions with the
population optimum $\lambda^\star$. We will then use
\cref{lem:p_dependent_benchmark_gap} to replace this population benchmark
with the ETU benchmark. The argument follows the proof of \cref{thm:lf_etu},
but we must account for samples on which the realized label frequencies
are too small to guarantee a positive denominator bound.

Let $\mathcal F_{t-1}$ denote the history before round $t$, including the
randomness that determines the current prediction rule, and write
\[
\epsilon_t:=\|\empveceta_t(\vecx_t)-\veceta(\vecx_t)\|_1,
\qquad
r_t:=\utility_{\lambda^\star}(\matC(\vecy_t,\vecpred_t)),
\qquad
S_n:=\frac1n\sum_{t=1}^n r_t.
\]
The quantity $S_n$ is the surrogate value of the algorithm's final empirical
confusion matrix. More precisely, with
$\matC_n:=\matC(\vecy^n,\vecpred^n)$, linearity gives
\[
S_n=N(\matC_n)-\lambda^\star D(\matC_n).
\]
To bound its negative part, we use the prediction comparison
\eqref{eq:lf_population_prediction_gap}. That comparison requires only
$0\le D\le1$ and the CPE perturbation bound, so it remains valid under the
present assumptions. Taking expectations over the fresh example gives
\[
\EE[r_t\mid\mathcal F_{t-1}]
\ge-|\lambda_{t-1}-\lambda^\star|
 -4\bconst\EE[\epsilon_t\mid\mathcal F_{t-1}].
\]
Define the fluctuation around these conditional expectations by
\[
M_n:=\frac1n\sum_{t=1}^n
 \bigl(r_t-\EE[r_t\mid\mathcal F_{t-1}]\bigr).
\]
Since $|r_t|\le1$, the martingale variance calculation from the proof of
\cref{thm:lf_etu} gives $\EE|M_n|\le n^{-1/2}$. Summing the preceding
conditional lower bounds and using
$S_n=n^{-1}\sum_t\EE[r_t\mid\mathcal F_{t-1}]+M_n$, we obtain
\[
(-S_n)_+
\le\frac1n\sum_{t=1}^n|\lambda_{t-1}-\lambda^\star|
 +\frac{4\bconst}{n}\sum_{t=1}^n
   \EE[\epsilon_t\mid\mathcal F_{t-1}]
 +|M_n|.
\]
All these bounds hold without restricting the data to a particular event.

We now convert the surrogate bound into a utility bound. Recall the event
\[
F=\left\{\min_k\frac1n\sum_{t=1}^n y_{tk}\ge\rho\right\}
\]
from \cref{lem:p_dependent_frequency}. On $F$, the label frequencies of
$\matC_n$ are at least $\rho$, regardless of the algorithm's predictions.
Consequently, $\matC_n\in\confusionmatrixspace_\rho$ and
$D(\matC_n)\ge\gamma_\rho$, giving
\[
\lambda^\star-\utility(\matC_n)
=\frac{-S_n}{D(\matC_n)}
\le\frac{(-S_n)_+}{\gamma_\rho}
\qquad\text{on }F.
\]
For samples in $F^c$, we cannot use this denominator bound. We can still
bound the difference in utilities directly: since $\lambda^\star\le1$
and $\utility(\matC_n)\ge0$, we always have
$\lambda^\star-\utility(\matC_n)\le1$.
Splitting the expectation over $F$ and $F^c$ therefore yields
\[
\begin{aligned}
\lambda^\star-\EE[\utility(\matC_n)]
&=\EE[(\lambda^\star-\utility(\matC_n))\bm 1_F]
 +\EE[(\lambda^\star-\utility(\matC_n))\bm 1_{F^c}]\\
&\le\frac1{\gamma_\rho}\EE[(-S_n)_+\bm 1_F]
 +\datadistribution(F^c)\\
&\le\frac1{\gamma_\rho}\EE[(-S_n)_+]
 +\datadistribution(F^c).
\end{aligned}
\]
The last inequality uses $(-S_n)_+\ge0$. In particular, we can use the
unconditional root and martingale bounds above, without conditioning them
on $F$. Substituting the bound for $(-S_n)_+$, taking expectations, and
using the definition of $\mathrm{Err}(\empveceta^n)$ gives
\[
\begin{aligned}
\lambda^\star-\EE[\utility(\matC_n)]
&\le\frac1{\gamma_\rho n}\sum_{t=1}^n
 \EE|\lambda_{t-1}-\lambda^\star|
 +\frac{4\bconst}{\gamma_\rho}\mathrm{Err}(\empveceta^n)\\
&\quad +\frac1{\gamma_\rho\sqrt n}+\datadistribution(F^c).
\end{aligned}
\]
The root-tracking guarantee in \cref{lem:p_dependent_sgd} bounds the first
term, while \cref{lem:p_dependent_frequency} gives
$\datadistribution(F^c)\le2\delta_n(\rho)$. Thus
\[
\begin{aligned}
\lambda^\star-\EE[\utility(\matC_n)]
&\le\frac{2}{\gamma_\rho^2\sqrt n}
 +\frac4{\gamma_\rho}
  \sqrt{\frac{2\bconst}{\gamma_\rho}\mathrm{Err}(\empveceta^n)}
 +\frac{4\bconst}{\gamma_\rho}\mathrm{Err}(\empveceta^n)\\
&\quad +\frac1{\gamma_\rho\sqrt n}+2\delta_n(\rho).
\end{aligned}
\]
It remains to compare with the ETU benchmark. By definition,
\[
\regret_n^{\ETU}
=\bigl(\EE[\utility^{\star}_{\ETU}(\vecx^n)]-\lambda^\star\bigr)
 +\bigl(\lambda^\star-\EE[\utility(\matC_n)]\bigr).
\]
The first difference is bounded by
\cref{lem:p_dependent_benchmark_gap}, and the second by the preceding
display. Adding the bounds gives the claimed result: the terms of order
$n^{-1/2}$ satisfy
$2/(\gamma_\rho^2\sqrt n)+2/(\gamma_\rho\sqrt n)
\le4/(\gamma_\rho^2\sqrt n)$ because $\gamma_\rho\le1$, and the terms
involving $\delta_n(\rho)$ sum to
$(4+L_\rho\sqrt{2\aconst})\delta_n(\rho)$.
\end{proof}

\clearpage
\section{Experimental Details}
\label{app:experiments}

\begin{table}[ht]
\caption{Dataset split sizes and numbers of labels or classes $m$.}
\label{tab:datasets}
\centering
\begin{tabular}{l|rrrr}
\toprule
Dataset & \multicolumn{1}{|c}{$n_{\text{ CPE train}}$} & \multicolumn{1}{c}{$n_{\text{ online test}}$} & \multicolumn{1}{c}{$n_{\text{ PU test}}$} & \multicolumn{1}{c}{$m$} \\
\midrule
YouTube & 22,192 & 4,755 & 4,756 & 47 \\
Mediamill & 30,734 & 6,586 & 6,587 & 101 \\
Flickr & 56,359 & 12,076 & 12,078 & 195 \\
RCV1X & 545,866 & 116,971 & 116,972 & 2,456 \\
\midrule
Caltech-256 & 20,846 & 4,467 & 4,467 & 256 \\
LEDGAR & 56,000 & 12,000 & 12,000 & 100 \\
\bottomrule
\end{tabular}
\end{table}

\paragraph{Data splits and repetitions.}
We pool the original training and test partitions, randomly split the examples into CPE-training, online, and PU sets in proportions $70\%/15\%/15\%$, and train a separate CPE for each split. 
The splits are unstratified; the CPE-training and online sizes are rounded down, with the remainder assigned to PU evaluation. 
Exact sizes and label counts are given in \cref{tab:datasets}.
All methods share the CPE, partitions, and online ordering within a repetition. We repeat each experiment 10 times and report the mean and standard deviation of each metric.

\paragraph{Multi-label CPE training.}
For multi-label experiments, we train logistic-regression CPEs with LIBLINEAR~\citep{liblinear} and $L_2$ regularization. The cost $C$ is selected from $\{1,4,8,16,32,64\}$ by cross-validation on the CPE train set to minimize log loss. 
All downstream methods use the same fitted CPE within each split.

\paragraph{Multi-class CPE training.}
Caltech-256 uses VGG16 features, and LEDGAR uses TF-IDF features.
For each dataset and split, we fit a multinomial logistic-regression CPE with $L_2$ regularization and LBFGS. The cost $C$ is selected from $\{1,4,8,16,32,64\}$ by cross-validation on the CPE train set. 
The class weights in \cref{eq:multiclass-cwf} are computed from the train-partition class counts, supplied before streaming, and shared by all methods.

\paragraph{Method settings.}
The online methods predict before observing the current label and freeze their final state for PU prediction. 
For \OMMA, this final-state evaluation is a heuristic; the concave-utility guaranty in \cref{thm:concave_pu} uses a randomized online-to-batch classifier.
OFO, Greedy, \OMMA add a small $\rho=1/t$ regularization to the confusion-matrix estimates to bound it away from zero.
\SOLO uses $\lambda_0=0.5$, projects root estimates onto $[0,1]$, and uses $\alpha_t=1/(t+1)$, where $t$ counts root updates. 
For macro metrics, each label has its own counter, updated when the label is true or predicted positive.
No parameter tuning is performed on the online or PU sets; all hyperparameters are fixed across datasets and repetitions.

\paragraph{Computational resources.}
All experiments were conducted on a workstation with 64 GB of RAM and a 24-core CPU and can be reproduced on a single workstation in under 24 hours.

\paragraph{Sensitivity protocol.}
In \Cref{app:sensitivity}, we vary one factor at a time over 5 repetitions (not 10, like in the case of the main results) on YouTube, Flickr, Caltech-256, and LEDGAR datasets.
References use $\lambda_0=0.5$, $\rho=1$, and $\alpha_t=\alpha_0/(t+1)^{\alpha_e}$, with $\alpha_e=1$ and $\alpha_0=1$.
To study sensitivity to the quality of the CPEs, we additionally retrain CPEs on nested unstratified $100\%$, $40\%$, and $20\%$ training subsets, keeping evaluation partitions, orderings, method settings, and weights fixed.

\clearpage
\section{Additional results}
\label{app:additional-results}

\begin{figure*}[ht]
\caption{Incremental online performance (\%) on YouTube and Mediamill, averaged over 10 runs. The first point is at $t=100$.}
\label{fig:all-plots}
    \centering
    
    \vspace{5pt}\datasettable{YouTube}\vspace{0.5cm}
    
    \includegraphics[width=0.46\textwidth]{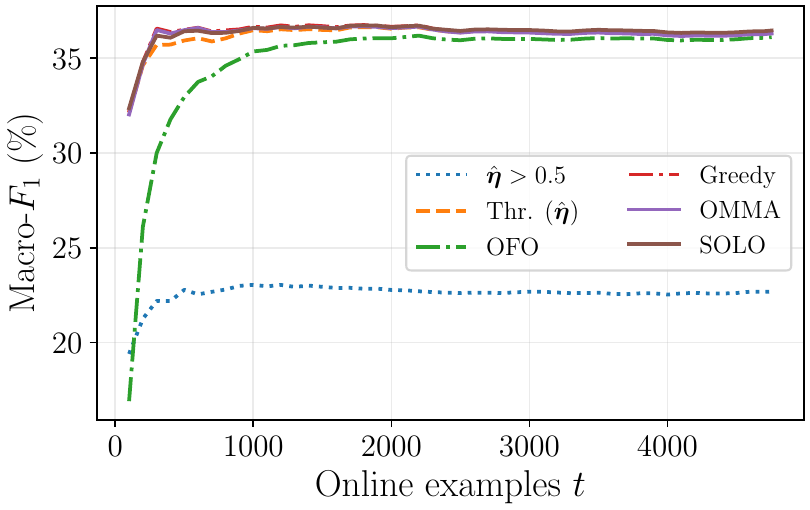}
    \hspace{0.05\textwidth}
    \includegraphics[width=0.46\textwidth]{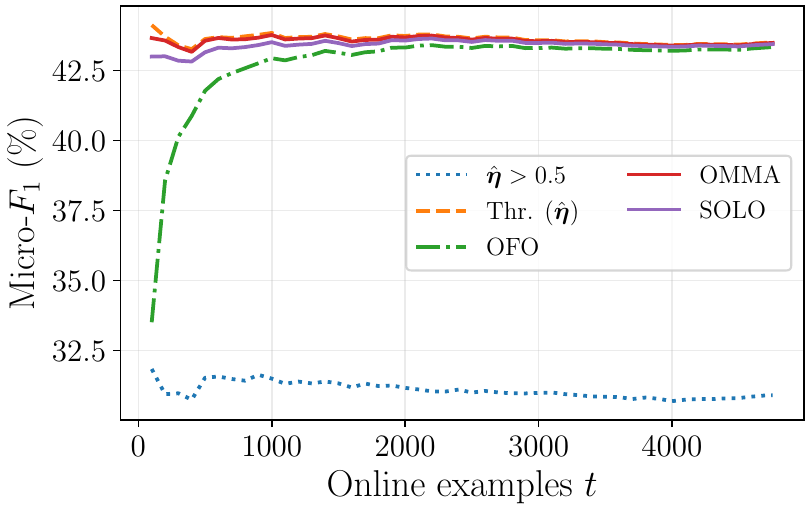} \\
    \vspace{0.5cm}
    \includegraphics[width=0.46\textwidth]{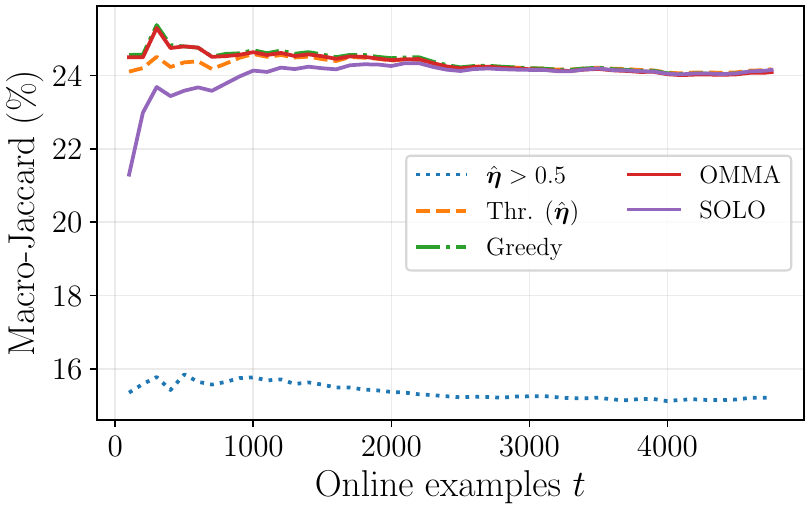}
    \hspace{0.05\textwidth}
    \includegraphics[width=0.46\textwidth]{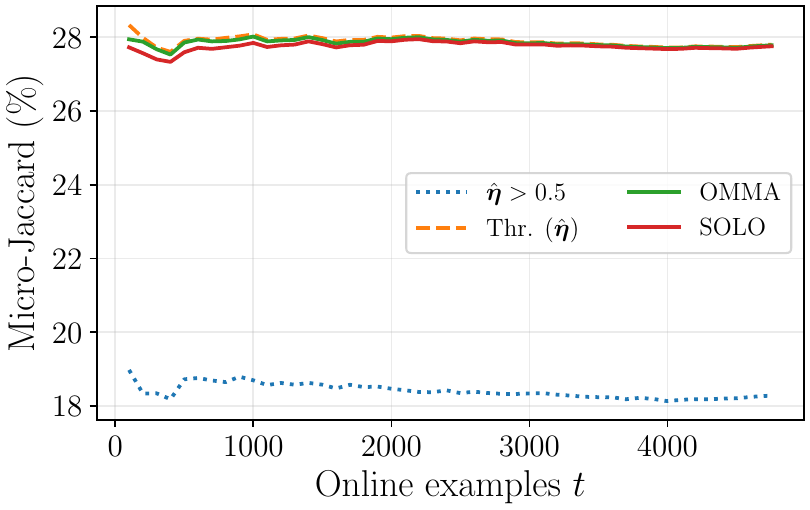} \\

    \vspace{5pt}\datasettable{Mediamill}\vspace{0.5cm}

    \includegraphics[width=0.46\textwidth]{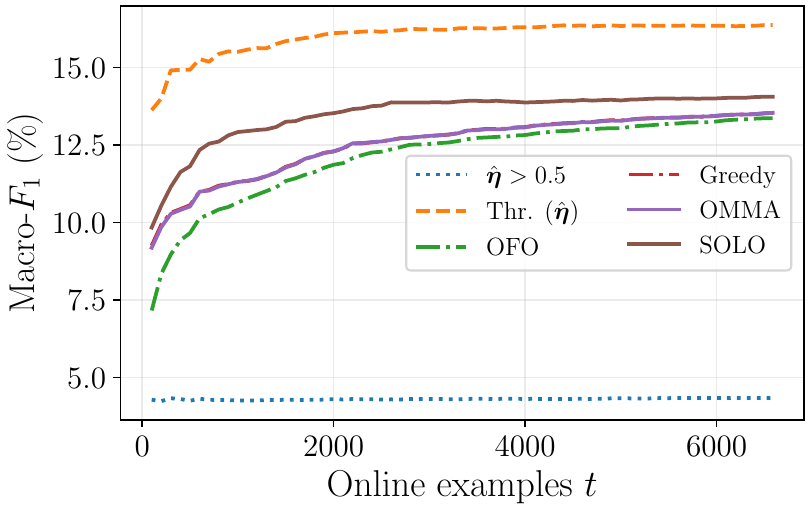}
    \hspace{0.05\textwidth}
    \includegraphics[width=0.46\textwidth]{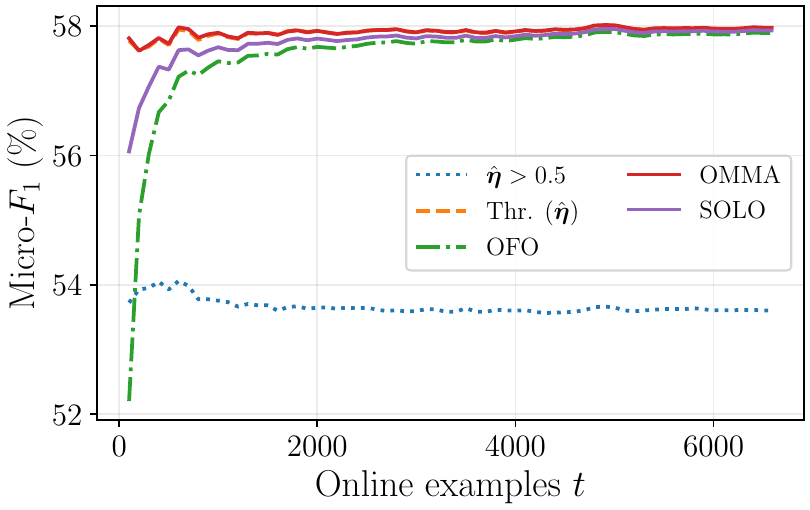} \\
    \vspace{0.5cm}
    \includegraphics[width=0.46\textwidth]{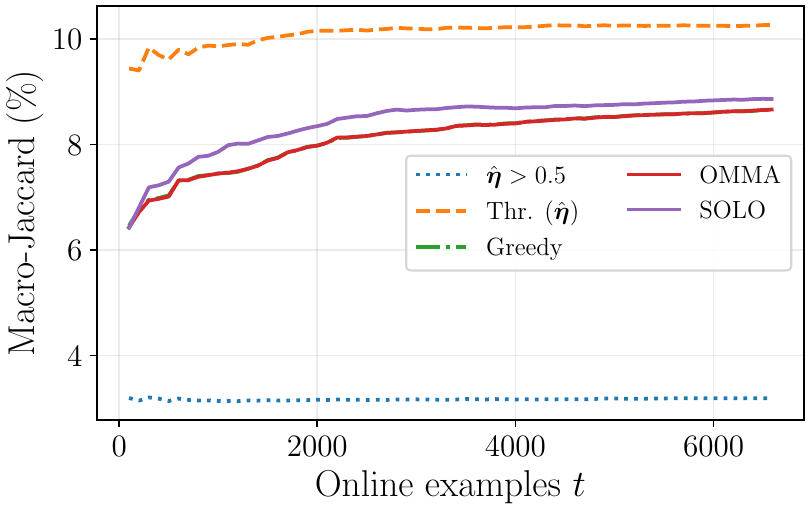}
    \hspace{0.05\textwidth}
    \includegraphics[width=0.46\textwidth]{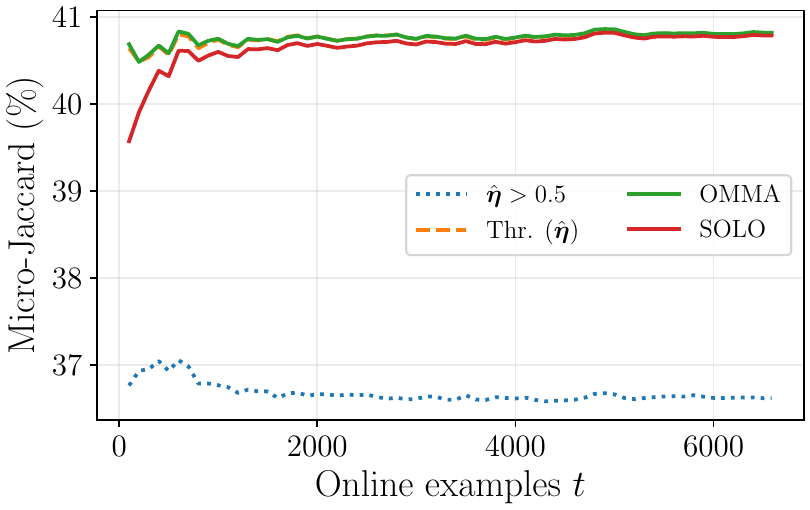} \\
\end{figure*}

\begin{figure*}[ht]
    \caption{Incremental online performance (\%) on Flickr and RCV1X, averaged over 10 runs. The first point is at $t=100$.}
    \label{fig:all-plots-continued}
    \centering
    \vspace{5pt}\datasettable{Flickr}\vspace{0.5cm}
    
    \includegraphics[width=0.46\textwidth]{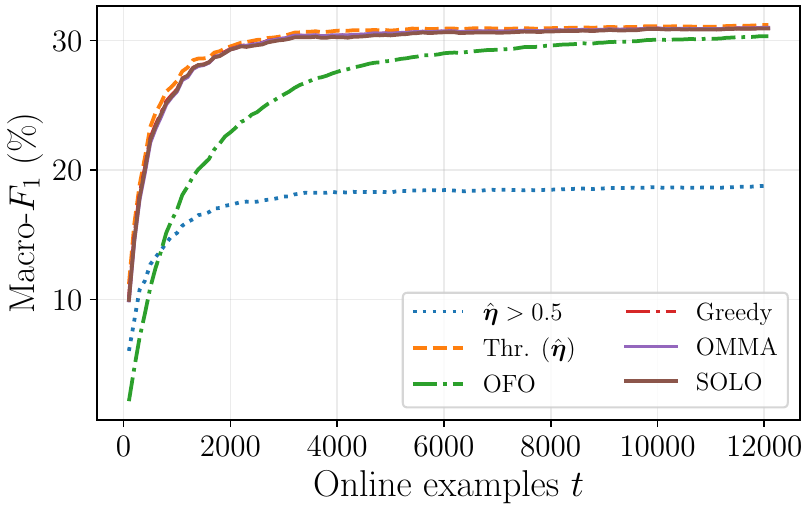}
    \hspace{0.05\textwidth}
    \includegraphics[width=0.46\textwidth]{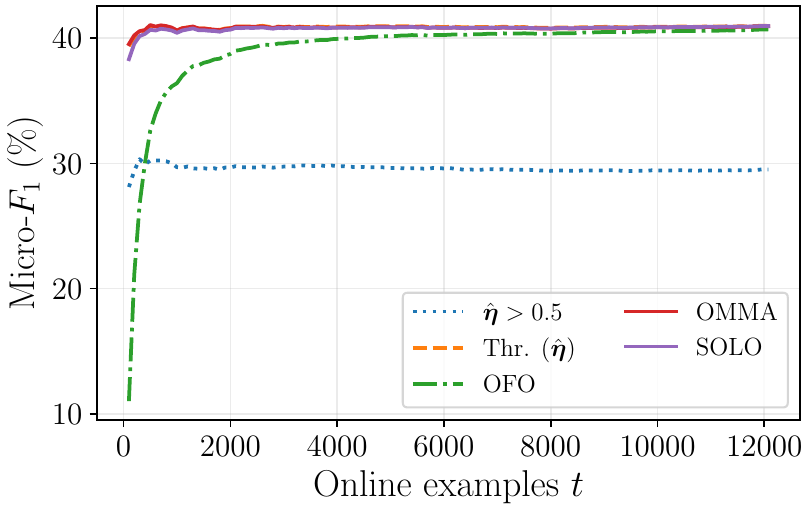} \\
    \vspace{0.5cm}
    \includegraphics[width=0.46\textwidth]{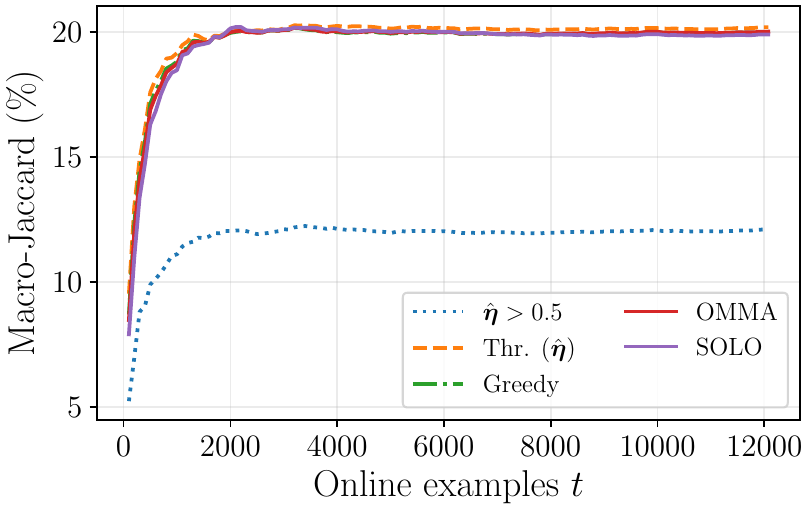}
    \hspace{0.05\textwidth}
    \includegraphics[width=0.46\textwidth]{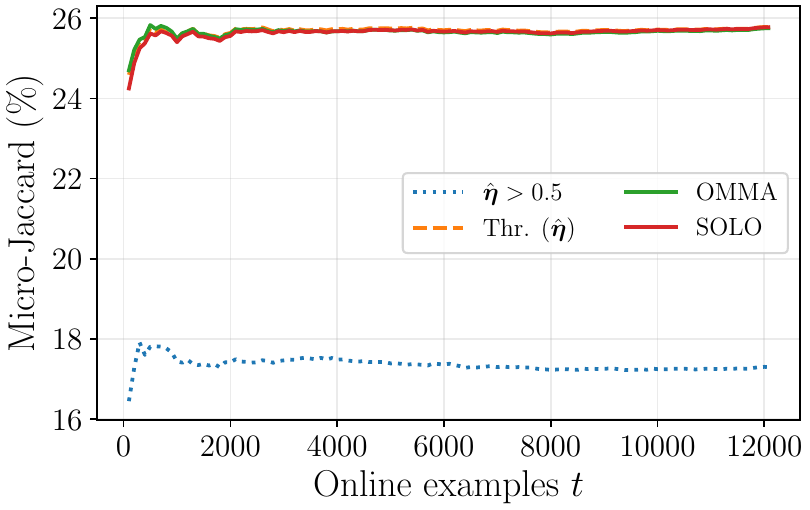} \\

    \vspace{5pt}\datasettable{RCV1X}\vspace{0.5cm}

    \includegraphics[width=0.46\textwidth]{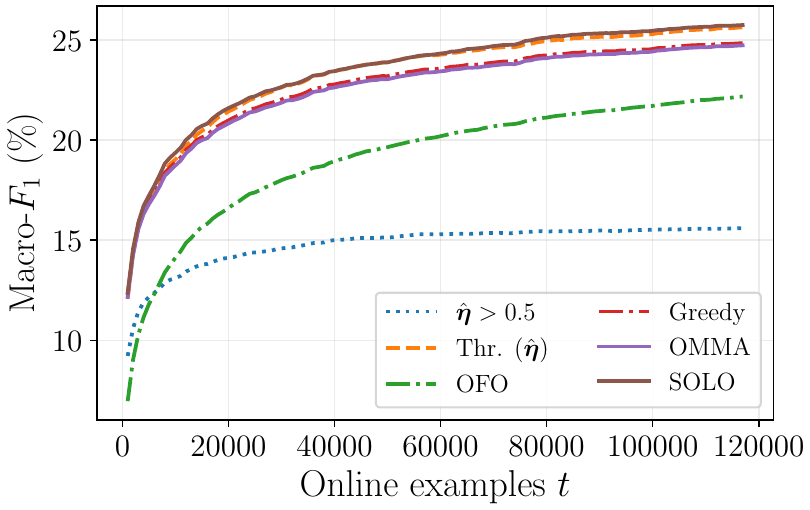}
    \hspace{0.05\textwidth}
    \includegraphics[width=0.46\textwidth]{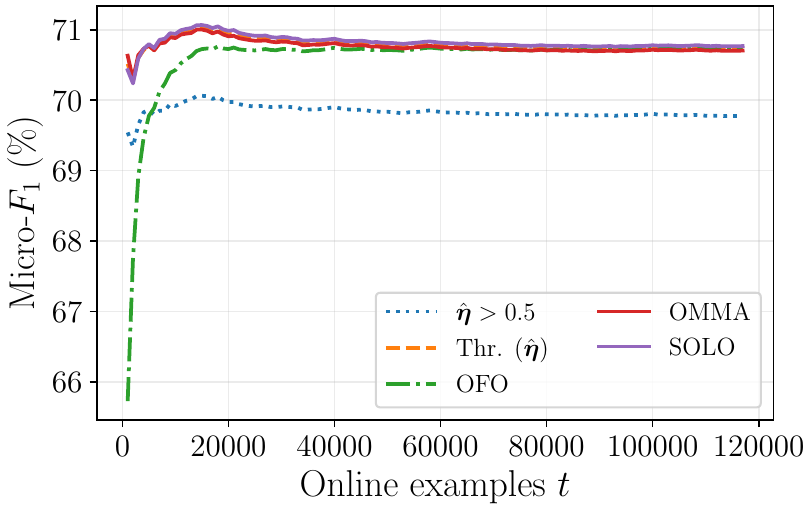} \\
    \vspace{0.5cm}
    \includegraphics[width=0.46\textwidth]{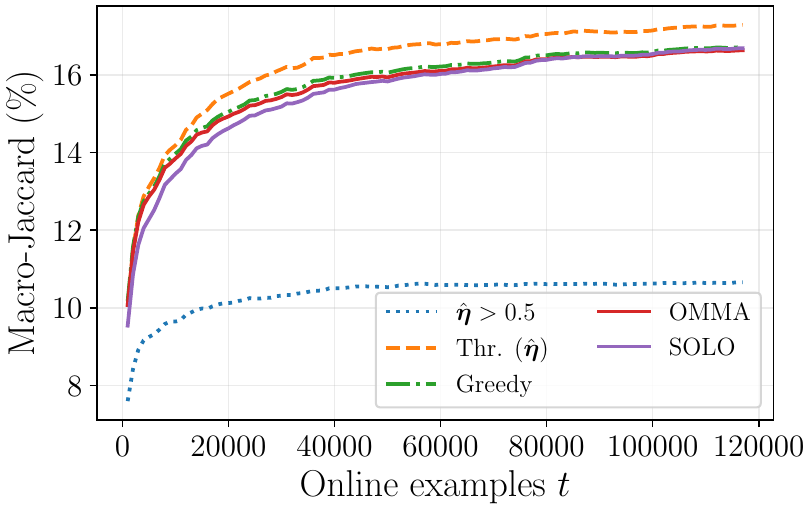}
    \hspace{0.05\textwidth}
    \includegraphics[width=0.46\textwidth]{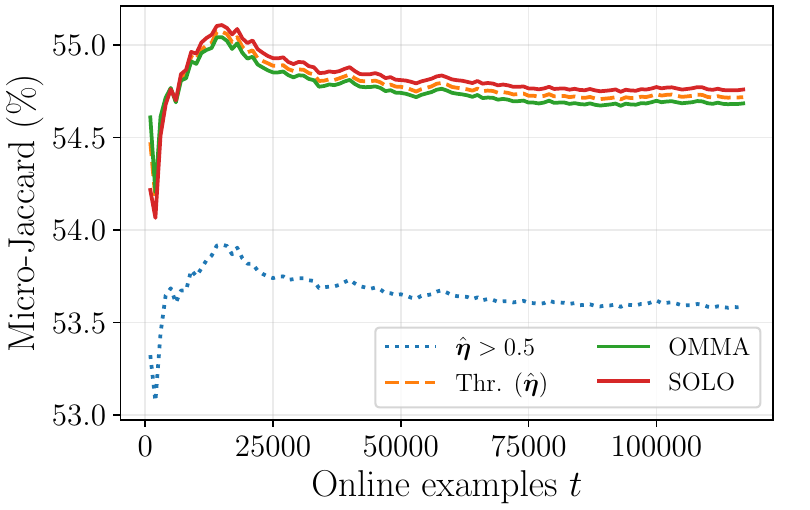} \\
\end{figure*}

\begin{figure}[!htbp]
    \centering
    \includegraphics[width=0.49\linewidth]{figures/multiclass-pooled-cal256_lr-online.pdf}
    \includegraphics[width=0.49\linewidth]{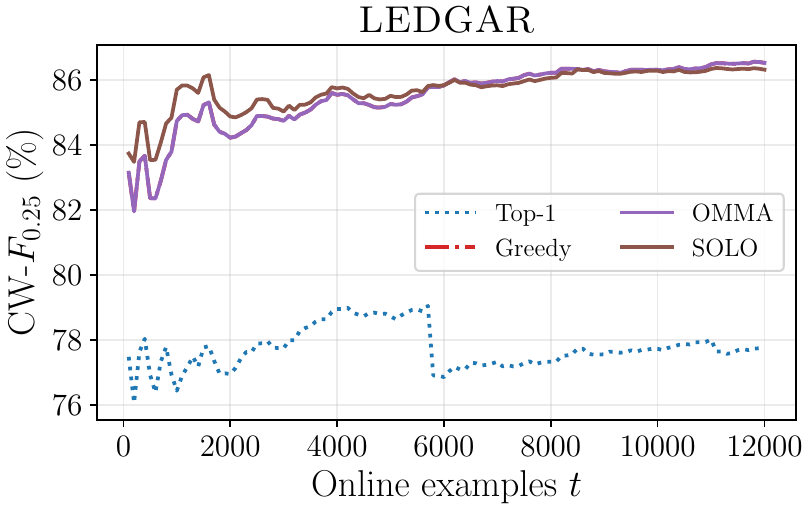}
    \caption{Incremental online $\text{CW-}F_{0.25}$ (\%) on Caltech-256 and LEDGAR, averaged over 10 runs. The first point is at $t=100$.}
    \label{fig:multiclass-pooled-online}
\end{figure}

\Cref{tab:multilabel-results-std,tab:multiclass-results-std} give the results from \cref{tab:multilabel-results,tab:multiclass-results} with standard deviations. 
\Cref{fig:all-plots,fig:all-plots-continued,fig:multiclass-pooled-online} show the incremental online performance for all multi-label and multi-class datasets and metrics.

\begin{table}[ht]
    \caption{Results for multi-label online and PU test sets (\%), reported as mean $\pm$ sample standard deviation over 10 runs.
    The best mean in each column is in \textbf{\underline{bold underlined}}, the second best in \textbf{\textit{bold italic}}.
    Ma and Mi denote macro and micro averaging; Ja. denotes the Jaccard index.
    $\star$ marks a batch baseline; $\times$ denotes an unsupported metric for that baseline.}
    \centering
    \resizebox{\ifdim\width>\linewidth\linewidth\else\width\fi}{!}{
\setlength\tabcolsep{4 pt}
\begin{tabular}{l|cccc|cccc}
\toprule
& \multicolumn{4}{c|}{Online} & \multicolumn{4}{c}{PU} \\
Method & Ma-$F_1$ & Mi-$F_1$ & Ma-Ja. & Mi-Ja. & Ma-$F_1$ & Mi-$F_1$ & Ma-Ja. & Mi-Ja. \\
\midrule
& \multicolumn{8}{c}{\datasettable{YouTube}} \\
\midrule
    $\hat \veceta \!>\!0.5$ & 22.79\,$\pm$\,0.55 & 30.97\,$\pm$\,0.47 & 15.27\,$\pm$\,0.45 & 18.32\,$\pm$\,0.33 & 22.90\,$\pm$\,0.24 & 30.86\,$\pm$\,0.84 & 15.42\,$\pm$\,0.24 & 18.25\,$\pm$\,0.59 \\
    OFO & 36.10\,$\pm$\,0.50 & 43.28\,$\pm$\,0.62 & \multicolumn{1}{c}{$\times$} & \multicolumn{1}{c|}{$\times$} & 36.35\,$\pm$\,0.26 & \textbf{\textit{43.29}}\,$\pm$\,0.14 & \multicolumn{1}{c}{$\times$} & \multicolumn{1}{c}{$\times$} \\
    Greedy & 36.38\,$\pm$\,0.37 & \multicolumn{1}{c}{$\times$} & 24.14\,$\pm$\,0.35 & \multicolumn{1}{c|}{$\times$} & 36.37\,$\pm$\,0.26 & \multicolumn{1}{c}{$\times$} & 24.20\,$\pm$\,0.22 & \multicolumn{1}{c}{$\times$} \\
    \OMMA & 36.34\,$\pm$\,0.39 & \textbf{\underline{43.44}}\,$\pm$\,0.58 & 24.12\,$\pm$\,0.37 & \textbf{\underline{27.75}}\,$\pm$\,0.47 & \textbf{\textit{36.38}}\,$\pm$\,0.24 & 43.28\,$\pm$\,0.15 & \textbf{\textit{24.21}}\,$\pm$\,0.21 & \textbf{\textit{27.62}}\,$\pm$\,0.12 \\
    \SOLO & \textbf{\underline{36.56}}\,$\pm$\,0.58 & \textbf{\textit{43.42}}\,$\pm$\,0.58 & \textbf{\underline{24.27}}\,$\pm$\,0.45 & \textbf{\textit{27.73}}\,$\pm$\,0.47 & \textbf{\underline{36.54}}\,$\pm$\,0.24 & \textbf{\underline{43.29}}\,$\pm$\,0.16 & \textbf{\underline{24.31}}\,$\pm$\,0.18 & \textbf{\underline{27.63}}\,$\pm$\,0.13 \\
    \midrule
    Thr. $(\vecy)^\star$ & \multicolumn{1}{c}{$\times$} & \multicolumn{1}{c}{$\times$} & \multicolumn{1}{c}{$\times$} & \multicolumn{1}{c|}{$\times$} & 36.01\,$\pm$\,0.34 & 43.26\,$\pm$\,0.07 & 23.94\,$\pm$\,0.25 & 27.60\,$\pm$\,0.06 \\
    Thr. $(\hat \veceta)^\star$ & \textbf{\textit{36.45}}\,$\pm$\,0.41 & 43.42\,$\pm$\,0.60 & \textbf{\textit{24.19}}\,$\pm$\,0.37 & 27.73\,$\pm$\,0.49 & \multicolumn{1}{c}{$\times$} & \multicolumn{1}{c}{$\times$} & \multicolumn{1}{c}{$\times$} & \multicolumn{1}{c}{$\times$} \\
    \midrule
& \multicolumn{8}{c}{\datasettable{Mediamill}} \\
\midrule
    $\hat \veceta \!>\!0.5$ & 4.32\,$\pm$\,0.06 & 53.64\,$\pm$\,0.31 & 3.18\,$\pm$\,0.03 & 36.65\,$\pm$\,0.29 & 4.35\,$\pm$\,0.05 & 53.65\,$\pm$\,0.22 & 3.20\,$\pm$\,0.03 & 36.66\,$\pm$\,0.21 \\
    OFO & 13.29\,$\pm$\,0.16 & 58.01\,$\pm$\,0.33 & \multicolumn{1}{c}{$\times$} & \multicolumn{1}{c|}{$\times$} & 13.77\,$\pm$\,0.28 & 57.83\,$\pm$\,0.35 & \multicolumn{1}{c}{$\times$} & \multicolumn{1}{c}{$\times$} \\
    Greedy & 13.48\,$\pm$\,0.14 & \multicolumn{1}{c}{$\times$} & 8.63\,$\pm$\,0.07 & \multicolumn{1}{c|}{$\times$} & 13.90\,$\pm$\,0.30 & \multicolumn{1}{c}{$\times$} & 8.88\,$\pm$\,0.19 & \multicolumn{1}{c}{$\times$} \\
    \OMMA & 13.48\,$\pm$\,0.15 & \textbf{\underline{58.11}}\,$\pm$\,0.30 & 8.64\,$\pm$\,0.08 & \textbf{\underline{40.95}}\,$\pm$\,0.30 & 13.87\,$\pm$\,0.30 & 57.84\,$\pm$\,0.34 & 8.86\,$\pm$\,0.18 & 40.69\,$\pm$\,0.34 \\
    \SOLO & \textbf{\textit{14.02}}\,$\pm$\,0.20 & 58.07\,$\pm$\,0.31 & \textbf{\textit{8.92}}\,$\pm$\,0.11 & 40.92\,$\pm$\,0.31 & \textbf{\textit{14.54}}\,$\pm$\,0.44 & \textbf{\textit{57.84}}\,$\pm$\,0.34 & \textbf{\textit{9.22}}\,$\pm$\,0.28 & \textbf{\textit{40.69}}\,$\pm$\,0.33 \\
    \midrule
    Thr. $(\vecy)^\star$ & \multicolumn{1}{c}{$\times$} & \multicolumn{1}{c}{$\times$} & \multicolumn{1}{c}{$\times$} & \multicolumn{1}{c|}{$\times$} & \textbf{\underline{16.16}}\,$\pm$\,0.35 & \textbf{\underline{57.85}}\,$\pm$\,0.36 & \textbf{\underline{10.14}}\,$\pm$\,0.23 & \textbf{\underline{40.70}}\,$\pm$\,0.35 \\
    Thr. $(\hat \veceta)^\star$ & \textbf{\underline{16.31}}\,$\pm$\,0.37 & \textbf{\textit{58.10}}\,$\pm$\,0.34 & \textbf{\underline{10.24}}\,$\pm$\,0.23 & \textbf{\textit{40.95}}\,$\pm$\,0.33 & \multicolumn{1}{c}{$\times$} & \multicolumn{1}{c}{$\times$} & \multicolumn{1}{c}{$\times$} & \multicolumn{1}{c}{$\times$} \\
    \midrule
& \multicolumn{8}{c}{\datasettable{Flickr}} \\
\midrule
    $\hat \veceta \!>\!0.5$ & 18.86\,$\pm$\,0.75 & 29.54\,$\pm$\,0.40 & 12.13\,$\pm$\,0.56 & 17.33\,$\pm$\,0.28 & 18.66\,$\pm$\,0.28 & 29.75\,$\pm$\,0.37 & 12.03\,$\pm$\,0.16 & 17.48\,$\pm$\,0.26 \\
    OFO & 30.31\,$\pm$\,0.53 & 40.65\,$\pm$\,0.40 & \multicolumn{1}{c}{$\times$} & \multicolumn{1}{c|}{$\times$} & \textbf{\textit{30.68}}\,$\pm$\,0.26 & \textbf{\textit{41.22}}\,$\pm$\,0.27 & \multicolumn{1}{c}{$\times$} & \multicolumn{1}{c}{$\times$} \\
    Greedy & 30.93\,$\pm$\,0.34 & \multicolumn{1}{c}{$\times$} & 19.96\,$\pm$\,0.31 & \multicolumn{1}{c|}{$\times$} & 30.67\,$\pm$\,0.31 & \multicolumn{1}{c}{$\times$} & \textbf{\textit{19.83}}\,$\pm$\,0.22 & \multicolumn{1}{c}{$\times$} \\
    \OMMA & \textbf{\textit{30.94}}\,$\pm$\,0.36 & 40.91\,$\pm$\,0.42 & \textbf{\textit{19.97}}\,$\pm$\,0.33 & 25.71\,$\pm$\,0.33 & 30.66\,$\pm$\,0.32 & 41.15\,$\pm$\,0.30 & 19.83\,$\pm$\,0.23 & 25.91\,$\pm$\,0.24 \\
    \SOLO & 30.90\,$\pm$\,0.43 & \textbf{\textit{40.94}}\,$\pm$\,0.43 & 19.96\,$\pm$\,0.37 & \textbf{\textit{25.74}}\,$\pm$\,0.34 & \textbf{\underline{30.73}}\,$\pm$\,0.34 & \textbf{\underline{41.23}}\,$\pm$\,0.31 & \textbf{\underline{19.86}}\,$\pm$\,0.26 & \textbf{\underline{25.97}}\,$\pm$\,0.25 \\
    \midrule
    Thr. $(\vecy)^\star$ & \multicolumn{1}{c}{$\times$} & \multicolumn{1}{c}{$\times$} & \multicolumn{1}{c}{$\times$} & \multicolumn{1}{c|}{$\times$} & 29.95\,$\pm$\,0.39 & 41.20\,$\pm$\,0.26 & 19.31\,$\pm$\,0.27 & \textbf{\textit{25.94}}\,$\pm$\,0.20 \\
    Thr. $(\hat \veceta)^\star$ & \textbf{\underline{31.14}}\,$\pm$\,0.50 & \textbf{\underline{40.95}}\,$\pm$\,0.36 & \textbf{\underline{20.15}}\,$\pm$\,0.44 & \textbf{\underline{25.75}}\,$\pm$\,0.29 & \multicolumn{1}{c}{$\times$} & \multicolumn{1}{c}{$\times$} & \multicolumn{1}{c}{$\times$} & \multicolumn{1}{c}{$\times$} \\
    \midrule
& \multicolumn{8}{c}{\datasettable{RCV1X}} \\
\midrule
    $\hat \veceta \!>\!0.5$ & 15.67\,$\pm$\,0.24 & 69.79\,$\pm$\,0.20 & 10.70\,$\pm$\,0.15 & 53.60\,$\pm$\,0.23 & 15.43\,$\pm$\,0.22 & 69.75\,$\pm$\,0.12 & 10.53\,$\pm$\,0.14 & 53.55\,$\pm$\,0.14 \\
    OFO & 22.21\,$\pm$\,0.26 & 70.75\,$\pm$\,0.20 & \multicolumn{1}{c}{$\times$} & \multicolumn{1}{c|}{$\times$} & 23.87\,$\pm$\,0.43 & \textbf{\textit{70.72}}\,$\pm$\,0.08 & \multicolumn{1}{c}{$\times$} & \multicolumn{1}{c}{$\times$} \\
    Greedy & 24.86\,$\pm$\,0.49 & \multicolumn{1}{c}{$\times$} & 16.69\,$\pm$\,0.33 & \multicolumn{1}{c|}{$\times$} & 25.03\,$\pm$\,0.54 & \multicolumn{1}{c}{$\times$} & \textbf{\textit{16.88}}\,$\pm$\,0.39 & \multicolumn{1}{c}{$\times$} \\
    \OMMA & 24.74\,$\pm$\,0.43 & 70.73\,$\pm$\,0.18 & 16.61\,$\pm$\,0.29 & 54.72\,$\pm$\,0.22 & 24.99\,$\pm$\,0.55 & 70.67\,$\pm$\,0.07 & 16.85\,$\pm$\,0.40 & 54.64\,$\pm$\,0.09 \\
    \SOLO & \textbf{\underline{25.77}}\,$\pm$\,0.34 & \textbf{\underline{70.79}}\,$\pm$\,0.19 & \textbf{\textit{17.21}}\,$\pm$\,0.23 & \textbf{\underline{54.79}}\,$\pm$\,0.23 & \textbf{\underline{25.41}}\,$\pm$\,0.59 & \textbf{\underline{70.72}}\,$\pm$\,0.08 & \textbf{\underline{17.07}}\,$\pm$\,0.43 & \textbf{\underline{54.70}}\,$\pm$\,0.10 \\
    \midrule
    Thr. $(\vecy)^\star$ & \multicolumn{1}{c}{$\times$} & \multicolumn{1}{c}{$\times$} & \multicolumn{1}{c}{$\times$} & \multicolumn{1}{c|}{$\times$} & \textbf{\textit{25.10}}\,$\pm$\,0.47 & 70.72\,$\pm$\,0.08 & 16.77\,$\pm$\,0.30 & \textbf{\textit{54.70}}\,$\pm$\,0.10 \\
    Thr. $(\hat \veceta)^\star$ & \textbf{\textit{25.66}}\,$\pm$\,0.23 & \textbf{\textit{70.76}}\,$\pm$\,0.18 & \textbf{\underline{17.27}}\,$\pm$\,0.14 & \textbf{\textit{54.75}}\,$\pm$\,0.22 & \multicolumn{1}{c}{$\times$} & \multicolumn{1}{c}{$\times$} & \multicolumn{1}{c}{$\times$} & \multicolumn{1}{c}{$\times$} \\
\bottomrule
\end{tabular}

}
    \label{tab:multilabel-results-std}
\end{table}

\begin{table}[!htbp]
    \caption{Results for multi-class online and PU test sets, measured by $\text{CW-}F_{0.25}$ (\%) and reported as mean $\pm$ sample standard deviation over 10 runs. The best mean in each column is in \textbf{\underline{bold underlined}}, the second best in \textbf{\textit{bold italic}}. $\star$ marks a batch baseline.}
    \label{tab:multiclass-results-std}
    \centering
    \small
    \resizebox{\ifdim\width>\linewidth\linewidth\else\width\fi}{!}{\begin{tabular}{l|rr|rr}
\toprule
 & \multicolumn{2}{|c}{\datasettable{Caltech-256}} & \multicolumn{2}{|c}{\datasettable{LEDGAR}} \\
\midrule
Method & \multicolumn{1}{|c}{Online} & \multicolumn{1}{c}{PU} & \multicolumn{1}{|c}{Online} & \multicolumn{1}{c}{PU} \\
\midrule
Top-1 & 78.34\,$\pm$\,0.75 & 80.47\,$\pm$\,0.87 & 77.72\,$\pm$\,4.61 & 79.59\,$\pm$\,3.01 \\
Greedy & 89.49\,$\pm$\,0.94 & 91.26\,$\pm$\,0.64 & \textbf{\textit{86.53}}\,$\pm$\,1.36 & \textbf{\textit{87.79}}\,$\pm$\,1.60 \\
\OMMA & 89.49\,$\pm$\,0.94 & 91.26\,$\pm$\,0.64 & \textbf{\textit{86.53}}\,$\pm$\,1.36 & \textbf{\underline{87.80}}\,$\pm$\,1.60 \\
\SOLO & \textbf{\textit{91.47}}\,$\pm$\,0.68 & \textbf{\textit{92.00}}\,$\pm$\,0.53 & 86.32\,$\pm$\,1.39 & 87.11\,$\pm$\,1.73 \\
\midrule
Batch plug-in$^\star$ & \textbf{\underline{92.27}}\,$\pm$\,0.54 & \textbf{\underline{92.34}}\,$\pm$\,0.47 & \textbf{\underline{87.48}}\,$\pm$\,1.23 & 87.63\,$\pm$\,1.42 \\
\bottomrule
\end{tabular}
}
\end{table}

\clearpage

\section{Sensitivity experiments}
\label{app:sensitivity}
\label{app:multiclass-pooled-sensitivity}

We vary the confusion-matrix regularization, the step-size schedule, the initial root, and the CPE-training fraction, holding the other settings fixed. 
The protocol and reference configurations are given in \cref{app:experiments}. 
Results are averaged over 5 matched repetitions on YouTube, Flickr, Caltech-256, and the LEDGAR datasets.

\subsection{Confusion-matrix stabilization}
\label{app:sensitivity-stabilization}

\Cref{tab:multilabel-sensitivity-stabilization,tab:multiclass-sensitivity-stabilization} report results for regularization values $\rho$ ranging from $10^{-9}/t$ to $10/t$. The regularization magnitude has a substantial effect on OFO, Greedy, and OMMA. YouTube and Flickr contain rare labels for which the corresponding binary classification problems are highly imbalanced, and moderate regularization prevents nearly empty early confusion matrices from producing unstable operating points on macro metrics. 
Micro metrics and multi-class experiments are considerably less sensitive because the corresponding confusion statistics are pooled across labels.
By contrast, \SOLO is essentially invariant over the entire tested range: its results change by at most 0.01 percentage points. This robustness is consistent with the structural difference between the methods. OFO, Greedy, and OMMA use confusion-matrix statistics directly as their decision state, whereas SOLO maintains only the scalar root estimate.

\begin{table}[p]
\centering
\footnotesize
\setlength{\tabcolsep}{2pt}

\caption{Effect of confusion-matrix stabilization on YouTube and Flickr: online and PU utilities (\%), reported as mean $\pm$ sample standard deviation over 5 runs. The best mean is in \textbf{\underline{bold underlined}}, the second best in \textbf{\textit{bold italic}} within each method, dataset, and column. Ma and Mi denote macro and micro averaging; Ja. denotes the Jaccard index. $\times$ denotes an unsupported metric.}
\label{tab:multilabel-sensitivity-stabilization}
\resizebox{\ifdim\width>\linewidth\linewidth\else\width\fi}{!}{%
\begin{tabular}{ll|cccc|cccc}
\toprule
 &  & \multicolumn{4}{c|}{Online} & \multicolumn{4}{c}{PU} \\
Method & $\rho$ & Ma-$F_1$ & Mi-$F_1$ & Ma-Ja. & Mi-Ja. & Ma-$F_1$ & Mi-$F_1$ & Ma-Ja. & Mi-Ja. \\
\midrule
 &  & \multicolumn{8}{c}{\datasettable{YouTube}} \\
\midrule
\multirow[c]{6}{*}{OFO} & $10^{-9}/t$ & 32.29\,$\pm$\,0.95 & 43.16\,$\pm$\,0.58 & \multicolumn{1}{c}{$\times$} & \multicolumn{1}{c|}{$\times$} & 35.59\,$\pm$\,0.42 & 43.28\,$\pm$\,0.15 & \multicolumn{1}{c}{$\times$} & \multicolumn{1}{c}{$\times$} \\
 & $10^{-6}/t$ & 32.29\,$\pm$\,0.95 & 43.15\,$\pm$\,0.58 & \multicolumn{1}{c}{$\times$} & \multicolumn{1}{c|}{$\times$} & 35.59\,$\pm$\,0.42 & 43.28\,$\pm$\,0.15 & \multicolumn{1}{c}{$\times$} & \multicolumn{1}{c}{$\times$} \\
 & $0.001/t$ & 32.47\,$\pm$\,0.93 & \textbf{\textit{43.44}}\,$\pm$\,0.58 & \multicolumn{1}{c}{$\times$} & \multicolumn{1}{c|}{$\times$} & 35.61\,$\pm$\,0.42 & \textbf{\textit{43.30}}\,$\pm$\,0.16 & \multicolumn{1}{c}{$\times$} & \multicolumn{1}{c}{$\times$} \\
 & $0.1/t$ & \textbf{\textit{35.29}}\,$\pm$\,0.64 & \textbf{\underline{43.45}}\,$\pm$\,0.62 & \multicolumn{1}{c}{$\times$} & \multicolumn{1}{c|}{$\times$} & 36.14\,$\pm$\,0.37 & \textbf{\underline{43.30}}\,$\pm$\,0.15 & \multicolumn{1}{c}{$\times$} & \multicolumn{1}{c}{$\times$} \\
 & $1/t$ & \textbf{\underline{36.17}}\,$\pm$\,0.51 & 43.35\,$\pm$\,0.56 & \multicolumn{1}{c}{$\times$} & \multicolumn{1}{c|}{$\times$} & \textbf{\underline{36.37}}\,$\pm$\,0.24 & 43.30\,$\pm$\,0.14 & \multicolumn{1}{c}{$\times$} & \multicolumn{1}{c}{$\times$} \\
 & $10/t$ & 33.63\,$\pm$\,0.53 & 41.63\,$\pm$\,0.40 & \multicolumn{1}{c}{$\times$} & \multicolumn{1}{c|}{$\times$} & \textbf{\textit{36.35}}\,$\pm$\,0.17 & 43.19\,$\pm$\,0.21 & \multicolumn{1}{c}{$\times$} & \multicolumn{1}{c}{$\times$} \\
\midrule
\multirow[c]{6}{*}{Greedy} & $10^{-9}/t$ & 31.85\,$\pm$\,0.80 & \multicolumn{1}{c}{$\times$} & 20.46\,$\pm$\,0.69 & \multicolumn{1}{c|}{$\times$} & 35.72\,$\pm$\,0.34 & \multicolumn{1}{c}{$\times$} & 23.72\,$\pm$\,0.18 & \multicolumn{1}{c}{$\times$} \\
 & $10^{-6}/t$ & 31.90\,$\pm$\,0.82 & \multicolumn{1}{c}{$\times$} & 20.50\,$\pm$\,0.70 & \multicolumn{1}{c|}{$\times$} & 35.72\,$\pm$\,0.35 & \multicolumn{1}{c}{$\times$} & 23.72\,$\pm$\,0.19 & \multicolumn{1}{c}{$\times$} \\
 & $0.001/t$ & 32.66\,$\pm$\,0.90 & \multicolumn{1}{c}{$\times$} & 21.18\,$\pm$\,0.73 & \multicolumn{1}{c|}{$\times$} & 35.78\,$\pm$\,0.47 & \multicolumn{1}{c}{$\times$} & 23.79\,$\pm$\,0.29 & \multicolumn{1}{c}{$\times$} \\
 & $0.1/t$ & 35.47\,$\pm$\,0.68 & \multicolumn{1}{c}{$\times$} & 23.51\,$\pm$\,0.49 & \multicolumn{1}{c|}{$\times$} & 36.13\,$\pm$\,0.27 & \multicolumn{1}{c}{$\times$} & 24.05\,$\pm$\,0.19 & \multicolumn{1}{c}{$\times$} \\
 & $1/t$ & \textbf{\underline{36.29}}\,$\pm$\,0.33 & \multicolumn{1}{c}{$\times$} & \textbf{\underline{24.08}}\,$\pm$\,0.30 & \multicolumn{1}{c|}{$\times$} & \textbf{\textit{36.35}}\,$\pm$\,0.28 & \multicolumn{1}{c}{$\times$} & \textbf{\textit{24.19}}\,$\pm$\,0.24 & \multicolumn{1}{c}{$\times$} \\
 & $10/t$ & \textbf{\textit{36.18}}\,$\pm$\,0.39 & \multicolumn{1}{c}{$\times$} & \textbf{\textit{24.04}}\,$\pm$\,0.34 & \multicolumn{1}{c|}{$\times$} & \textbf{\underline{36.48}}\,$\pm$\,0.33 & \multicolumn{1}{c}{$\times$} & \textbf{\underline{24.27}}\,$\pm$\,0.28 & \multicolumn{1}{c}{$\times$} \\
\midrule
\multirow[c]{6}{*}{\OMMA} & $10^{-9}/t$ & 32.89\,$\pm$\,0.87 & 43.02\,$\pm$\,0.39 & 21.39\,$\pm$\,0.74 & 27.41\,$\pm$\,0.32 & 35.83\,$\pm$\,0.46 & \textbf{\textit{43.31}}\,$\pm$\,0.12 & 23.83\,$\pm$\,0.28 & \textbf{\textit{27.64}}\,$\pm$\,0.10 \\
 & $10^{-6}/t$ & 33.21\,$\pm$\,1.16 & 43.21\,$\pm$\,0.50 & 21.71\,$\pm$\,0.95 & 27.56\,$\pm$\,0.40 & 35.84\,$\pm$\,0.38 & 43.30\,$\pm$\,0.15 & 23.83\,$\pm$\,0.22 & 27.63\,$\pm$\,0.12 \\
 & $0.001/t$ & 33.31\,$\pm$\,1.18 & 43.45\,$\pm$\,0.60 & 21.79\,$\pm$\,0.97 & 27.75\,$\pm$\,0.49 & 35.84\,$\pm$\,0.37 & 43.30\,$\pm$\,0.16 & 23.83\,$\pm$\,0.21 & 27.63\,$\pm$\,0.13 \\
 & $0.1/t$ & 35.51\,$\pm$\,0.67 & \textbf{\textit{43.46}}\,$\pm$\,0.62 & 23.53\,$\pm$\,0.51 & \textbf{\textit{27.76}}\,$\pm$\,0.51 & 36.16\,$\pm$\,0.26 & 43.30\,$\pm$\,0.14 & 24.06\,$\pm$\,0.20 & 27.63\,$\pm$\,0.12 \\
 & $1/t$ & \textbf{\underline{36.33}}\,$\pm$\,0.37 & \textbf{\underline{43.46}}\,$\pm$\,0.62 & \textbf{\underline{24.11}}\,$\pm$\,0.33 & \textbf{\underline{27.76}}\,$\pm$\,0.51 & \textbf{\textit{36.34}}\,$\pm$\,0.26 & 43.29\,$\pm$\,0.16 & \textbf{\textit{24.18}}\,$\pm$\,0.21 & 27.63\,$\pm$\,0.13 \\
 & $10/t$ & \textbf{\textit{36.19}}\,$\pm$\,0.38 & 43.42\,$\pm$\,0.53 & \textbf{\textit{24.05}}\,$\pm$\,0.33 & 27.73\,$\pm$\,0.43 & \textbf{\underline{36.48}}\,$\pm$\,0.33 & \textbf{\underline{43.32}}\,$\pm$\,0.12 & \textbf{\underline{24.27}}\,$\pm$\,0.28 & \textbf{\underline{27.65}}\,$\pm$\,0.09 \\
\midrule
\multirow[c]{6}{*}{\SOLO} & $10^{-9}/t$ & \textbf{\textit{36.49}}\,$\pm$\,0.41 & \textbf{\underline{43.43}}\,$\pm$\,0.54 & 24.20\,$\pm$\,0.31 & \textbf{\underline{27.76}}\,$\pm$\,0.48 & \textbf{\textit{36.42}}\,$\pm$\,0.31 & \textbf{\underline{43.27}}\,$\pm$\,0.16 & \textbf{\textit{24.24}}\,$\pm$\,0.30 & \textbf{\underline{27.62}}\,$\pm$\,0.13 \\
 & $10^{-6}/t$ & \textbf{\textit{36.49}}\,$\pm$\,0.41 & \textbf{\underline{43.43}}\,$\pm$\,0.54 & 24.20\,$\pm$\,0.31 & \textbf{\underline{27.76}}\,$\pm$\,0.48 & \textbf{\textit{36.42}}\,$\pm$\,0.31 & \textbf{\underline{43.27}}\,$\pm$\,0.16 & \textbf{\textit{24.24}}\,$\pm$\,0.30 & \textbf{\underline{27.62}}\,$\pm$\,0.13 \\
 & $0.001/t$ & \textbf{\underline{36.50}}\,$\pm$\,0.40 & \textbf{\underline{43.43}}\,$\pm$\,0.54 & 24.20\,$\pm$\,0.31 & \textbf{\underline{27.76}}\,$\pm$\,0.48 & \textbf{\underline{36.42}}\,$\pm$\,0.30 & \textbf{\underline{43.27}}\,$\pm$\,0.16 & 24.24\,$\pm$\,0.30 & \textbf{\underline{27.62}}\,$\pm$\,0.13 \\
 & $0.1/t$ & 36.48\,$\pm$\,0.41 & \textbf{\underline{43.43}}\,$\pm$\,0.54 & \textbf{\textit{24.20}}\,$\pm$\,0.31 & \textbf{\underline{27.76}}\,$\pm$\,0.48 & 36.42\,$\pm$\,0.30 & \textbf{\underline{43.27}}\,$\pm$\,0.16 & \textbf{\underline{24.24}}\,$\pm$\,0.29 & \textbf{\underline{27.62}}\,$\pm$\,0.13 \\
 & $1/t$ & 36.45\,$\pm$\,0.36 & \textbf{\underline{43.43}}\,$\pm$\,0.54 & 24.19\,$\pm$\,0.30 & \textbf{\underline{27.76}}\,$\pm$\,0.48 & 36.39\,$\pm$\,0.30 & \textbf{\underline{43.27}}\,$\pm$\,0.16 & 24.23\,$\pm$\,0.30 & \textbf{\underline{27.62}}\,$\pm$\,0.13 \\
 & $10/t$ & 36.44\,$\pm$\,0.47 & \textbf{\underline{43.43}}\,$\pm$\,0.54 & \textbf{\underline{24.23}}\,$\pm$\,0.25 & \textbf{\underline{27.76}}\,$\pm$\,0.48 & 36.36\,$\pm$\,0.33 & \textbf{\underline{43.27}}\,$\pm$\,0.16 & 24.19\,$\pm$\,0.29 & \textbf{\underline{27.62}}\,$\pm$\,0.13 \\
\midrule
 &  & \multicolumn{8}{c}{\datasettable{Flickr}} \\
\midrule
\multirow[c]{6}{*}{OFO} & $10^{-9}/t$ & 18.85\,$\pm$\,0.62 & 40.68\,$\pm$\,0.40 & \multicolumn{1}{c}{$\times$} & \multicolumn{1}{c|}{$\times$} & 26.62\,$\pm$\,0.32 & 41.21\,$\pm$\,0.32 & \multicolumn{1}{c}{$\times$} & \multicolumn{1}{c}{$\times$} \\
 & $10^{-6}/t$ & 18.85\,$\pm$\,0.62 & 40.68\,$\pm$\,0.40 & \multicolumn{1}{c}{$\times$} & \multicolumn{1}{c|}{$\times$} & 26.62\,$\pm$\,0.32 & 41.21\,$\pm$\,0.32 & \multicolumn{1}{c}{$\times$} & \multicolumn{1}{c}{$\times$} \\
 & $0.001/t$ & 19.07\,$\pm$\,0.67 & \textbf{\underline{40.93}}\,$\pm$\,0.42 & \multicolumn{1}{c}{$\times$} & \multicolumn{1}{c|}{$\times$} & 26.63\,$\pm$\,0.36 & 41.22\,$\pm$\,0.31 & \multicolumn{1}{c}{$\times$} & \multicolumn{1}{c}{$\times$} \\
 & $0.1/t$ & \textbf{\textit{28.37}}\,$\pm$\,0.62 & \textbf{\textit{40.90}}\,$\pm$\,0.42 & \multicolumn{1}{c}{$\times$} & \multicolumn{1}{c|}{$\times$} & \textbf{\textit{29.53}}\,$\pm$\,0.44 & \textbf{\underline{41.23}}\,$\pm$\,0.30 & \multicolumn{1}{c}{$\times$} & \multicolumn{1}{c}{$\times$} \\
 & $1/t$ & \textbf{\underline{30.22}}\,$\pm$\,0.64 & 40.55\,$\pm$\,0.40 & \multicolumn{1}{c}{$\times$} & \multicolumn{1}{c|}{$\times$} & \textbf{\underline{30.65}}\,$\pm$\,0.23 & \textbf{\textit{41.22}}\,$\pm$\,0.29 & \multicolumn{1}{c}{$\times$} & \multicolumn{1}{c}{$\times$} \\
 & $10/t$ & 22.54\,$\pm$\,0.94 & 37.01\,$\pm$\,0.41 & \multicolumn{1}{c}{$\times$} & \multicolumn{1}{c|}{$\times$} & 27.74\,$\pm$\,0.21 & 40.84\,$\pm$\,0.32 & \multicolumn{1}{c}{$\times$} & \multicolumn{1}{c}{$\times$} \\
\midrule
\multirow[c]{6}{*}{Greedy} & $10^{-9}/t$ & 19.27\,$\pm$\,0.30 & \multicolumn{1}{c}{$\times$} & 11.83\,$\pm$\,0.22 & \multicolumn{1}{c|}{$\times$} & 26.94\,$\pm$\,0.19 & \multicolumn{1}{c}{$\times$} & 17.24\,$\pm$\,0.17 & \multicolumn{1}{c}{$\times$} \\
 & $10^{-6}/t$ & 19.40\,$\pm$\,0.31 & \multicolumn{1}{c}{$\times$} & 11.93\,$\pm$\,0.22 & \multicolumn{1}{c|}{$\times$} & 26.97\,$\pm$\,0.20 & \multicolumn{1}{c}{$\times$} & 17.26\,$\pm$\,0.18 & \multicolumn{1}{c}{$\times$} \\
 & $0.001/t$ & 21.07\,$\pm$\,0.81 & \multicolumn{1}{c}{$\times$} & 13.16\,$\pm$\,0.53 & \multicolumn{1}{c|}{$\times$} & 27.41\,$\pm$\,0.33 & \multicolumn{1}{c}{$\times$} & 17.58\,$\pm$\,0.24 & \multicolumn{1}{c}{$\times$} \\
 & $0.1/t$ & 29.03\,$\pm$\,0.53 & \multicolumn{1}{c}{$\times$} & 18.73\,$\pm$\,0.43 & \multicolumn{1}{c|}{$\times$} & 29.69\,$\pm$\,0.25 & \multicolumn{1}{c}{$\times$} & 19.19\,$\pm$\,0.18 & \multicolumn{1}{c}{$\times$} \\
 & $1/t$ & \textbf{\underline{30.86}}\,$\pm$\,0.44 & \multicolumn{1}{c}{$\times$} & \textbf{\underline{19.92}}\,$\pm$\,0.38 & \multicolumn{1}{c|}{$\times$} & \textbf{\underline{30.69}}\,$\pm$\,0.27 & \multicolumn{1}{c}{$\times$} & \textbf{\underline{19.85}}\,$\pm$\,0.21 & \multicolumn{1}{c}{$\times$} \\
 & $10/t$ & \textbf{\textit{29.83}}\,$\pm$\,0.54 & \multicolumn{1}{c}{$\times$} & \textbf{\textit{19.37}}\,$\pm$\,0.43 & \multicolumn{1}{c|}{$\times$} & \textbf{\textit{30.36}}\,$\pm$\,0.25 & \multicolumn{1}{c}{$\times$} & \textbf{\textit{19.71}}\,$\pm$\,0.20 & \multicolumn{1}{c}{$\times$} \\
\midrule
\multirow[c]{6}{*}{\OMMA} & $10^{-9}/t$ & 20.64\,$\pm$\,0.44 & 40.59\,$\pm$\,0.61 & 12.88\,$\pm$\,0.33 & 25.46\,$\pm$\,0.48 & 27.32\,$\pm$\,0.20 & 41.17\,$\pm$\,0.30 & 17.51\,$\pm$\,0.17 & 25.92\,$\pm$\,0.24 \\
 & $10^{-6}/t$ & 21.92\,$\pm$\,0.85 & 40.59\,$\pm$\,0.61 & 13.90\,$\pm$\,0.66 & 25.46\,$\pm$\,0.48 & 27.40\,$\pm$\,0.38 & 41.17\,$\pm$\,0.30 & 17.63\,$\pm$\,0.27 & 25.92\,$\pm$\,0.24 \\
 & $0.001/t$ & 22.10\,$\pm$\,0.90 & 40.85\,$\pm$\,0.42 & 14.03\,$\pm$\,0.69 & 25.67\,$\pm$\,0.33 & 27.40\,$\pm$\,0.41 & \textbf{\textit{41.18}}\,$\pm$\,0.31 & 17.63\,$\pm$\,0.29 & \textbf{\textit{25.93}}\,$\pm$\,0.24 \\
 & $0.1/t$ & 29.02\,$\pm$\,0.47 & \textbf{\underline{40.90}}\,$\pm$\,0.44 & 18.73\,$\pm$\,0.40 & \textbf{\underline{25.71}}\,$\pm$\,0.35 & 29.70\,$\pm$\,0.29 & 41.17\,$\pm$\,0.30 & 19.20\,$\pm$\,0.21 & 25.92\,$\pm$\,0.24 \\
 & $1/t$ & \textbf{\underline{30.89}}\,$\pm$\,0.45 & \textbf{\textit{40.88}}\,$\pm$\,0.42 & \textbf{\underline{19.94}}\,$\pm$\,0.39 & \textbf{\textit{25.69}}\,$\pm$\,0.33 & \textbf{\underline{30.69}}\,$\pm$\,0.26 & 41.16\,$\pm$\,0.30 & \textbf{\underline{19.85}}\,$\pm$\,0.19 & 25.91\,$\pm$\,0.24 \\
 & $10/t$ & \textbf{\textit{29.82}}\,$\pm$\,0.52 & 40.86\,$\pm$\,0.42 & \textbf{\textit{19.37}}\,$\pm$\,0.41 & 25.67\,$\pm$\,0.33 & \textbf{\textit{30.36}}\,$\pm$\,0.26 & \textbf{\underline{41.18}}\,$\pm$\,0.26 & \textbf{\textit{19.71}}\,$\pm$\,0.21 & \textbf{\underline{25.93}}\,$\pm$\,0.21 \\
\midrule
\multirow[c]{6}{*}{\SOLO} & $10^{-9}/t$ & 30.86\,$\pm$\,0.42 & \textbf{\underline{40.92}}\,$\pm$\,0.42 & 19.60\,$\pm$\,0.51 & \textbf{\underline{25.74}}\,$\pm$\,0.33 & 30.71\,$\pm$\,0.20 & \textbf{\underline{41.21}}\,$\pm$\,0.32 & 19.79\,$\pm$\,0.19 & \textbf{\underline{25.96}}\,$\pm$\,0.25 \\
 & $10^{-6}/t$ & 30.86\,$\pm$\,0.42 & \textbf{\underline{40.92}}\,$\pm$\,0.42 & 19.60\,$\pm$\,0.51 & \textbf{\underline{25.74}}\,$\pm$\,0.33 & 30.71\,$\pm$\,0.20 & \textbf{\underline{41.21}}\,$\pm$\,0.32 & 19.79\,$\pm$\,0.19 & \textbf{\underline{25.96}}\,$\pm$\,0.25 \\
 & $0.001/t$ & 30.86\,$\pm$\,0.42 & \textbf{\underline{40.92}}\,$\pm$\,0.42 & 19.60\,$\pm$\,0.51 & \textbf{\underline{25.74}}\,$\pm$\,0.33 & \textbf{\underline{30.71}}\,$\pm$\,0.20 & \textbf{\underline{41.21}}\,$\pm$\,0.32 & 19.79\,$\pm$\,0.19 & \textbf{\underline{25.96}}\,$\pm$\,0.25 \\
 & $0.1/t$ & 30.86\,$\pm$\,0.42 & \textbf{\underline{40.92}}\,$\pm$\,0.42 & 19.59\,$\pm$\,0.51 & \textbf{\underline{25.74}}\,$\pm$\,0.33 & 30.71\,$\pm$\,0.21 & \textbf{\underline{41.21}}\,$\pm$\,0.32 & 19.80\,$\pm$\,0.18 & \textbf{\underline{25.96}}\,$\pm$\,0.25 \\
 & $1/t$ & \textbf{\textit{30.87}}\,$\pm$\,0.41 & \textbf{\underline{40.92}}\,$\pm$\,0.42 & \textbf{\textit{19.60}}\,$\pm$\,0.51 & \textbf{\underline{25.74}}\,$\pm$\,0.33 & 30.70\,$\pm$\,0.21 & \textbf{\underline{41.21}}\,$\pm$\,0.32 & \textbf{\textit{19.80}}\,$\pm$\,0.16 & \textbf{\underline{25.96}}\,$\pm$\,0.25 \\
 & $10/t$ & \textbf{\underline{30.87}}\,$\pm$\,0.46 & \textbf{\underline{40.92}}\,$\pm$\,0.42 & \textbf{\underline{19.63}}\,$\pm$\,0.52 & \textbf{\underline{25.74}}\,$\pm$\,0.33 & \textbf{\textit{30.71}}\,$\pm$\,0.24 & \textbf{\underline{41.21}}\,$\pm$\,0.32 & \textbf{\underline{19.83}}\,$\pm$\,0.17 & \textbf{\underline{25.96}}\,$\pm$\,0.25 \\
\bottomrule
\end{tabular}%
}
\end{table}

\begin{table}[!htbp]
\centering
\small
\setlength{\tabcolsep}{4pt}
\caption{Effect of confusion-matrix stabilization on Caltech-256 and LEDGAR: online and PU $\text{CW-}F_{0.25}$ (\%), reported as mean $\pm$ sample standard deviation over 5 runs. The best mean is in \textbf{\underline{bold underlined}}, the second best in \textbf{\textit{bold italic}} within each method and column. $\dagger$ marks the unsmoothed \OMMA diagnostic with an undefined initial gradient.}
\label{tab:multiclass-sensitivity-stabilization}
\resizebox{\ifdim\width>\linewidth\linewidth\else\width\fi}{!}{%
\begin{tabular}{ll|rr|rr}
\toprule
 &  & \multicolumn{2}{|c}{\datasettable{Caltech-256}} & \multicolumn{2}{|c}{\datasettable{LEDGAR}} \\
\midrule
Method & $\rho$ & \multicolumn{1}{|c}{Online} & \multicolumn{1}{c}{PU} & \multicolumn{1}{|c}{Online} & \multicolumn{1}{c}{PU} \\
\midrule
\multirow[c]{7}{*}{Greedy} & $10^{-9}/t$ & \textbf{\underline{91.52}}\,$\pm$\,0.79 & \textbf{\textit{92.08}}\,$\pm$\,0.65 & \textbf{\textit{87.51}}\,$\pm$\,1.23 & 88.07\,$\pm$\,1.58 \\
 & $10^{-6}/t$ & \textbf{\underline{91.52}}\,$\pm$\,0.79 & \textbf{\textit{92.08}}\,$\pm$\,0.65 & \textbf{\textit{87.51}}\,$\pm$\,1.23 & 88.07\,$\pm$\,1.58 \\
 & $0.001/t$ & \textbf{\textit{91.51}}\,$\pm$\,0.78 & \textbf{\underline{92.08}}\,$\pm$\,0.65 & \textbf{\underline{87.52}}\,$\pm$\,1.23 & 88.07\,$\pm$\,1.58 \\
 & $0.1/t$ & 91.24\,$\pm$\,0.81 & 92.06\,$\pm$\,0.70 & 87.36\,$\pm$\,1.27 & \textbf{\textit{88.07}}\,$\pm$\,1.68 \\
 & $1/t$ & 89.68\,$\pm$\,1.13 & 91.45\,$\pm$\,0.79 & 87.05\,$\pm$\,0.91 & \textbf{\underline{88.27}}\,$\pm$\,1.47 \\
 & $10/t$ & 86.40\,$\pm$\,1.21 & 88.69\,$\pm$\,1.27 & 84.57\,$\pm$\,1.65 & 85.45\,$\pm$\,2.92 \\
\midrule
\multirow[c]{7}{*}{\OMMA} & $10^{-9}/t$ & \textbf{\textit{91.51}}\,$\pm$\,0.79 & \textbf{\textit{92.08}}\,$\pm$\,0.65 & 86.79\,$\pm$\,2.28 & 88.05\,$\pm$\,1.59 \\
 & $10^{-6}/t$ & \textbf{\textit{91.51}}\,$\pm$\,0.79 & \textbf{\textit{92.08}}\,$\pm$\,0.65 & \textbf{\underline{87.37}}\,$\pm$\,1.10 & 88.06\,$\pm$\,1.60 \\
 & $0.001/t$ & \textbf{\underline{91.52}}\,$\pm$\,0.79 & \textbf{\textit{92.08}}\,$\pm$\,0.65 & 87.35\,$\pm$\,1.06 & 88.05\,$\pm$\,1.61 \\
 & $0.1/t$ & 91.24\,$\pm$\,0.81 & 92.07\,$\pm$\,0.70 & \textbf{\textit{87.36}}\,$\pm$\,1.27 & 88.07\,$\pm$\,1.68 \\
 & $1/t$ & 89.68\,$\pm$\,1.13 & 91.45\,$\pm$\,0.79 & 87.05\,$\pm$\,0.91 & \textbf{\textit{88.27}}\,$\pm$\,1.47 \\
 & $10/t$ & 86.40\,$\pm$\,1.21 & 88.69\,$\pm$\,1.27 & 84.57\,$\pm$\,1.65 & 85.45\,$\pm$\,2.92 \\
\midrule
\multirow[c]{7}{*}{\SOLO} & $10^{-9}/t$ & \textbf{\underline{91.44}}\,$\pm$\,0.82 & \textbf{\underline{92.09}}\,$\pm$\,0.65 & \textbf{\underline{86.79}}\,$\pm$\,0.62 & \textbf{\underline{87.08}}\,$\pm$\,1.50 \\
 & $10^{-6}/t$ & \textbf{\underline{91.44}}\,$\pm$\,0.82 & \textbf{\underline{92.09}}\,$\pm$\,0.65 & \textbf{\underline{86.79}}\,$\pm$\,0.62 & \textbf{\underline{87.08}}\,$\pm$\,1.50 \\
 & $0.001/t$ & \textbf{\underline{91.44}}\,$\pm$\,0.82 & \textbf{\underline{92.09}}\,$\pm$\,0.65 & \textbf{\underline{86.79}}\,$\pm$\,0.62 & \textbf{\underline{87.08}}\,$\pm$\,1.50 \\
 & $0.1/t$ & \textbf{\underline{91.44}}\,$\pm$\,0.82 & \textbf{\underline{92.09}}\,$\pm$\,0.65 & \textbf{\underline{86.79}}\,$\pm$\,0.62 & \textbf{\underline{87.08}}\,$\pm$\,1.50 \\
 & $1/t$ & \textbf{\underline{91.44}}\,$\pm$\,0.82 & \textbf{\underline{92.09}}\,$\pm$\,0.65 & \textbf{\underline{86.79}}\,$\pm$\,0.62 & \textbf{\underline{87.08}}\,$\pm$\,1.50 \\
 & $10/t$ & \textbf{\underline{91.44}}\,$\pm$\,0.82 & \textbf{\underline{92.09}}\,$\pm$\,0.65 & \textbf{\underline{86.79}}\,$\pm$\,0.62 & \textbf{\underline{87.08}}\,$\pm$\,1.50 \\
\bottomrule
\end{tabular}%
}
\end{table}

\subsection{Step-size schedule and root initialization}
\label{app:sensitivity-steps}

\Cref{tab:multilabel-sensitivity-solo,tab:multiclass-sensitivity-solo} report results obtained by varying the coefficient $\alpha_0$ and exponent $\alpha_e$ in $\alpha_t=\alpha_0/(t+1)^{\alpha_e}$. We also vary $\lambda_0\in\{0,0.25,0.5,0.75,1\}$. Each sweep changes one parameter from the reference configuration. The results mostly show that the reference schedule and root selection are competitive across metrics, although nearby choices can improve individual scores. However, unsurprisingly, more suitable schedules and initial roots can be found depending on the dataset.

\begin{table}[p]
\centering
\footnotesize
\setlength{\tabcolsep}{2pt}

\caption{Effect of \SOLO step size and root initialization on YouTube and Flickr: online and PU utilities (\%), reported as mean $\pm$ sample standard deviation over 5 runs. The best mean is in \textbf{\underline{bold underlined}}, the second best in \textbf{\textit{bold italic}} within each parameter block, dataset, and column. Ma and Mi denote macro and micro averaging; Ja. denotes the Jaccard index.}
\label{tab:multilabel-sensitivity-solo}
\resizebox{\ifdim\width>\linewidth\linewidth\else\width\fi}{!}{%
\begin{tabular}{l|cccc|cccc}
\toprule
 & \multicolumn{4}{c|}{Online} & \multicolumn{4}{c}{PU} \\
Parameter & Ma-$F_1$ & Mi-$F_1$ & Ma-Ja. & Mi-Ja. & Ma-$F_1$ & Mi-$F_1$ & Ma-Ja. & Mi-Ja. \\
\midrule
 & \multicolumn{8}{c}{\datasettable{YouTube}} \\
\midrule
$\alpha_0=$ 0.0005 & 33.77\,$\pm$\,0.39 & 43.32\,$\pm$\,0.47 & 20.74\,$\pm$\,0.45 & 25.89\,$\pm$\,0.33 & 33.60\,$\pm$\,0.32 & 43.14\,$\pm$\,0.23 & 20.70\,$\pm$\,0.26 & 25.77\,$\pm$\,0.39 \\
$\alpha_0=$ 0.005 & 33.86\,$\pm$\,0.45 & 43.38\,$\pm$\,0.54 & 20.80\,$\pm$\,0.48 & 26.11\,$\pm$\,0.36 & 33.66\,$\pm$\,0.34 & 43.11\,$\pm$\,0.18 & 20.76\,$\pm$\,0.26 & 26.06\,$\pm$\,0.38 \\
$\alpha_0=$ 0.05 & 34.55\,$\pm$\,0.53 & \textbf{\textit{43.46}}\,$\pm$\,0.55 & 21.46\,$\pm$\,0.45 & 27.44\,$\pm$\,0.42 & 34.50\,$\pm$\,0.24 & 43.28\,$\pm$\,0.18 & 21.51\,$\pm$\,0.36 & 27.40\,$\pm$\,0.28 \\
$\alpha_0=$ 0.25 & \textbf{\textit{36.25}}\,$\pm$\,0.25 & \textbf{\underline{43.47}}\,$\pm$\,0.63 & 23.41\,$\pm$\,0.29 & \textbf{\underline{27.78}}\,$\pm$\,0.53 & \textbf{\textit{36.38}}\,$\pm$\,0.15 & \textbf{\underline{43.30}}\,$\pm$\,0.15 & 23.77\,$\pm$\,0.09 & \textbf{\underline{27.63}}\,$\pm$\,0.13 \\
$\alpha_0=$ 0.5 & 35.93\,$\pm$\,0.50 & 43.35\,$\pm$\,0.56 & \textbf{\textit{24.00}}\,$\pm$\,0.34 & 27.61\,$\pm$\,0.50 & 36.24\,$\pm$\,0.24 & \textbf{\textit{43.28}}\,$\pm$\,0.14 & 24.12\,$\pm$\,0.22 & 27.62\,$\pm$\,0.13 \\
$\alpha_0=$ 1 & \textbf{\underline{36.45}}\,$\pm$\,0.36 & 43.43\,$\pm$\,0.54 & \textbf{\underline{24.19}}\,$\pm$\,0.30 & \textbf{\textit{27.76}}\,$\pm$\,0.48 & \textbf{\underline{36.39}}\,$\pm$\,0.30 & 43.27\,$\pm$\,0.16 & \textbf{\underline{24.23}}\,$\pm$\,0.30 & \textbf{\textit{27.62}}\,$\pm$\,0.13 \\
$\alpha_0=$ 5 & 32.00\,$\pm$\,0.88 & 42.75\,$\pm$\,0.43 & 20.84\,$\pm$\,0.74 & 27.20\,$\pm$\,0.28 & 36.24\,$\pm$\,0.29 & 43.27\,$\pm$\,0.08 & \textbf{\textit{24.13}}\,$\pm$\,0.13 & 27.61\,$\pm$\,0.07 \\
$\alpha_0=$ 50 & 23.41\,$\pm$\,0.66 & 37.80\,$\pm$\,0.65 & 14.68\,$\pm$\,0.45 & 23.36\,$\pm$\,0.49 & 34.52\,$\pm$\,0.43 & 42.95\,$\pm$\,0.34 & 23.06\,$\pm$\,0.27 & 27.47\,$\pm$\,0.18 \\
$\alpha_0=$ 500 & 10.79\,$\pm$\,0.23 & 17.88\,$\pm$\,0.40 & 6.26\,$\pm$\,0.14 & 9.96\,$\pm$\,0.25 & 29.17\,$\pm$\,2.61 & 41.15\,$\pm$\,4.30 & 20.18\,$\pm$\,1.52 & 25.33\,$\pm$\,4.72 \\
$\alpha_0=$ $5\times10^{8}$ & 7.57\,$\pm$\,0.16 & 7.61\,$\pm$\,0.10 & 4.05\,$\pm$\,0.09 & 3.95\,$\pm$\,0.05 & 16.43\,$\pm$\,1.56 & 20.98\,$\pm$\,13.27 & 10.76\,$\pm$\,1.17 & 12.20\,$\pm$\,8.10 \\
\midrule
$\alpha_e=$ 0.5 & 35.21\,$\pm$\,0.47 & 43.05\,$\pm$\,0.33 & 23.59\,$\pm$\,0.29 & 27.40\,$\pm$\,0.29 & 35.95\,$\pm$\,0.10 & 43.12\,$\pm$\,0.19 & 23.98\,$\pm$\,0.09 & 27.51\,$\pm$\,0.09 \\
$\alpha_e=$ 0.75 & \textbf{\textit{36.11}}\,$\pm$\,0.42 & 43.34\,$\pm$\,0.55 & \textbf{\textit{24.07}}\,$\pm$\,0.38 & 27.64\,$\pm$\,0.47 & \textbf{\textit{36.35}}\,$\pm$\,0.17 & \textbf{\textit{43.26}}\,$\pm$\,0.09 & \textbf{\textit{24.15}}\,$\pm$\,0.15 & \textbf{\textit{27.61}}\,$\pm$\,0.08 \\
$\alpha_e=$ 1 & \textbf{\underline{36.45}}\,$\pm$\,0.36 & \textbf{\underline{43.43}}\,$\pm$\,0.54 & \textbf{\underline{24.19}}\,$\pm$\,0.30 & \textbf{\underline{27.76}}\,$\pm$\,0.48 & \textbf{\underline{36.39}}\,$\pm$\,0.30 & \textbf{\underline{43.27}}\,$\pm$\,0.16 & \textbf{\underline{24.23}}\,$\pm$\,0.30 & \textbf{\underline{27.62}}\,$\pm$\,0.13 \\
$\alpha_e=$ 1.5 & 35.76\,$\pm$\,0.23 & \textbf{\textit{43.40}}\,$\pm$\,0.64 & 22.89\,$\pm$\,0.30 & \textbf{\textit{27.71}}\,$\pm$\,0.51 & 35.64\,$\pm$\,0.28 & 43.18\,$\pm$\,0.18 & 22.97\,$\pm$\,0.36 & 27.60\,$\pm$\,0.15 \\
$\alpha_e=$ 2 & 35.05\,$\pm$\,0.47 & 43.16\,$\pm$\,0.59 & 21.96\,$\pm$\,0.36 & 27.58\,$\pm$\,0.49 & 34.77\,$\pm$\,0.28 & 42.96\,$\pm$\,0.28 & 21.87\,$\pm$\,0.34 & 27.34\,$\pm$\,0.26 \\
\midrule
$\lambda_0=$ 0 & 30.42\,$\pm$\,0.80 & 43.35\,$\pm$\,0.58 & 19.28\,$\pm$\,0.69 & 27.67\,$\pm$\,0.48 & 34.40\,$\pm$\,0.22 & 43.27\,$\pm$\,0.16 & 22.55\,$\pm$\,0.16 & \textbf{\textit{27.62}}\,$\pm$\,0.13 \\
$\lambda_0=$ 0.25 & 36.03\,$\pm$\,0.65 & 43.38\,$\pm$\,0.55 & \textbf{\textit{24.15}}\,$\pm$\,0.34 & 27.74\,$\pm$\,0.45 & 36.22\,$\pm$\,0.36 & 43.27\,$\pm$\,0.16 & 24.21\,$\pm$\,0.27 & 27.62\,$\pm$\,0.13 \\
$\lambda_0=$ 0.5 & \textbf{\textit{36.45}}\,$\pm$\,0.36 & 43.43\,$\pm$\,0.54 & \textbf{\underline{24.19}}\,$\pm$\,0.30 & 27.76\,$\pm$\,0.48 & 36.39\,$\pm$\,0.30 & \textbf{\textit{43.27}}\,$\pm$\,0.16 & \textbf{\textit{24.23}}\,$\pm$\,0.30 & 27.62\,$\pm$\,0.13 \\
$\lambda_0=$ 0.75 & \textbf{\underline{36.48}}\,$\pm$\,0.38 & \textbf{\textit{43.45}}\,$\pm$\,0.58 & 23.94\,$\pm$\,0.31 & \textbf{\underline{27.76}}\,$\pm$\,0.49 & \textbf{\textit{36.44}}\,$\pm$\,0.33 & \textbf{\underline{43.28}}\,$\pm$\,0.16 & \textbf{\underline{24.26}}\,$\pm$\,0.24 & \textbf{\textit{27.62}}\,$\pm$\,0.13 \\
$\lambda_0=$ 1 & 36.42\,$\pm$\,0.45 & \textbf{\underline{43.46}}\,$\pm$\,0.58 & 23.62\,$\pm$\,0.39 & \textbf{\textit{27.76}}\,$\pm$\,0.49 & \textbf{\underline{36.49}}\,$\pm$\,0.36 & \textbf{\textit{43.27}}\,$\pm$\,0.16 & 24.14\,$\pm$\,0.13 & \textbf{\underline{27.62}}\,$\pm$\,0.13 \\
\midrule
 & \multicolumn{8}{c}{\datasettable{Flickr}} \\
\midrule
$\alpha_0=$ 0.0005 & 28.25\,$\pm$\,0.58 & 40.45\,$\pm$\,0.37 & 16.63\,$\pm$\,0.63 & 23.49\,$\pm$\,0.28 & 28.14\,$\pm$\,0.32 & 40.71\,$\pm$\,0.26 & 16.52\,$\pm$\,0.25 & 23.53\,$\pm$\,0.21 \\
$\alpha_0=$ 0.005 & 28.30\,$\pm$\,0.60 & 40.49\,$\pm$\,0.40 & 16.68\,$\pm$\,0.64 & 23.69\,$\pm$\,0.28 & 28.21\,$\pm$\,0.33 & 40.76\,$\pm$\,0.24 & 16.57\,$\pm$\,0.27 & 23.76\,$\pm$\,0.22 \\
$\alpha_0=$ 0.05 & 28.87\,$\pm$\,0.57 & 40.80\,$\pm$\,0.44 & 17.14\,$\pm$\,0.67 & 24.86\,$\pm$\,0.31 & 28.93\,$\pm$\,0.34 & 41.04\,$\pm$\,0.25 & 17.18\,$\pm$\,0.25 & 25.21\,$\pm$\,0.19 \\
$\alpha_0=$ 0.25 & \textbf{\textit{30.29}}\,$\pm$\,0.54 & \textbf{\underline{40.95}}\,$\pm$\,0.39 & 18.67\,$\pm$\,0.59 & \textbf{\underline{25.75}}\,$\pm$\,0.31 & \textbf{\textit{30.43}}\,$\pm$\,0.24 & \textbf{\underline{41.22}}\,$\pm$\,0.31 & 18.94\,$\pm$\,0.22 & 25.95\,$\pm$\,0.22 \\
$\alpha_0=$ 0.5 & 30.04\,$\pm$\,0.53 & \textbf{\textit{40.93}}\,$\pm$\,0.38 & \textbf{\underline{19.71}}\,$\pm$\,0.42 & 25.74\,$\pm$\,0.34 & 30.10\,$\pm$\,0.29 & 41.20\,$\pm$\,0.31 & \textbf{\textit{19.68}}\,$\pm$\,0.12 & \textbf{\textit{25.95}}\,$\pm$\,0.24 \\
$\alpha_0=$ 1 & \textbf{\underline{30.87}}\,$\pm$\,0.41 & 40.92\,$\pm$\,0.42 & \textbf{\textit{19.60}}\,$\pm$\,0.51 & \textbf{\textit{25.74}}\,$\pm$\,0.33 & \textbf{\underline{30.70}}\,$\pm$\,0.21 & \textbf{\textit{41.21}}\,$\pm$\,0.32 & \textbf{\underline{19.80}}\,$\pm$\,0.16 & \textbf{\underline{25.96}}\,$\pm$\,0.25 \\
$\alpha_0=$ 5 & 19.05\,$\pm$\,0.81 & 40.52\,$\pm$\,0.47 & 11.86\,$\pm$\,0.47 & 25.39\,$\pm$\,0.46 & 29.78\,$\pm$\,0.17 & 41.18\,$\pm$\,0.30 & 19.22\,$\pm$\,0.20 & 25.94\,$\pm$\,0.23 \\
$\alpha_0=$ 50 & 12.05\,$\pm$\,0.16 & 35.61\,$\pm$\,0.49 & 7.32\,$\pm$\,0.06 & 21.66\,$\pm$\,0.51 & 29.07\,$\pm$\,0.45 & 41.20\,$\pm$\,0.36 & 18.83\,$\pm$\,0.26 & 25.94\,$\pm$\,0.27 \\
$\alpha_0=$ 500 & 5.15\,$\pm$\,0.09 & 17.07\,$\pm$\,0.42 & 2.92\,$\pm$\,0.06 & 9.41\,$\pm$\,0.22 & 22.86\,$\pm$\,0.78 & 41.00\,$\pm$\,0.36 & 15.13\,$\pm$\,0.53 & 25.82\,$\pm$\,0.26 \\
$\alpha_0=$ $5\times10^{8}$ & 3.53\,$\pm$\,0.07 & 3.11\,$\pm$\,0.03 & 1.88\,$\pm$\,0.04 & 1.58\,$\pm$\,0.02 & 11.69\,$\pm$\,0.36 & 13.46\,$\pm$\,14.89 & 7.44\,$\pm$\,0.23 & 7.78\,$\pm$\,8.86 \\
\midrule
$\alpha_e=$ 0.5 & 28.80\,$\pm$\,0.72 & 40.84\,$\pm$\,0.40 & 19.05\,$\pm$\,0.46 & 25.66\,$\pm$\,0.31 & 30.08\,$\pm$\,0.16 & \textbf{\textit{41.21}}\,$\pm$\,0.35 & 19.53\,$\pm$\,0.16 & \textbf{\textit{25.94}}\,$\pm$\,0.27 \\
$\alpha_e=$ 0.75 & \textbf{\textit{30.67}}\,$\pm$\,0.49 & \textbf{\underline{40.96}}\,$\pm$\,0.38 & \textbf{\underline{19.88}}\,$\pm$\,0.44 & \textbf{\underline{25.76}}\,$\pm$\,0.31 & \textbf{\textit{30.55}}\,$\pm$\,0.23 & 41.18\,$\pm$\,0.30 & \textbf{\underline{19.80}}\,$\pm$\,0.16 & 25.94\,$\pm$\,0.23 \\
$\alpha_e=$ 1 & \textbf{\underline{30.87}}\,$\pm$\,0.41 & \textbf{\textit{40.92}}\,$\pm$\,0.42 & \textbf{\textit{19.60}}\,$\pm$\,0.51 & \textbf{\textit{25.74}}\,$\pm$\,0.33 & \textbf{\underline{30.70}}\,$\pm$\,0.21 & \textbf{\underline{41.21}}\,$\pm$\,0.32 & \textbf{\textit{19.80}}\,$\pm$\,0.16 & \textbf{\underline{25.96}}\,$\pm$\,0.25 \\
$\alpha_e=$ 1.5 & 30.05\,$\pm$\,0.52 & 40.64\,$\pm$\,0.53 & 18.47\,$\pm$\,0.62 & 25.19\,$\pm$\,0.31 & 30.01\,$\pm$\,0.21 & 40.87\,$\pm$\,0.28 & 18.56\,$\pm$\,0.25 & 25.42\,$\pm$\,0.21 \\
$\alpha_e=$ 2 & 29.28\,$\pm$\,0.55 & 40.28\,$\pm$\,0.68 & 17.72\,$\pm$\,0.67 & 24.41\,$\pm$\,0.31 & 29.25\,$\pm$\,0.31 & 40.51\,$\pm$\,0.54 & 17.65\,$\pm$\,0.32 & 24.57\,$\pm$\,0.51 \\
\midrule
$\lambda_0=$ 0 & 17.92\,$\pm$\,0.27 & 40.80\,$\pm$\,0.41 & 10.96\,$\pm$\,0.15 & 25.65\,$\pm$\,0.33 & 24.01\,$\pm$\,0.35 & 41.21\,$\pm$\,0.32 & 15.11\,$\pm$\,0.26 & 25.96\,$\pm$\,0.24 \\
$\lambda_0=$ 0.25 & \textbf{\textit{30.72}}\,$\pm$\,0.51 & 40.92\,$\pm$\,0.41 & \textbf{\underline{19.97}}\,$\pm$\,0.44 & \textbf{\underline{25.75}}\,$\pm$\,0.33 & 30.43\,$\pm$\,0.10 & 41.21\,$\pm$\,0.32 & \textbf{\underline{19.83}}\,$\pm$\,0.14 & 25.96\,$\pm$\,0.25 \\
$\lambda_0=$ 0.5 & \textbf{\underline{30.87}}\,$\pm$\,0.41 & \textbf{\textit{40.92}}\,$\pm$\,0.42 & \textbf{\textit{19.60}}\,$\pm$\,0.51 & 25.74\,$\pm$\,0.33 & \textbf{\underline{30.70}}\,$\pm$\,0.21 & 41.21\,$\pm$\,0.32 & \textbf{\textit{19.80}}\,$\pm$\,0.16 & \textbf{\underline{25.96}}\,$\pm$\,0.25 \\
$\lambda_0=$ 0.75 & 30.45\,$\pm$\,0.58 & \textbf{\underline{40.92}}\,$\pm$\,0.42 & 18.95\,$\pm$\,0.57 & 25.74\,$\pm$\,0.33 & \textbf{\textit{30.63}}\,$\pm$\,0.27 & \textbf{\underline{41.21}}\,$\pm$\,0.32 & 19.51\,$\pm$\,0.14 & 25.96\,$\pm$\,0.24 \\
$\lambda_0=$ 1 & 29.71\,$\pm$\,0.59 & 40.92\,$\pm$\,0.42 & 18.27\,$\pm$\,0.63 & \textbf{\textit{25.74}}\,$\pm$\,0.33 & 30.44\,$\pm$\,0.18 & \textbf{\textit{41.21}}\,$\pm$\,0.32 & 19.12\,$\pm$\,0.31 & \textbf{\textit{25.96}}\,$\pm$\,0.24 \\
\bottomrule
\end{tabular}%
}
\end{table}

\begin{table}[!htbp]
\centering
\small
\setlength{\tabcolsep}{4pt}
\caption{Effect of \SOLO step size and root initialization on Caltech-256 and LEDGAR: online and PU $\text{CW-}F_{0.25}$ (\%), reported as mean $\pm$ sample standard deviation over 5 runs. The best mean is in \textbf{\underline{bold underlined}}, the second best in \textbf{\textit{bold italic}} within each parameter block and column.}
\label{tab:multiclass-sensitivity-solo}
\resizebox{\ifdim\width>\linewidth\linewidth\else\width\fi}{!}{%
\begin{tabular}{l|rr|rr}
\toprule
 & \multicolumn{2}{|c}{\datasettable{Caltech-256}} & \multicolumn{2}{|c}{\datasettable{LEDGAR}} \\
\midrule
Parameter & \multicolumn{1}{|c}{Online} & \multicolumn{1}{c}{PU} & \multicolumn{1}{|c}{Online} & \multicolumn{1}{c}{PU} \\
\midrule
$\alpha_0=0.001$ & 85.04\,$\pm$\,1.38 & 86.36\,$\pm$\,1.71 & 83.41\,$\pm$\,1.59 & 83.12\,$\pm$\,2.97 \\
$\alpha_0=0.01$ & 85.29\,$\pm$\,1.45 & 86.57\,$\pm$\,1.70 & 83.44\,$\pm$\,1.59 & 83.14\,$\pm$\,3.00 \\
$\alpha_0=0.1$ & 87.70\,$\pm$\,1.49 & 89.13\,$\pm$\,1.28 & 84.19\,$\pm$\,1.24 & 83.65\,$\pm$\,3.00 \\
$\alpha_0=0.5$ & 90.93\,$\pm$\,1.06 & 91.80\,$\pm$\,0.70 & 85.24\,$\pm$\,1.19 & 85.23\,$\pm$\,3.12 \\
$\alpha_0=1$ & 91.44\,$\pm$\,0.82 & 92.09\,$\pm$\,0.65 & 86.79\,$\pm$\,0.62 & 87.08\,$\pm$\,1.50 \\
$\alpha_0=2$ & \textbf{\textit{91.51}}\,$\pm$\,0.79 & 92.09\,$\pm$\,0.66 & \textbf{\textit{87.15}}\,$\pm$\,0.88 & \textbf{\underline{88.22}}\,$\pm$\,1.35 \\
$\alpha_0=10$ & \textbf{\underline{91.55}}\,$\pm$\,0.82 & \textbf{\textit{92.10}}\,$\pm$\,0.72 & \textbf{\underline{87.53}}\,$\pm$\,1.28 & 87.99\,$\pm$\,1.61 \\
$\alpha_0=100$ & 91.41\,$\pm$\,0.82 & 92.10\,$\pm$\,0.66 & 87.14\,$\pm$\,0.83 & \textbf{\textit{88.06}}\,$\pm$\,1.69 \\
$\alpha_0=1000$ & 90.83\,$\pm$\,0.75 & \textbf{\underline{92.29}}\,$\pm$\,0.57 & 83.84\,$\pm$\,2.20 & 87.90\,$\pm$\,1.03 \\
\midrule
$\alpha_e=0.5$ & \textbf{\underline{91.57}}\,$\pm$\,0.88 & 92.05\,$\pm$\,0.66 & \textbf{\textit{87.20}}\,$\pm$\,1.04 & \textbf{\textit{88.02}}\,$\pm$\,1.69 \\
$\alpha_e=0.75$ & \textbf{\textit{91.52}}\,$\pm$\,0.80 & \textbf{\underline{92.09}}\,$\pm$\,0.68 & \textbf{\underline{87.37}}\,$\pm$\,1.17 & \textbf{\underline{88.09}}\,$\pm$\,1.61 \\
$\alpha_e=1$ & 91.44\,$\pm$\,0.82 & \textbf{\textit{92.09}}\,$\pm$\,0.65 & 86.79\,$\pm$\,0.62 & 87.08\,$\pm$\,1.50 \\
$\alpha_e=1.5$ & 89.61\,$\pm$\,1.46 & 90.46\,$\pm$\,0.93 & 83.99\,$\pm$\,1.57 & 83.57\,$\pm$\,3.11 \\
$\alpha_e=2$ & 87.31\,$\pm$\,1.81 & 88.50\,$\pm$\,1.43 & 83.56\,$\pm$\,1.60 & 83.24\,$\pm$\,3.03 \\
\midrule
$\lambda_0=0$ & 91.31\,$\pm$\,0.90 & 92.09\,$\pm$\,0.67 & 80.75\,$\pm$\,3.00 & 82.63\,$\pm$\,3.65 \\
$\lambda_0=0.25$ & 91.40\,$\pm$\,0.83 & \textbf{\textit{92.11}}\,$\pm$\,0.65 & 84.33\,$\pm$\,0.82 & 84.72\,$\pm$\,3.63 \\
$\lambda_0=0.5$ & 91.44\,$\pm$\,0.82 & 92.09\,$\pm$\,0.65 & \textbf{\textit{86.79}}\,$\pm$\,0.62 & \textbf{\textit{87.08}}\,$\pm$\,1.50 \\
$\lambda_0=0.75$ & \textbf{\textit{91.49}}\,$\pm$\,0.84 & 92.10\,$\pm$\,0.66 & \textbf{\underline{87.47}}\,$\pm$\,1.23 & \textbf{\underline{88.28}}\,$\pm$\,1.49 \\
$\lambda_0=1$ & \textbf{\underline{91.52}}\,$\pm$\,0.85 & \textbf{\underline{92.12}}\,$\pm$\,0.67 & 85.96\,$\pm$\,1.01 & 87.07\,$\pm$\,1.96 \\
\bottomrule
\end{tabular}%
}
\end{table}

\subsection{CPE-training fraction}
\label{app:sensitivity-cpe}

To study sensitivity to the quality of the CPE, we retrained the same logistic-regression CPE using $100\%$, $40\%$, and $20\%$ of each CPE-training partition.
All downstream methods and their hyperparameters were kept fixed. 
\Cref{tab:multilabel-sensitivity-cpe-scores} reports log loss and Brier score for the CPE probabilities for each partition, 
and \cref{tab:multilabel-sensitivity-cpe-utilities} reports the resulting utilities. 
As the CPE training fraction decreases, both log loss and Brier score increase monotonically, and the achievable utilities decrease for all methods.
This confirms that CPE quality is a shared upstream performance bottleneck rather than an issue specific to \OMMA or \SOLO.
Importantly, the relative gap between \SOLO and the corresponding threshold reference remains small across all levels of CPE quality. 
Weakening the CPE shifts the attainable operating point for every method, but it does not cause a disproportionate additional loss for \SOLO. 
This behavior is consistent with our theoretical decomposition, in which CPE estimation error and the additional metric-optimization error appear as separate terms.

\begin{table}[!ht]
\centering
\small
\caption{Log loss and Brier score on the online/PU union for different CPE-training fractions, reported as mean $\pm$ sample standard deviation over 5 runs. Scores are averaged over label--example pairs; lower is better.}
\label{tab:multilabel-sensitivity-cpe-scores}
\begin{tabular}{ll|cc}
\toprule
Dataset & CPE train size & \multicolumn{1}{|c}{Log loss} & \multicolumn{1}{c}{Brier score} \\
\midrule
\multirow[c]{3}{*}{YouTube} & 100\% & 0.09651\,$\pm$\,0.00085 & 0.02447\,$\pm$\,0.00022 \\
 & 40\% & 0.10024\,$\pm$\,0.00094 & 0.02507\,$\pm$\,0.00024 \\
 & 20\% & 0.10545\,$\pm$\,0.00113 & 0.02589\,$\pm$\,0.00028 \\
\midrule
\multirow[c]{3}{*}{Flickr} & 100\% & 0.02382\,$\pm$\,0.00019 & 0.00520\,$\pm$\,0.00002 \\
 & 40\% & 0.02491\,$\pm$\,0.00017 & 0.00529\,$\pm$\,0.00002 \\
 & 20\% & 0.02601\,$\pm$\,0.00017 & 0.00539\,$\pm$\,0.00002 \\
\bottomrule
\end{tabular}
\end{table}

\begin{table}[!hb]
\centering
\footnotesize
\setlength{\tabcolsep}{2pt}

\caption{Effect of CPE-training fraction on YouTube and Flickr: online and PU $F_1$ (\%), reported as mean $\pm$ sample standard deviation over 5 runs. The best mean is in \textbf{\underline{bold underlined}}, the second best in \textbf{\textit{bold italic}} within each fraction, dataset, and column. Ma and Mi denote macro and micro averaging. $\star$ marks a batch baseline; $\times$ denotes an unsupported metric for that baseline.}
\label{tab:multilabel-sensitivity-cpe-utilities}
\resizebox{\ifdim\width>\linewidth\linewidth\else\width\fi}{!}{%
\begin{tabular}{l|cc|cc|cc|cc}
\toprule
 & \multicolumn{4}{c|}{\datasettable{YouTube}} & \multicolumn{4}{c}{\datasettable{Flickr}} \\
\midrule
 & \multicolumn{2}{c|}{Online} & \multicolumn{2}{c|}{PU} & \multicolumn{2}{c|}{Online} & \multicolumn{2}{c}{PU} \\
Method & Ma-$F_1$ & Mi-$F_1$ & Ma-$F_1$ & Mi-$F_1$ & Ma-$F_1$ & Mi-$F_1$ & Ma-$F_1$ & Mi-$F_1$ \\
\midrule
 & \multicolumn{8}{c}{CPE train size: 100\%} \\
\midrule
$\hat{\veceta}>0.5$ & 22.79\,$\pm$\,0.55 & 30.97\,$\pm$\,0.47 & 22.90\,$\pm$\,0.24 & 30.86\,$\pm$\,0.84 & 18.86\,$\pm$\,0.75 & 29.54\,$\pm$\,0.40 & 18.66\,$\pm$\,0.28 & 29.75\,$\pm$\,0.37 \\
OFO & 36.17\,$\pm$\,0.51 & 43.35\,$\pm$\,0.56 & \textbf{\textit{36.37}}\,$\pm$\,0.24 & \textbf{\underline{43.30}}\,$\pm$\,0.14 & 30.22\,$\pm$\,0.64 & 40.55\,$\pm$\,0.40 & 30.65\,$\pm$\,0.23 & \textbf{\underline{41.22}}\,$\pm$\,0.29 \\
Greedy & 36.29\,$\pm$\,0.33 & \multicolumn{1}{c|}{$\times$} & 36.35\,$\pm$\,0.28 & \multicolumn{1}{c|}{$\times$} & 30.86\,$\pm$\,0.44 & \multicolumn{1}{c|}{$\times$} & \textbf{\textit{30.69}}\,$\pm$\,0.27 & \multicolumn{1}{c}{$\times$} \\
\OMMA & 36.33\,$\pm$\,0.37 & \textbf{\underline{43.46}}\,$\pm$\,0.62 & 36.34\,$\pm$\,0.26 & \textbf{\textit{43.29}}\,$\pm$\,0.16 & \textbf{\textit{30.89}}\,$\pm$\,0.45 & 40.88\,$\pm$\,0.42 & 30.69\,$\pm$\,0.26 & 41.16\,$\pm$\,0.30 \\
\SOLO & \textbf{\underline{36.45}}\,$\pm$\,0.36 & \textbf{\textit{43.43}}\,$\pm$\,0.54 & \textbf{\underline{36.39}}\,$\pm$\,0.30 & 43.27\,$\pm$\,0.16 & 30.87\,$\pm$\,0.41 & \textbf{\textit{40.92}}\,$\pm$\,0.42 & \textbf{\underline{30.70}}\,$\pm$\,0.21 & \textbf{\textit{41.21}}\,$\pm$\,0.32 \\
\midrule
Thr.~$(\vecy)^\star$ & \multicolumn{1}{c}{$\times$} & \multicolumn{1}{c|}{$\times$} & 36.01\,$\pm$\,0.34 & 43.26\,$\pm$\,0.07 & \multicolumn{1}{c}{$\times$} & \multicolumn{1}{c|}{$\times$} & 29.95\,$\pm$\,0.39 & 41.20\,$\pm$\,0.26 \\
Thr.~$(\hat{\veceta})^\star$ & \textbf{\textit{36.45}}\,$\pm$\,0.41 & 43.42\,$\pm$\,0.60 & \multicolumn{1}{c}{$\times$} & \multicolumn{1}{c|}{$\times$} & \textbf{\underline{31.14}}\,$\pm$\,0.50 & \textbf{\underline{40.95}}\,$\pm$\,0.36 & \multicolumn{1}{c}{$\times$} & \multicolumn{1}{c}{$\times$} \\
\midrule
& \multicolumn{8}{c}{CPE train size: 40\%} \\
\midrule
$\hat{\veceta}>0.5$ & 23.28\,$\pm$\,0.80 & 31.26\,$\pm$\,0.55 & 23.30\,$\pm$\,0.57 & 31.11\,$\pm$\,0.61 & 17.45\,$\pm$\,0.48 & 28.73\,$\pm$\,0.36 & 17.47\,$\pm$\,0.47 & 29.01\,$\pm$\,0.39 \\
OFO & 34.31\,$\pm$\,0.45 & 41.55\,$\pm$\,0.31 & \textbf{\textit{34.45}}\,$\pm$\,0.57 & \textbf{\textit{41.61}}\,$\pm$\,0.22 & 28.21\,$\pm$\,0.39 & 39.25\,$\pm$\,0.36 & \textbf{\textit{28.68}}\,$\pm$\,0.24 & \textbf{\textit{39.79}}\,$\pm$\,0.38 \\
Greedy & 34.48\,$\pm$\,0.54 & \multicolumn{1}{c|}{$\times$} & 34.43\,$\pm$\,0.56 & \multicolumn{1}{c|}{$\times$} & \textbf{\textit{28.86}}\,$\pm$\,0.37 & \multicolumn{1}{c|}{$\times$} & 28.66\,$\pm$\,0.17 & \multicolumn{1}{c}{$\times$} \\
\OMMA & 34.50\,$\pm$\,0.52 & \textbf{\textit{41.61}}\,$\pm$\,0.39 & 34.43\,$\pm$\,0.57 & 41.61\,$\pm$\,0.20 & 28.83\,$\pm$\,0.38 & 39.41\,$\pm$\,0.37 & 28.66\,$\pm$\,0.18 & 39.64\,$\pm$\,0.39 \\
\SOLO & \textbf{\textit{34.63}}\,$\pm$\,0.51 & 41.57\,$\pm$\,0.39 & \textbf{\underline{34.51}}\,$\pm$\,0.46 & 41.58\,$\pm$\,0.19 & 28.85\,$\pm$\,0.35 & \textbf{\textit{39.50}}\,$\pm$\,0.35 & \textbf{\underline{28.78}}\,$\pm$\,0.23 & 39.76\,$\pm$\,0.37 \\
\midrule
Thr.~$(\vecy)^\star$ & \multicolumn{1}{c}{$\times$} & \multicolumn{1}{c|}{$\times$} & 34.17\,$\pm$\,0.43 & \textbf{\underline{41.75}}\,$\pm$\,0.32 & \multicolumn{1}{c}{$\times$} & \multicolumn{1}{c|}{$\times$} & 27.99\,$\pm$\,0.48 & \textbf{\underline{39.79}}\,$\pm$\,0.36 \\
Thr.~$(\hat{\veceta})^\star$ & \textbf{\underline{34.63}}\,$\pm$\,0.49 & \textbf{\underline{41.82}}\,$\pm$\,0.38 & \multicolumn{1}{c}{$\times$} & \multicolumn{1}{c|}{$\times$} & \textbf{\underline{29.02}}\,$\pm$\,0.52 & \textbf{\underline{39.55}}\,$\pm$\,0.35 & \multicolumn{1}{c}{$\times$} & \multicolumn{1}{c}{$\times$} \\
\midrule
& \multicolumn{8}{c}{CPE train size: 20\%} \\
\midrule
$\hat{\veceta}>0.5$ & 23.78\,$\pm$\,0.89 & 31.55\,$\pm$\,0.51 & 23.36\,$\pm$\,0.31 & 31.18\,$\pm$\,0.62 & 15.84\,$\pm$\,0.30 & 28.04\,$\pm$\,0.42 & 15.80\,$\pm$\,0.22 & 28.23\,$\pm$\,0.24 \\
OFO & 32.46\,$\pm$\,0.46 & \textbf{\textit{39.48}}\,$\pm$\,0.24 & \textbf{\textit{32.58}}\,$\pm$\,0.45 & \textbf{\textit{39.21}}\,$\pm$\,0.41 & 26.60\,$\pm$\,0.32 & 38.14\,$\pm$\,0.41 & 26.77\,$\pm$\,0.26 & \textbf{\textit{38.51}}\,$\pm$\,0.33 \\
Greedy & 32.58\,$\pm$\,0.41 & \multicolumn{1}{c|}{$\times$} & 32.50\,$\pm$\,0.42 & \multicolumn{1}{c|}{$\times$} & \textbf{\textit{27.32}}\,$\pm$\,0.34 & \multicolumn{1}{c|}{$\times$} & \textbf{\textit{26.82}}\,$\pm$\,0.15 & \multicolumn{1}{c}{$\times$} \\
\OMMA & 32.58\,$\pm$\,0.42 & 39.44\,$\pm$\,0.25 & 32.50\,$\pm$\,0.41 & 39.18\,$\pm$\,0.40 & 27.26\,$\pm$\,0.28 & 38.26\,$\pm$\,0.35 & 26.79\,$\pm$\,0.18 & 38.30\,$\pm$\,0.32 \\
\SOLO & \textbf{\textit{32.66}}\,$\pm$\,0.44 & 39.35\,$\pm$\,0.25 & \textbf{\underline{32.67}}\,$\pm$\,0.42 & 39.18\,$\pm$\,0.38 & 27.31\,$\pm$\,0.36 & \textbf{\textit{38.38}}\,$\pm$\,0.35 & \textbf{\underline{26.92}}\,$\pm$\,0.21 & 38.43\,$\pm$\,0.32 \\
Thr.~$(\vecy)^\star$ & \multicolumn{1}{c}{$\times$} & \multicolumn{1}{c|}{$\times$} & 36.01\,$\pm$\,0.34 & 43.26\,$\pm$\,0.07 & \multicolumn{1}{c}{$\times$} & \multicolumn{1}{c|}{$\times$} & 29.95\,$\pm$\,0.39 & 41.20\,$\pm$\,0.26 \\
Thr.~$(\hat{\veceta})^\star$ & \textbf{\textit{36.45}}\,$\pm$\,0.41 & 43.42\,$\pm$\,0.60 & \multicolumn{1}{c}{$\times$} & \multicolumn{1}{c|}{$\times$} & \textbf{\underline{31.14}}\,$\pm$\,0.50 & \textbf{\underline{40.95}}\,$\pm$\,0.36 & \multicolumn{1}{c}{$\times$} & \multicolumn{1}{c}{$\times$} \\
\midrule
Thr.~$(\vecy)^\star$ & \multicolumn{1}{c}{$\times$} & \multicolumn{1}{c|}{$\times$} & 32.55\,$\pm$\,0.36 & \textbf{\underline{39.53}}\,$\pm$\,0.37 & \multicolumn{1}{c}{$\times$} & \multicolumn{1}{c|}{$\times$} & 26.64\,$\pm$\,0.11 & \textbf{\underline{38.55}}\,$\pm$\,0.29 \\
Thr.~$(\hat{\veceta})^\star$ & \textbf{\underline{32.78}}\,$\pm$\,0.63 & \textbf{\underline{39.92}}\,$\pm$\,0.24 & \multicolumn{1}{c}{$\times$} & \multicolumn{1}{c|}{$\times$} & \textbf{\underline{27.45}}\,$\pm$\,0.34 & \textbf{\underline{38.43}}\,$\pm$\,0.39 & \multicolumn{1}{c}{$\times$} & \multicolumn{1}{c}{$\times$} \\
\bottomrule
\end{tabular}%
}
\end{table}

\end{document}